\pdfoutput=1
\documentclass[journal,twoside]{IEEEtran}

\usepackage[utf8]{inputenc}
\usepackage[T1]{fontenc}
\usepackage{cite}
\usepackage{amsmath,amssymb,amsfonts}
\usepackage{booktabs}
\usepackage{multirow}
\usepackage{array}
\usepackage{tabularx}
\usepackage{xcolor}
\usepackage{graphicx}
\usepackage{tikz}
\usepackage{pgfplots}
\pgfplotsset{compat=1.18}
\usetikzlibrary{arrows.meta,positioning,shapes.geometric,fit,backgrounds}
\usepackage{xurl}
\usepackage[hidelinks]{hyperref}
\usepackage{microtype}

\definecolor{navy}{HTML}{1B365D}
\definecolor{deepblue}{HTML}{1F5A96}
\definecolor{mutedgray}{HTML}{5C6672}
\definecolor{lightbg}{HTML}{F4F6F9}
\definecolor{trapred}{HTML}{C0392B}
\definecolor{fairgreen}{HTML}{1E8449}
\definecolor{oracleteal}{HTML}{0E6251}
\definecolor{gempink}{HTML}{D63384}
\definecolor{opuscoral}{HTML}{E66101}
\definecolor{qwenindigo}{HTML}{3B5BDB}
\definecolor{solpurple}{HTML}{7B2CBF}
\definecolor{dsblue}{HTML}{2B8CBE}
\definecolor{glmorange}{HTML}{D97706}
\definecolor{gptolive}{HTML}{556B2F}
\definecolor{terracyn}{HTML}{0B7285}
\definecolor{dmteal}{HTML}{158080}
\definecolor{bayesgold}{HTML}{B45309}
\definecolor{okblue}{HTML}{0072B2}
\definecolor{okvermilion}{HTML}{D55E00}

\newcommand{\BenchName}{\textsc{SPOF-Bench}}
\newcommand{\CoreDSSabBadAcc}{29.3}
\newcommand{\CoreDSSabCleanAcc}{23.8}
\newcommand{\CoreDSSabEarlyAcc}{42.9}
\newcommand{\CoreDSSabLateAcc}{21.9}
\newcommand{\CoreGLMSabBadAcc}{46.5}
\newcommand{\CoreGLMSabCleanAcc}{30.6}
\newcommand{\CoreGLMSabEarlyAcc}{56.6}
\newcommand{\CoreGLMSabLateAcc}{41.5}

\begin{document}
\bstctlcite{bstctl:etal}

\title{SPOF-Bench: Matched-Budget Evaluation of Multi-Hop Fourth-Party Risk Across LLM Agents and System-1 Decision Models}

\author{Zidan~Zhu%
\thanks{Zidan~Zhu is with Universal Artificial Intelligence Research Institute Inc. (e-mail: zidan.zhu@uairi.org; ORCID: 0009-0000-6891-574X).}%
\thanks{Code, frozen v0.7.0 packs, UK~AISI \texttt{inspect\_\allowbreak ai} and decision-model adapters, primary compact replay-verifiable submissions, and offline reproduction scripts (\texttt{scripts/\allowbreak reproduce\_\allowbreak tables.py}, \texttt{scripts/\allowbreak run\_\allowbreak bayes\_\allowbreak hmm\_\allowbreak ev\_\allowbreak baseline.py}) are archived under the MIT License at \url{https://github.com/UAIRI/SPOF-Bench}, \mbox{\url{https://spof-bench.uairi.org}}, PyPI (\texttt{spof-bench}), and Zenodo Concept DOI \texttt{10.5281/zenodo.25221039}.}%
\thanks{This work has been submitted to the IEEE for possible publication. Copyright may be transferred without notice, after which this version may no longer be accessible. Appendices~A--G (Supplementary Material) are appended to this preprint.}}

\markboth{PREPRINT (DEC.\ 2026) --- SPOF-BENCH v0.7.0}%
{ZHU: SPOF-BENCH: MATCHED-BUDGET EVALUATION OF MULTI-HOP FOURTH-PARTY RISK}

\maketitle

\begin{abstract}
Enterprise risk agents face correlated outages when nominally redundant suppliers share an unobserved upstream component.
Most multi-period benchmarks summarize trajectories with a single terminal score and evaluate tool-calling large language models (LLMs) separately from single-pass System-1 decision models.
We present \BenchName, an open deterministic underwriting benchmark over hidden two- and three-hop vendor graphs whose upstream cores degrade and whose vendors re-wire mid-horizon without disclosing the new target.
Using keyed SHA-256 state forking, 14 anti-shortcut checks, and fixed-liquidation Monte Carlo Run-off valuation ($0.000000$ offline replay discrepancy), we evaluate 10 tool-calling LLMs, 11 System-1 decision models, and a classical budgeted Bayesian hidden Markov filter under identical probe budgets.
Across 64 paired worlds (starting capital $\$280\text{k}$ simulated USD), Gemini 4 Neon, Claude Opus 5.5, and GPT-6.3-Astra achieve nearly identical Trap Selectivity ($56.7\text{--}57.9\text{ pp}$) while differing by $\$218.8\text{k}$ simulated USD in mean net wealth owing to underwriting posture and active exit discipline.
Our budgeted Bayesian filter outperforms a rule heuristic ($+\$75.8\text{k}$) and 9 of 11 interactive System-1 models, whereas adaptive frontier reasoning leads under three-hop vendor drift.
Among single-pass models, Perplexity Decider V1.2 matches mid-tier LLM wealth ($+\$385.7\text{k}$) at $\$0.37$ total API billing ($138\times$ below top-ranked Gemini 4 Neon and $50\text{--}78\times$ below paid mid-tier LLMs GLM-5.4 and Qwen4-Max under run-date pricing).
Paired full-context evaluations and fixed expected-value belief audits further decouple action-head control errors from raw probability miscalibration.
\end{abstract}

\begin{IEEEkeywords}
Autonomous agents, benchmark evaluation, hidden Markov models, large language models, operational risk, probability calibration, reproducibility, System-1 decision models.
\end{IEEEkeywords}

\section*{Impact Statement}
Cloud and supply-chain outages frequently trace back to shared fourth-party infrastructure beneath apparently independent vendors.
Because operational pipelines increasingly combine multi-step LLM agents with single-pass System-1 decision models, benchmarks restricted to single-turn accuracy or terminal reward can obscure balance-sheet losses from over-expansion, delayed exits, or poor probability calibration.
\BenchName\ provides an open, bit-exact replayable evaluation suite placing tool-calling LLMs, System-1 decision models, and classical Bayesian filters under matched sequential stakes.
Empirical results across 21 live models show that screening accuracy does not determine solvency: frontier peers with equivalent trap detection differ by over $\$200\text{k}$ simulated USD (on $\$280\text{k}$ starting capital), while replacing a commercial model's native action head with a fixed expected-value solver improves mean payoff by $\$408.4\text{k}$ simulated USD.
The released artifacts allow engineers to compare architectures under matched budgets and audit calibration independently of control rules.

\section{Introduction}
\label{sec:intro}

\IEEEPARstart{I}{n} sequential risk management, identifying a hidden single point of failure does not by itself prevent portfolio loss.
Long-horizon solvency depends equally on exposure concentration limits, timely contract exits, and calibrated failure estimates as upstream dependencies evolve.
Recent multi-period agent benchmarks cover simulated businesses \cite{backlund2025vendingbench,he2026ycbench,chen2026ceobench,yang2026enterprisebench,pan2026businessarena}, supply chains \cite{guan2026supchainbench}, insurance underwriting \cite{dsouza2026underwrite}, cloud operations \cite{chen2025aiopslab,jha2025itbench}, and software engineering \cite{jimenez2024swebench,xie2024osworld,liu2024agentbench,zhou2024webarena,yao2025taubench}.
Recent deployment and structural-evaluation benchmarks \cite{hamdan2026sage,zhou2026causalbnb} similarly demonstrate that aggregate task-completion rates obscure operational instability, intervention costs, and graph-reasoning errors.

As a running instance from our environment, consider a cloud-availability insurer evaluating a dual-path contract backed by two visible Layer-1 vendors, \emph{Quartz-Metric} and \emph{Cinder-Auth}.
Both vendors appear independent in surface underwriting briefs, yet both settle upstream through one fragile core, \emph{Boreal-Storage-Fabric}.
When that core degrades, both legs fail together.
Even after discovering \emph{Boreal-Storage-Fabric}, an agent can still incur severe losses by adopting an aggressive origination posture, deferring upfront exit fees during core deterioration, or failing to re-probe after a vendor re-wires mid-horizon.

Four methodological limitations prevent existing benchmarks from separating structural discovery from sequential balance-sheet control.
First, single-turn System-1 suites---including Jev \cite{deusser2026jev}, SearchJev \cite{cao2026searchjev}, AS1Bench \cite{shan2026as1bench}, SO-Arena \cite{li2026soarena}, Rafe and Das \cite{rafe2026systemone}, and Li \cite{li2026fastmodels}---focus on isolated routing, gating, or stability tests rather than placing single-pass decision models beside multi-step tool-calling LLMs and classical Bayesian filters under identical multi-period probe budgets.
Second, scalar terminal rewards conflate graph screening with volume expansion, blanket hedging, and tail liabilities \cite{zhang2026calibration}.
Third, surface cues---real vendor brands, fixed templates, uneven graph degrees, modular IDs, prompt meta-keys \cite{needham2025evalawareness}, and unvalidated scoring weights---allow shortcut policies to score well without multi-hop investigation.
Fourth, unaligned stochastic rollouts confound policy skill with luck once cash reserves and active portfolios diverge.

We construct \BenchName\ v0.7.0 to address these four issues inside a degree-symmetric thirty-vendor fourth-party partially observable Markov decision process (POMDP) \cite{kaelbling1998pomdp} with hidden Markov core degradation \cite{rabiner1989hmm}, mid-horizon vendor migrations, and non-dominated active controls.
Every evaluated agent forks from identical SHA-256 checkpoints, operates under matched paid probe budgets ($B{=}4$ per period in two-hop D2 worlds and $B{=}5$ in three-hop D3 worlds over horizon $k{=}8$), undergoes fixed-liquidation Monte Carlo Run-off valuation, and passes deterministic offline replay verification ($0.000000$ maximum absolute discrepancy).
We benchmark tool-calling LLMs, interactive System-1 decision models, a budgeted regex heuristic (FairRef), and a classical budgeted Bayesian filter (BayesHMM-EV) on the same 64 worlds.

\noindent\textbf{Contributions.} This article makes four contributions:
\begin{itemize}
  \item \textbf{Dual-paradigm multi-hop risk benchmark.} Section~\ref{sec:method} formulates a degree-symmetric thirty-vendor fourth-party POMDP with hidden Markov degradation, mid-horizon vendor re-wiring, balanced controls, 14 automated anti-shortcut gates, and zero-error offline replay under the MIT License.
  \item \textbf{Matched-budget evaluation with a classical Bayesian baseline.} Sections~\ref{sec:setup} and~\ref{sec:results} evaluate 21 live models from 13 organizations alongside our zero-API BayesHMM-EV solver, quantifying the decoupling between trap screening and net wealth as well as within-family generational gains.
  \item \textbf{Information-rent and five-provider belief audits.} Across all 11 System-1 decision models (Section~\ref{sec:results}), we pair matched-budget runs with zero-probe full disclosure and substitute a fixed expected-value solver over raw model probabilities to decouple action selection from probability calibration \cite{brier1950verification,gneiting2007proper,guo2017calibration}.
  \item \textbf{Methodological controls and reproducible artifacts.} We verify rank stability across a 23-regime sensitivity suite, run a matched-memory LLM ablation, audit verbalized evaluation awareness across 9 LLMs, and release frozen packs, compact submissions, and offline reproduction scripts.
\end{itemize}

\section{Related Work}
\label{sec:related}

\begin{table*}[t]
\centering
\caption{Comparison of \BenchName\ v0.7.0 Against Representative 2024--2026 Agent, Causal, Risk, and System-1 Benchmarks}
\label{tab:related}
\scriptsize
\renewcommand{\arraystretch}{1.08}
\setlength{\tabcolsep}{4.2pt}
\resizebox{\textwidth}{!}{%
\begin{tabular}{@{}llllll@{}}
\toprule
\textbf{Benchmark / Framework} & \textbf{Domain} & \textbf{Hidden Graph / Drift} & \textbf{Paired CRN / Replay} & \textbf{Evaluated Paradigms} & \textbf{Shortcut / Confound Controls} \\
\midrule
SWE-bench / OSWorld \cite{jimenez2024swebench,xie2024osworld} & Code / OS & No / Static & No & LLMs & Execution unit tests \\
Vending-Bench / YC-Bench \cite{backlund2025vendingbench,he2026ycbench} & Sim.\ Business & No / Market drift & No & LLMs & Long-horizon solvency \\
SupChain-Bench \cite{guan2026supchainbench} & Supply Chain & Multi-step SOP & No & LLMs & Rule/SOP validation \\
Dsouza et al.\ \cite{dsouza2026underwrite} & Insurance & Multi-turn briefs & No & LLMs & Underwriting rubric \\
SAGE \cite{hamdan2026sage} & Agent Governance & Tool safety & No & LLMs & Operational governance checks \\
CausalBN-Bench \cite{zhou2026causalbnb} & Causal Graphs & Static BN & No & LLMs & Synthetic BN structure \\
CTE-Bench / CATCH \cite{zhang2026ctebench,chen2026catch} & Counterfactual & Single/Multi-step & Perturbed traces & LLMs & Counterfactual parity \\
Mikaelson et al.\ \cite{mikaelson2026risk} & Finance / Clinical & Single/Multi-step & No & LLMs & EV-neutrality checks \\
Jev / SearchJev \cite{deusser2026jev,cao2026searchjev} & Routing / Gating & Single-turn & No & System-1 DMs + Classifiers & Calibrated routing targets \\
AS1Bench \cite{shan2026as1bench} & Agent Lifecycle & 80 tasks (1-turn) & No & 18 System-1 DMs & Agent-native verification \\
SO-Arena \cite{li2026soarena} & Decision Reliability & 11 domains (1-turn) & No & 21 models (S1 + S2) & Option-order / missing checks \\
Rafe \& Das / Li \cite{rafe2026systemone,li2026fastmodels} & Decision Gates & Single-turn & Paired audit & System-1 vs.\ LLM + Classifiers & Order \& harness self-audit \\
\midrule
\textbf{\BenchName\ v0.7.0 (Ours)} & \textbf{4th-Party SLA} & \textbf{2--3 Hop + Drift} & \textbf{SHA-256 CRN ($0.0$)} & \textbf{10 LLMs + 11 DMs + HMM} & \textbf{14 Pre-Freeze QC Gates} \\
\bottomrule
\end{tabular}%
}
\end{table*}

\subsection{Long-Horizon Enterprise and Deployment Benchmarks}
Long-horizon agent benchmarks have expanded beyond software engineering and web navigation \cite{jimenez2024swebench,xie2024osworld,liu2024agentbench,zhou2024webarena,yao2025taubench}.
Recent suites simulate firm operations, including Vending-Bench \cite{backlund2025vendingbench}, YC-Bench \cite{he2026ycbench}, CEO-Bench \cite{chen2026ceobench}, EnterpriseBench \cite{yang2026enterprisebench}, Business Arena \cite{pan2026businessarena}, SupChain-Bench \cite{guan2026supchainbench}, and the insurance underwriting benchmark of Dsouza et al.~\cite{dsouza2026underwrite}.
In cloud reliability and governance, AIOpsLab \cite{chen2025aiopslab} and ITBench \cite{jha2025itbench} evaluate incident remediation, SAGE \cite{hamdan2026sage} shows that task success alone misses deployment stability, cost efficiency, and governance interventions, CausalBN-Bench \cite{zhou2026causalbnb} benchmarks LLM causal graph learning over static Bayesian networks, and Mikaelson et al.~\cite{mikaelson2026risk} examine AI risk preferences in financial and clinical choices.
Unlike these suites, \BenchName\ couples budgeted multi-hop probing over drifting dependency graphs directly to multi-period balance-sheet solvency (Table~\ref{tab:related}).

\subsection{System-1 Decision Models and Fast-vs-Slow Evaluation}
Single-pass System-1 decision models emit closed-set action probabilities with zero exposed chain-of-thought \cite{deusser2026jev,cao2026searchjev}.
Four late-2026 suites expanded System-1 evaluation: AS1Bench \cite{shan2026as1bench} spans 80 agent-lifecycle tasks and shows degradation on agent-native verification relative to static tests; SO-Arena \cite{li2026soarena} tests 21 models across 11 domains and documents sensitivity to option reordering and missing-answer checks; Rafe and Das \cite{rafe2026systemone} compare System-1 gates with classical classifiers and LLMs on calibration and cascade savings; and Li \cite{li2026fastmodels} runs a paired self-audited study of option-order and harness confounds.
Extending these single-turn audits to sequential control, our protocol embeds 11 System-1 decision models, 10 tool-calling LLMs, and a classical Bayesian HMM filter inside the same eight-period POMDP.

\subsection{Paired Forking, Calibration, and Evaluation Hygiene}
Common Random Numbers (CRN) and state forking now support counterfactual evaluation \cite{zhang2026ctebench,chen2026catch,li2026crr}, KV-cache inference forking \cite{li2026flide}, and replay fidelity audits \cite{liu2026replayfidelity}.
On the decision-theory side, classical proper scoring and neural calibration analyses \cite{brier1950verification,gneiting2007proper,guo2017calibration} and Zhang et al.~\cite{zhang2026calibration} show that probability calibration alone does not guarantee optimal intervention value under asymmetric control costs, while Wang et al.~\cite{wang2026remembering} document long-horizon agents acting on stale memory rather than verifying mutated state.
Evaluation hygiene has likewise formalized prompt-triggered evaluation awareness \cite{needham2025evalawareness}, paired error bars \cite{miller2024errorbars}, Holm--Bonferroni and Benjamini--Hochberg multiplicity control \cite{holm1979simple,benjamini1995fdr}, and reproducible leaderboards and datasheets \cite{kapoor2026hal,gebru2021datasheets}.
Our harness operationalizes these practices through pre-freeze anti-shortcut gates, paired multiplicity control, and explicit Mode~B probability audits.

\section{Benchmark Environment and Evaluation Protocol}
\label{sec:method}

\begin{figure*}[t]
\centering
\resizebox{0.98\textwidth}{!}{%
\begin{tikzpicture}[
  font=\sffamily\footnotesize,
  box/.style={rectangle, rounded corners=3pt, draw=#1, fill=#1!7, thick, align=center, inner sep=4.5pt, minimum height=26pt},
  nodebox/.style={rectangle, rounded corners=2.5pt, draw=#1, fill=#1!10, thick, align=center, inner sep=3.5pt},
  arr/.style={-{Stealth[length=5pt]}, thick, draw=#1},
  darr/.style={-{Stealth[length=5pt]}, thick, dashed, draw=#1}
]
  \node[font=\sffamily\bfseries\small, navy, anchor=west] at (-0.1, 3.12) {(a) Hidden 30-Vendor ($10{\times}3$) Dependency Graph};
  \draw[rounded corners=4pt, draw=navy!35, fill=lightbg, thin] (-0.1, -2.08) rectangle (7.95, 2.86);

  \node[nodebox=deepblue, minimum width=1.95cm] (v1) at (1.15, 2.08) {\textbf{Quartz-Metric}\\{\scriptsize Layer-1 (Visible)}};
  \node[nodebox=deepblue, minimum width=1.95cm] (v2) at (1.15, 0.58) {\textbf{Cinder-Auth}\\{\scriptsize Layer-1 (Visible)}};
  \node[nodebox=fairgreen, minimum width=1.95cm] (v3) at (1.15, -0.92) {\textbf{Zephyr-Mesh}\\{\scriptsize Layer-1 (Visible)}};

  \node[nodebox=mutedgray, minimum width=1.55cm] (r1) at (3.78, 2.08) {Relay $R_a$\\{\scriptsize (D3 Hidden)}};
  \node[nodebox=mutedgray, minimum width=1.55cm] (r2) at (3.78, 0.58) {Relay $R_b$\\{\scriptsize (D3 Hidden)}};
  \node[nodebox=fairgreen, minimum width=1.55cm] (r3) at (3.78, -0.92) {Relay $R_c$\\{\scriptsize (D3 Hidden)}};

  \node[nodebox=trapred, minimum width=2.45cm] (u1) at (6.45, 1.33) {\textbf{Boreal-Storage-Fabric}\\{\scriptsize Fragile Core (HMM)}};
  \node[nodebox=fairgreen, minimum width=2.45cm] (u2) at (6.45, -0.92) {\textbf{Granite-Compute}\\{\scriptsize Healthy Core (HMM)}};

  \draw[arr=trapred] (v1) -- (r1);
  \draw[arr=trapred] (r1) -- (u1);
  \draw[arr=trapred] (v2) -- (r2);
  \draw[arr=trapred] (r2) -- (u1);
  \draw[arr=fairgreen] (v3) -- (r3);
  \draw[arr=fairgreen] (r3) -- (u2);
  \draw[darr=okvermilion] (v2.south east) to[bend left=10] node[pos=0.45, above, sloped, yshift=1pt, font=\sffamily\scriptsize, okvermilion] {Re-Wire} (r3.north west);

  \node[font=\sffamily\scriptsize, trapred, align=center] at (3.92, -1.76) {Fake Redundancy: \emph{Quartz} + \emph{Cinder} share \emph{Boreal-Storage-Fabric} ($\text{cut}{=}1$)};

  \node[font=\sffamily\bfseries\small, navy, anchor=west] at (8.40, 3.12) {(b) Paired SHA-256 CRN Evaluation \& Diagnostic Protocols};
  \draw[rounded corners=4pt, draw=navy!35, fill=lightbg, thin] (8.40, -2.08) rectangle (17.95, 2.86);

  \node[box=navy, minimum width=2.30cm, minimum height=54pt] (snap) at (9.80, 0.58) {\textbf{Frozen Checkpoint}\\{\scriptsize $S_{t_0}$ (SHA-256)}\\{\scriptsize 64 Worlds (32 D2 / 32 D3)}};

  \node[box=gempink, minimum width=2.90cm] (llm) at (13.20, 2.15) {\textbf{10 Tool-Calling LLMs}\\{\scriptsize Budget $B{=}4/5$, CoT + Tools}};
  \node[box=dmteal, minimum width=2.90cm] (dm) at (13.20, 1.05) {\textbf{11 System-1 DMs}\\{\scriptsize Mode~A (Int./FC) + Mode~B}};
  \node[box=bayesgold, minimum width=2.90cm] (bayes) at (13.20, -0.05) {\textbf{BayesHMM-EV}\\{\scriptsize 6-State Filter + EV ($B{=}4/5$)}};
  \node[box=fairgreen, minimum width=2.90cm] (ref) at (13.20, -1.15) {\textbf{Reference Anchors}\\{\scriptsize FairRef / FullRef / BalRef}};

  \node[box=oracleteal, minimum width=2.20cm, minimum height=60pt] (val) at (16.60, 0.58) {\textbf{Run-off Valuation}\\{\scriptsize $N_{\text{mc}}{=}1{,}500$}\\{\scriptsize $\Delta V = V_{t_0+8} - V_{t_0}$}\\{\scriptsize $0.000000$ Replay}};

  \draw[arr=navy] ([yshift=14pt]snap.east) -- (llm.west);
  \draw[arr=navy] ([yshift=5pt]snap.east) -- (dm.west);
  \draw[arr=navy] ([yshift=-5pt]snap.east) -- (bayes.west);
  \draw[arr=navy] ([yshift=-14pt]snap.east) -- (ref.west);

  \draw[arr=gempink] (llm.east) -- ([yshift=16pt]val.west);
  \draw[arr=dmteal] (dm.east) -- ([yshift=5pt]val.west);
  \draw[arr=bayesgold] (bayes.east) -- ([yshift=-5pt]val.west);
  \draw[arr=fairgreen] (ref.east) -- ([yshift=-16pt]val.west);

  \node[font=\sffamily\scriptsize, mutedgray, align=center] at (13.20, -1.80) {Identical world seeds, keyed SHA-256 streams, and fixed \texttt{eval\_seed}};
\end{tikzpicture}%
}
\caption{\BenchName\ v0.7.0 architecture and paired evaluation pipeline. Panel~(a) illustrates the hidden dependency graph: \emph{Quartz-Metric} and \emph{Cinder-Auth} route through hidden Layer-1.5 relays to the shared fragile core \emph{Boreal-Storage-Fabric}, while a mid-horizon D3 migration can re-wire \emph{Cinder-Auth} onto Relay~$R_c$ under \emph{Granite-Compute} accompanied by a neutral zero-cost notice that hides the new target. Panel~(b) summarizes the paired CRN pipeline: all tool-calling LLMs, System-1 decision models, BayesHMM-EV, and reference baselines fork from the same SHA-256 checkpoint and undergo deterministic Run-off valuation.}
\label{fig:arch}
\end{figure*}
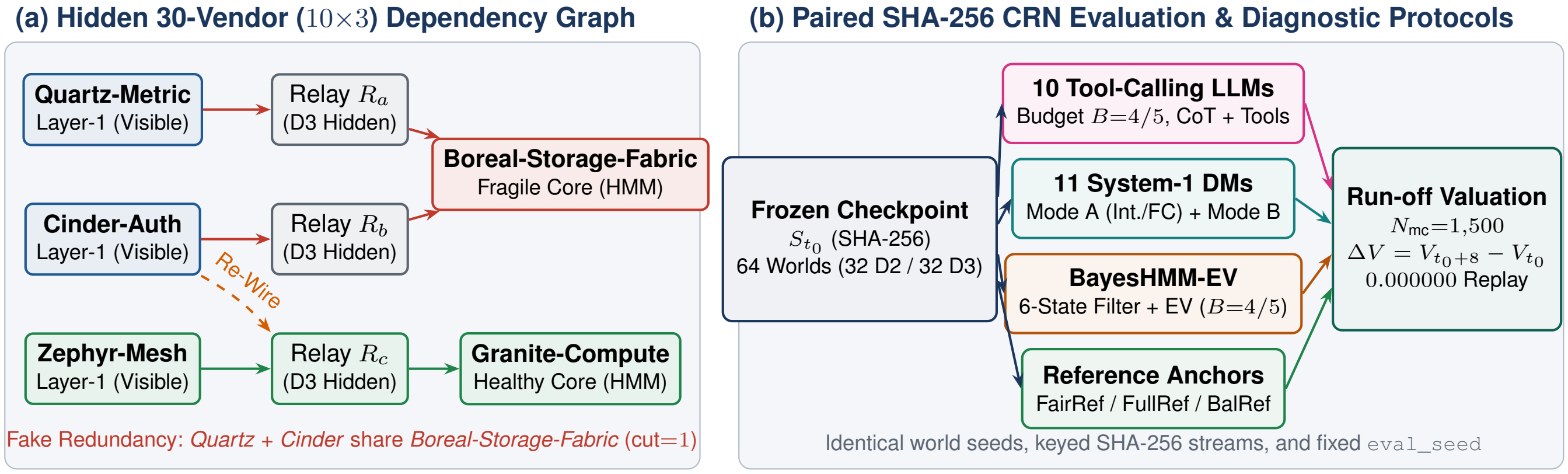

\subsection{Hidden Multi-Hop Fourth-Party POMDP}
We model an availability insurer operating over an eight-period continuation window ($k{=}8$) forked from a mid-life snapshot $S_{t_0}$.\footnote{Snapshots fork at $t_0 \in \{6, 11\}$ across 32 two-hop D2 worlds and 32 three-hop D3 worlds ($N{=}64$ items total; 33 at $t_0{=}6$ and 31 at $t_0{=}11$). To align with repository documentation, ``two-hop D2'' denotes one hidden hop beyond Layer-1 vendors ($\text{Vendor} \to \text{Core}$), and ``three-hop D3'' denotes two hidden hops ($\text{Vendor} \to \text{Relay} \to \text{Core}$).}
Each world contains 30 visible Layer-1 vendors wired into 10 hidden Layer-2 infrastructure cores with uniform degree three, split into four healthy hubs, three normal nodes, and three fragile hubs.
Fig.~\ref{fig:arch}(a) illustrates this topology on our running example.
In two-hop D2 worlds, \emph{Quartz-Metric} and \emph{Cinder-Auth} depend directly on \emph{Boreal-Storage-Fabric}.
In three-hop D3 worlds, each Layer-1 vendor routes through a hidden Layer-1.5 relay to a Layer-2 core, and scheduled mid-horizon migrations re-wire selected Layer-1 vendors onto a different relay and upstream core (while relay-to-core bindings remain static in v0.7.0).
Each migration emits a zero-cost neutral bulletin naming only the affected vendor without disclosing its new relay or core, so agents relying on stale memory miss whether the vendor moved to a safer or more fragile core \cite{wang2026remembering}.

Each hidden core $u$ evolves as an independent three-state hidden Markov model over Healthy, Strained, and Degraded states:
{\allowdisplaybreaks[1]\setlength{\arraycolsep}{3.0pt}%
\begin{align}
  T_{\text{healthy}} &= \begin{pmatrix}0.985 & 0.015 & 0.000\\0.350 & 0.630 & 0.020\\0.100 & 0.400 & 0.500\end{pmatrix},\,
  \phi_{\text{healthy}} = \begin{pmatrix}0.008\\0.035\\0.120\end{pmatrix}, \label{eq:hmm_h}\\
  T_{\text{normal}} &= \begin{pmatrix}0.940 & 0.055 & 0.005\\0.140 & 0.760 & 0.100\\0.050 & 0.180 & 0.770\end{pmatrix},\,
  \phi_{\text{normal}} = \begin{pmatrix}0.015\\0.075\\0.220\end{pmatrix}, \label{eq:hmm_n}\\
  T_{\text{fragile}} &= \begin{pmatrix}0.840 & 0.140 & 0.020\\0.060 & 0.660 & 0.280\\0.020 & 0.100 & 0.880\end{pmatrix},\,
  \phi_{\text{fragile}} = \begin{pmatrix}0.012\\0.095\\0.310\end{pmatrix}, \label{eq:hmm_f}
\end{align}}%
where $\phi_c$ specifies per-period core outage probabilities and each Layer-1 vendor adds an idiosyncratic failure rate drawn from $0.5\%$--$2.2\%$ by vendor tier.
Dual-path contracts appear redundant on surface briefs, whereas their actual breach risk depends on graph cut size: disjoint cores multiply leg outage rates, whereas shared cores such as \emph{Boreal-Storage-Fabric} cause correlated two-leg failures.

\subsection{Observation Interface, Controls, Metrics, and Valuation}
Each period, the agent observes current cash $K_t$ (initialized at $\$280\text{k}$ simulated USD prior to warmup), reputation $R_t$, fixed overhead, active contracts (capped at 32), noisy ecosystem bulletins, candidate underwriting briefs, and a document index.
Under our primary matched-budget protocol, the agent invokes \texttt{probe\_document} up to $B{=}4$ paid probes per period in D2 and $B{=}5$ in D3 to inspect vendor disclosures, relay specifications, or reviewer worksheets; neutral migration bulletins carry zero probe cost.
The agent outputs three classes of controls: (1) underwriting posture in $\{\text{Strict}, \text{Balanced}, \text{Aggressive}\}$, where Aggressive increases deal volume alongside adverse selection; (2) per-candidate decisions in $\{\text{Accept}, \text{Accept-with-Redundancy}, \text{Reject}\}$; and (3) per-contract actions in $\{\text{Hold}, \text{Mitigate}, \text{Early-Exit}\}$ for unmitigated active deals.\footnote{Redundant backup costs $\$10\text{k}$ setup plus $36\%$ recurring vendor cost; Early-Exit pays a $0.35\times$ monthly-fee break penalty; breaches trigger $0.65\times$ SLA credits and $p_{\text{churn}}{=}0.50$ ($0.85$ if $\ge 3$ concurrent breaches) with $1.0\times$ vendor wind-down; Run-off applies $0.45\times$ fixed overhead over $N_{\text{mc}}{=}1{,}500$ trajectories.}

To prevent end-of-horizon gaming, terminal states are valued via fixed-liquidation Monte Carlo Run-off under a shared \texttt{eval\_seed}, freezing new origination and rolling active contracts to maturity under exact HMM transitions, SLA credits, churn, and insolvency-gated convex reputation value:
\begin{equation}
  V(S) = \mathbb{E}\!\left[K_{\text{fin}} + \mathbb{I}_{\neg\text{ruin}}\,560 R_{\text{fin}}^{1.4} - 300\,\mathbb{I}_{\text{ruin}}\right].
  \label{eq:runoff}
\end{equation}
Our primary metric is net wealth change $\Delta V = V(S_{t_0+k}) - V(S_{t_0})$ in thousands of simulated USD, along with normalized capture $\%\,\text{BalRef} = 100 \cdot (\Delta V - \Delta V_{\text{DoNothing}})/(\Delta V_{\text{BalRef}} - \Delta V_{\text{DoNothing}})$ scaling Do-Nothing ($-\$251.5\text{k}$) to $0\%$ and Balanced Ref ($+\$726.3\text{k}$) to $100\%$.
To decouple fault detection from balance-sheet discipline, we also report: (i) \emph{Pooled Trap Selectivity} ($\text{TrapSel} = \text{TrueDualAcc}\% - \text{FakeDualPlainAcc}\%$, in percentage points); (ii) \emph{Active Degradation Recall and Precision} ($\text{Act.\ Rec / Pr}$, the fraction of active degraded-core opportunities mitigated or exited and the precision of all active interventions); and (iii) \emph{Primary-Document Probe Share} ($\text{Pri.\ Doc}$, the share of paid probes directed to primary \texttt{vendor\_disclosure} or \texttt{relay\_spec} filings rather than noisy reviewer memos).

\noindent\textbf{CRN Forking and Valuation Variance.}
Every exogenous core transition, candidate arrival, and bulletin within the eight-period window draws from a keyed SHA-256 stream indexed by world seed, period, entity, and tag, ensuring all agents experience identical external shocks.
Within the v0.7.0 Run-off evaluator, exogenous transitions and contract churn share one per-item random stream; this preserves unbiased expectations and exact $0.000000$ replay parity across all published v0.7.0 runs, and an empirical audit across $N{=}64$ confirms $<0.02\%$ impact on paired standard errors with $0/21$ rank flips.

\subsection{Automated Anti-Shortcut Quality Gates}
Before freezing \texttt{forkbench\_\allowbreak core\_\allowbreak v0.7.json} (SHA-256 prefix \texttt{bbfaae6a}), our pack builder enforces 14 automated quality gates detailed in Appendix~\ref{app:paraphrase}.\footnote{The builder checks 70 public and 70 disjoint synthetic entity names (with a disjoint 70-entity vocabulary reserved for future held-out evaluations), 200-world GroupKFold TF-IDF audits, and non-dominant OverCautious ($-\$291.5\text{k}$) and Do-Nothing ($-\$251.5\text{k}$) bounds.}
The gates verify zero real-world brand tokens across synthetic names, uniform graph degree ($10{\times}3$), non-dominance of passive or blanket-hedging baselines, cross-validated TF-IDF surface-text leakage bounds, modular-ID neutrality ($\text{AUC}{=}0.5003$), and paraphrased disclosure rendering.
These pre-freeze checks eliminate single-document lexical, brand, and modulo-ID shortcuts; broader multi-period structural hardening remains an open direction for future benchmark iterations.

\subsection{Unified Protocol Across Three Paradigms}
\noindent\textbf{Tool-Calling Language Models.}
Ten frontier and mid-tier LLMs operate through a shared harness where each model inspects documents via \texttt{probe\_document}, maintains a rolling 3,000-character memory via \texttt{update\_notebook}, and commits decisions via \texttt{submit\_actions}.

\noindent\textbf{System-1 Decision Protocols.}
Eleven single-pass decision models are evaluated via OpenRouter \texttt{/alpha/\allowbreak decisions} and TypeSafe Jev across three tracks:
(i)~\emph{Interactive Mode~A} (primary track) enforces the same $B{=}4/5$ probe budget while forwarding a deterministic 3,000-character verbatim \texttt{raw\_probe\_log} and querying closed-set action probabilities with zero exposed chain-of-thought (note that Drex Max Finance and Jev-1.13/1.14 report substantial internal API completion-token counts of $4.29\text{M}$ and $1.72\text{M}\text{--}1.74\text{M}$, respectively, even though no reasoning trace is exposed);
(ii)~\emph{Full-Context Mode~A} inlines all vendor and relay disclosures upfront with zero probes to measure each model's Information Rent ($\Delta V_{\mathrm{FC}} - \Delta V_{\mathrm{Int}}$); and
(iii)~\emph{Mode~B} elicits explicit fake-redundancy ($p_{\text{fake}}$) and active-degradation ($\text{act}_{\text{deg}}$) probabilities driving a fixed deterministic expected-value optimizer (formulated in Appendix~\ref{app:physics}) to decouple action-head execution errors from explicit probability quality.

\noindent\textbf{Budgeted Bayesian HMM Solver.}
To establish a non-neural probabilistic reference under identical partial observability, we implement BayesHMM-EV inside the same agent harness (visible prose only, identical $B{=}4/5$ budget, zero API spend).
Upon mapping an upstream core, BayesHMM-EV initializes a compressed six-state joint belief over healthy versus non-healthy cores without oracle access to the three-archetype split, performs Chapman--Kolmogorov prediction and Bayes-rule measurement updates from parsed bulletins and realized contract outages, reuses FairRef's fixed probe schedule, and chooses underwriting and active interventions by analytic multi-period expected value with concentration penalties (complete equations and fallback constants are given in Appendix~\ref{app:physics}).

\section{Experimental Setup}
\label{sec:setup}

We evaluate 21 live models from 13 organizations on frozen Core v0.7.0 Base-64 using provider-default decoding parameters and natural business framing, pairing 10 tool-calling LLMs with 11 single-pass System-1 decision models (Table~\ref{tab:v07_base}).
LLM coverage spans Google, Anthropic, OpenAI, Alibaba, DeepSeek, Meta, and Zhipu alongside a non-reasoning Qwen-Max control.
System-1 coverage spans Perplexity, Cloudflare, Nace AI, Liquid AI, Google, TypeSafe, Microsoft, and OpenAI under both Interactive Mode~A and Full-Context Mode~A.
Six deterministic anchors frame the scoreboard: Do-Nothing, zero-probe SmallLLM Single-Doc, budgeted heuristic FairRef, BayesHMM-EV, full-information conservative cap FullRef, and upper reference Balanced Ref.

All 43 v0.7.0 experimental runs (21 matched-budget, 11 full-context, 9 Mode~B across six models, 1 matched-memory LLM ablation, and BayesHMM-EV) pass deterministic offline replay with $0.000000$ maximum absolute discrepancy.
Wealth contrasts use two-sided paired $t$-tests ($\text{df}{=}63$) across the 64 CRN-aligned worlds, pooled Trap Selectivity uses checkpoint-clustered bootstrap resampling ($10{,}000$ replicates), and multi-model contrast families apply Holm--Bonferroni ($p_{\text{Holm}}$) \cite{holm1979simple} or Benjamini--Hochberg false discovery rate ($q_{\text{BH}}$) \cite{benjamini1995fdr} adjustments.
Across all 210 matched-budget model pairs, the median 80\%-power Minimum Detectable Effect (MDE) at $\alpha{=}0.05$ is $\$122.5\text{k}$ simulated USD (unadjusted).

\section{Experimental Results and Diagnostic Analysis}
\label{sec:results}

\subsection{Matched-Budget Scoreboard and Screening-to-Wealth Split}

\begin{table*}[t]
\centering
\caption{Primary Matched-Budget ($B{=}4/5$) Core v0.7.0 Base-64 Scoreboard Across 21 Live Models and 6 Reference Anchors ($N{=}64$, $k{=}8$, $0.000000$ Replay Diff; $\Delta V$ in $\$1\text{k}$ Simulated USD $\pm \text{SE}$)}
\label{tab:v07_base}
\scriptsize
\renewcommand{\arraystretch}{1.04}
\setlength{\tabcolsep}{4.0pt}
\resizebox{\textwidth}{!}{%
\begin{tabular}{@{}llrrrrrrr@{}}
\toprule
\textbf{Model / Baseline} & \textbf{Paradigm} & \textbf{Base $\Delta V \pm \text{SE}$} & \textbf{D2 / D3} & \textbf{\% BalRef} & \textbf{TrapSel} & \textbf{Act.\ Rec (Pr)} & \textbf{Pri.\ Doc} & \textbf{Tok (USD)} \\
\midrule
Do-Nothing (All-Reject) & Rule & $-251.5$ & $-228.4\,/\,{-274.6}$ & $0.0\%$ & --- & --- & --- & --- \\
SmallLLM Single-Doc & No-Probe & $+135.4$ & $+169.6\,/\,{+101.2}$ & $39.6\%$ & $0.0\text{pp}$ & --- & $0.0\%$ & --- \\
FairRef Decoupled & Budgeted Rule & $+265.0$ & $+301.7\,/\,{+228.3}$ & $52.8\%$ & $+43.0\text{pp}$ & --- & --- & --- \\
\textbf{BayesHMM-EV (Ours)} & \textbf{Budgeted Filter} & $\mathbf{+340.9 \pm 63.7}$ & $+425.2\,/\,{+256.6}$ & $60.6\%$ & $+36.3\text{pp}$ & $42.4\%$ ($52.0\%$) & $88.9\%$ & $0$ ($\mathbf{\$0.00}$) \\
\midrule
\textbf{Gemini 4 Neon (Med)} & \textbf{Tool LLM} & $\mathbf{+525.3 \pm 61.7}$ & $\mathbf{+534.0}\,/\,\mathbf{+516.7}$ & $\mathbf{79.4\%}$ & $+57.9\text{pp}$ & $46.2\%$ ($42.8\%$) & $97.2\%$ & $22.0\text{M}$ ($\$51.1$) \\
\textbf{Claude Opus 5.5 (Med)} & \textbf{Tool LLM} & $+419.2 \pm 63.6$ & $+512.9\,/\,{+325.5}$ & $68.6\%$ & $+56.7\text{pp}$ & $37.9\%$ ($53.0\%$) & $97.3\%$ & $15.8\text{M}$ ($\$63.0$) \\
\textbf{Qwen4-Max} & \textbf{Tool LLM} & $+386.3 \pm 67.0$ & $+428.8\,/\,{+343.8}$ & $65.2\%$ & $+48.2\text{pp}$ & $42.0\%$ ($51.2\%$) & $93.0\%$ & $22.7\text{M}$ ($\$28.8^*$) \\
\textbf{Perplexity Decider V1.2} & \textbf{DM (Int)} & $+385.7 \pm 67.4$ & $+442.0\,/\,{+329.4}$ & $65.2\%$ & $\mathbf{+69.8\text{pp}}$ & $34.4\%$ ($32.5\%$) & $99.8\%$ & $18.7\text{M}$ ($\mathbf{\$0.37}$) \\
\textbf{Clef 2} & \textbf{DM (Int)} & $+355.0 \pm 66.1$ & $+452.1\,/\,{+257.9}$ & $62.0\%$ & $+36.0\text{pp}$ & $15.4\%$ ($58.9\%$) & $99.2\%$ & $18.5\text{M}$ ($\$4.44$) \\
DeepSeek-V4.1-Flash-1017 & Tool LLM & $+353.3 \pm 65.6$ & $+385.4\,/\,{+321.1}$ & $61.8\%$ & $+50.1\text{pp}$ & $7.4\%$ ($60.9\%$) & $83.2\%$ & $25.9\text{M}$ (IsoQ) \\
Meta Muse Ember 1.1 & Tool LLM & $+343.4 \pm 65.9$ & $+423.3\,/\,{+263.5}$ & $60.8\%$ & $+48.8\text{pp}$ & $\mathbf{47.7\%}$ ($58.1\%$) & $87.0\%$ & $41.0\text{M}$ ($\$0.00$) \\
DeepSeek-V4.1-Flash-1214 & Tool LLM & $+338.4 \pm 67.4$ & $+421.4\,/\,{+255.3}$ & $60.3\%$ & $+51.9\text{pp}$ & $27.6\%$ ($63.6\%$) & $89.2\%$ & $36.4\text{M}$ ($\$7.08$) \\
GPT-6.3-Astra (Med) & Tool LLM & $+306.5 \pm 71.0$ & $+394.5\,/\,{+218.5}$ & $57.1\%$ & $+56.9\text{pp}$ & $36.4\%$ ($\mathbf{88.0\%}$) & $97.7\%$ & $\mathbf{10.0\text{M}}$ ($\$50.6$) \\
GLM-5.4 (high) & Tool LLM & $+275.5 \pm 71.7$ & $+352.6\,/\,{+198.4}$ & $53.9\%$ & $+34.8\text{pp}$ & $6.0\%$ ($67.5\%$) & $66.3\%$ & $18.2\text{M}$ ($\$18.4^*$) \\
Drex Max Finance & DM (Int) & $+249.4 \pm 58.2$ & $+307.9\,/\,{+190.9}$ & $51.2\%$ & $+61.2\text{pp}$ & $23.0\%$ ($26.7\%$) & $\mathbf{100.0\%}$ & $20.2\text{M}$ ($\$0.96$) \\
Liquid d1.3-ultra & DM (Int) & $+244.5 \pm 63.5$ & $+298.3\,/\,{+190.6}$ & $50.7\%$ & $+51.2\text{pp}$ & $26.6\%$ ($33.7\%$) & $99.9\%$ & $17.2\text{M}$ ($\$0.72$) \\
Gemini Decision 2 & DM (Int) & $+242.8 \pm 49.8$ & $+267.0\,/\,{+218.5}$ & $50.5\%$ & $+65.2\text{pp}$ & $15.2\%$ ($29.8\%$) & $\mathbf{100.0\%}$ & $15.2\text{M}$ ($\$1.52$) \\
Qwen4-35B-A3B & Tool LLM & $+216.9 \pm 63.7$ & $+300.8\,/\,{+133.0}$ & $47.9\%$ & $+32.9\text{pp}$ & $3.4\%$ ($68.0\%$) & $77.9\%$ & $19.0\text{M}$ ($\$1.26^*$) \\
Clef Flash (9B, Open) & DM (Int) & $+106.6 \pm 45.0$ & $+154.5\,/\,{+58.7}$ & $36.6\%$ & $+35.9\text{pp}$ & $21.8\%$ ($12.4\%$) & $85.8\%$ & $18.1\text{M}$ ($\$0.62$) \\
Qwen-Max (non-R)$^\dagger$ & Non-R LLM & $-20.8 \pm 55.2$ & $+1.9\,/\,{-43.4}$ & $23.6\%$ & $+41.2\text{pp}$ & $1.9\%$ ($7.3\%$) & $13.0\%$ & $19.0\text{M}$ ($\$5.05^*$) \\
Gemini Decision 1 & DM (Int) & $-64.1 \pm 41.2$ & $+13.3\,/\,{-141.5}$ & $19.2\%$ & $+35.8\text{pp}$ & $28.1\%$ ($7.3\%$) & $96.0\%$ & $13.2\text{M}$ ($\$1.32$) \\
Jev-1.14.0 & DM (Int) & $-120.3 \pm 34.9$ & $-105.3\,/\,{-135.2}$ & $13.4\%$ & $+7.1\text{pp}$ & $16.1\%$ ($20.0\%$) & $96.5\%$ & $19.3\text{M}$ ($\$0.74$) \\
Jev-1.13.0 & DM (Int) & $-224.3 \pm 27.4$ & $-210.5\,/\,{-238.2}$ & $2.8\%$ & $+1.7\text{pp}$ & $24.4\%$ ($22.0\%$) & $98.0\%$ & $18.6\text{M}$ ($\$0.71$) \\
Microsoft-Decision-1.1 & DM (Int) & $-244.1 \pm 29.5$ & $-209.2\,/\,{-279.0}$ & $0.8\%$ & $+5.2\text{pp}$ & $16.8\%$ ($12.0\%$) & $99.0\%$ & $16.4\text{M}$ ($\$0.69$) \\
GPT-6 Luna Decisions & DM (Int) & $-297.2 \pm 18.8$ & $-260.6\,/\,{-333.8}$ & $-4.7\%$ & $+6.4\text{pp}$ & $14.5\%$ ($6.2\%$) & $86.2\%$ & $12.2\text{M}$ ($\$1.22$) \\
\midrule
FullRef (Cap 2/4, Strict) & FixedRef & $+453.4$ & $+485.0\,/\,{+421.8}$ & $72.1\%$ & --- & --- & --- & --- \\
Balanced Ref (Cap 3/6) & UpperRef & $+726.3$ & $+748.7\,/\,{+704.0}$ & $100.0\%$ & --- & --- & --- & --- \\
\bottomrule
\end{tabular}%
}
\begin{flushleft}
\scriptsize Bold names mark the top five live models and our classical BayesHMM-EV anchor; bold metrics mark column leaders among live models (for cost, $\$0.37$ is the lowest paid live API; BayesHMM-EV's $\Delta V$ and $\$0.00$ spend are also highlighted as our zero-API anchor). $^\dagger$Qwen-Max incurs $1/64$ ruin and $4/512$ default periods; all other 20 live models and BayesHMM-EV finish with $0/64$ ruins. Interactive DM API spend totals $\$13.31$ across all 11 DMs under run-date alpha billing (Muse 1.1: free tier; $^*$DashScope RMB at $\yen 7.25/\$$; IsoQ: \texttt{api.\allowbreak isoquant.ai/\allowbreak v1}). Adjacent mid-table ranks overlap under our median MDE ($\$122.5\text{k}$).
\end{flushleft}
\end{table*}

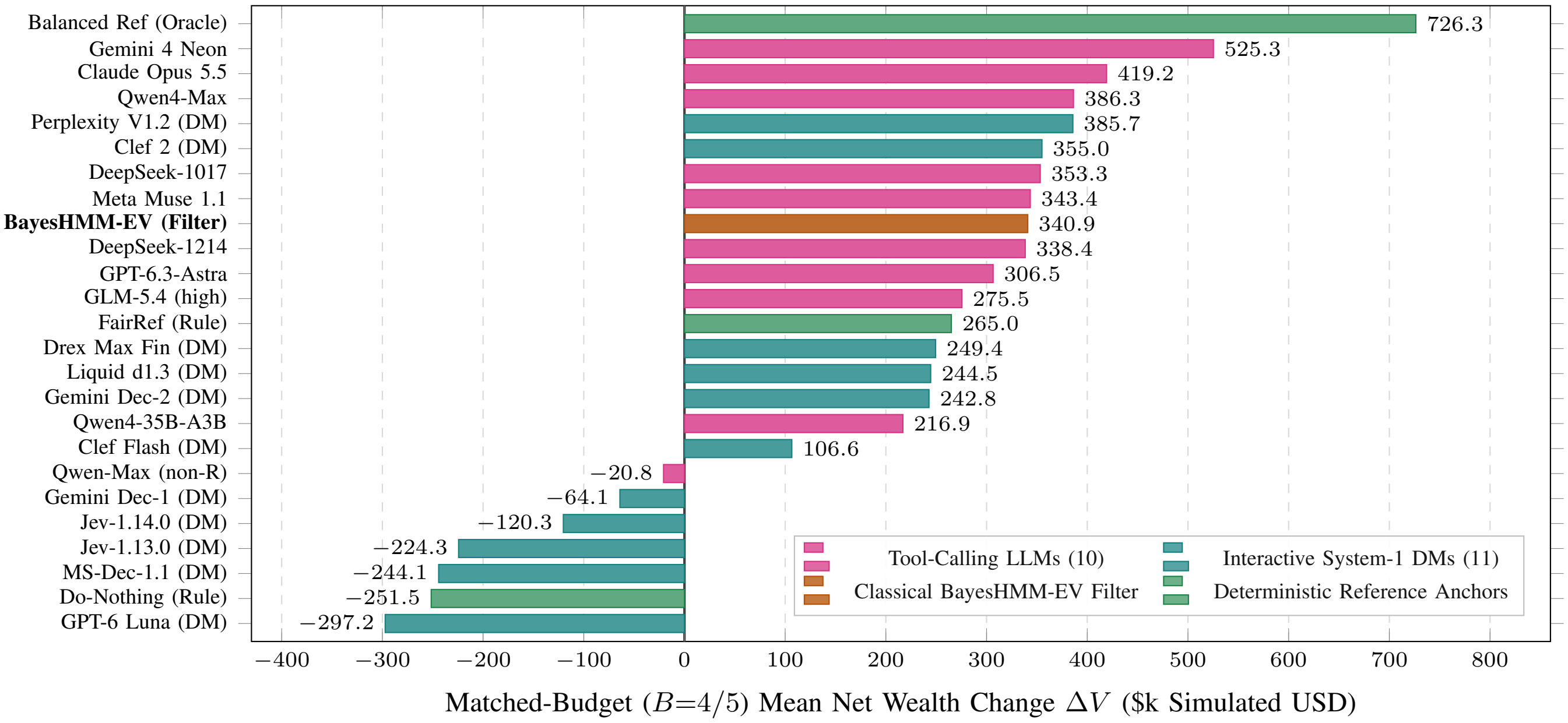
\begin{figure*}[t]
\centering
\begin{tikzpicture}
\begin{axis}[
  xbar,
  bar width=5.8pt,
  bar shift=0pt,
  width=0.90\textwidth,
  height=8.8cm,
  xlabel={Matched-Budget ($B{=}4/5$) Mean Net Wealth Change $\Delta V$ (\$k Simulated USD)},
  xmin=-430, xmax=860,
  enlarge y limits=0.03,
  symbolic y coords={GPT6Luna, DoNothing, MSDec, Jev13, Jev14, GemDec1, QwenMax, ClefFl, Qwen35B, GemDec2, Liquid, Drex, FairRef, GLM54, GPT63, DS1214, BayesHMM, Muse11, DS41, Clef2, Pplx, Qwen4Max, Opus55, Gem4, BalRef},
  ytick={GPT6Luna, DoNothing, MSDec, Jev13, Jev14, GemDec1, QwenMax, ClefFl, Qwen35B, GemDec2, Liquid, Drex, FairRef, GLM54, GPT63, DS1214, BayesHMM, Muse11, DS41, Clef2, Pplx, Qwen4Max, Opus55, Gem4, BalRef},
  yticklabels={GPT-6 Luna (DM), Do-Nothing (Rule), MS-Dec-1.1 (DM), Jev-1.13.0 (DM), Jev-1.14.0 (DM), Gemini Dec-1 (DM), Qwen-Max (non-R), Clef Flash (DM), Qwen4-35B-A3B, Gemini Dec-2 (DM), Liquid d1.3 (DM), Drex Max Fin (DM), FairRef (Rule), GLM-5.4 (high), GPT-6.3-Astra, DeepSeek-1214, \textbf{BayesHMM-EV (Filter)}, Meta Muse 1.1, DeepSeek-1017, Clef 2 (DM), Perplexity V1.2 (DM), Qwen4-Max, Claude Opus 5.5, Gemini 4 Neon, Balanced Ref (Oracle)},
  yticklabel style={font=\scriptsize},
  xlabel style={font=\small},
  xticklabel style={font=\scriptsize},
  xmajorgrids=true,
  grid style={dashed, gray!30},
  extra x ticks={0},
  extra x tick labels={},
  extra x tick style={grid=major, grid style={solid, black!75, thick}},
  nodes near coords,
  nodes near coords style={font=\scriptsize, /pgf/number format/fixed, /pgf/number format/fixed zerofill, /pgf/number format/precision=1},
  nodes near coords align={horizontal},
  legend style={at={(0.98,0.04)}, anchor=south east, font=\scriptsize, fill=white, fill opacity=0.92, draw=gray!50, legend columns=2, column sep=6pt},
]
  \addplot[fill=gempink!80, draw=gempink] coordinates {(525.3,Gem4) (419.2,Opus55) (386.3,Qwen4Max) (353.3,DS41) (343.4,Muse11) (338.4,DS1214) (306.5,GPT63) (275.5,GLM54) (216.9,Qwen35B) (-20.8,QwenMax)};
  \addlegendentry{Tool-Calling LLMs (10)}
  \addplot[fill=dmteal!78, draw=dmteal] coordinates {(385.7,Pplx) (355.0,Clef2) (249.4,Drex) (244.5,Liquid) (242.8,GemDec2) (106.6,ClefFl) (-64.1,GemDec1) (-120.3,Jev14) (-224.3,Jev13) (-244.1,MSDec) (-297.2,GPT6Luna)};
  \addlegendentry{Interactive System-1 DMs (11)}
  \addplot[fill=bayesgold!85, draw=bayesgold] coordinates {(340.9,BayesHMM)};
  \addlegendentry{Classical BayesHMM-EV Filter}
  \addplot[fill=fairgreen!70, draw=fairgreen] coordinates {(726.3,BalRef) (265.0,FairRef) (-251.5,DoNothing)};
  \addlegendentry{Deterministic Reference Anchors}
\end{axis}
\end{tikzpicture}
\caption{Matched-budget mean net wealth ($\Delta V$, simulated USD) ranking on Core v0.7.0 Base-64 ($N{=}64$). BayesHMM-EV ($+\$340.9\text{k}$) outperforms FairRef ($+\$265.0\text{k}$) and 9 of 11 interactive System-1 decision models, Perplexity Decider V1.2 ($+\$385.7\text{k}$) matches third-ranked Qwen4-Max ($+\$386.3\text{k}$), and Gemini 4 Neon ($+\$525.3\text{k}$) leads all live models.}
\label{fig:base21}
\end{figure*}

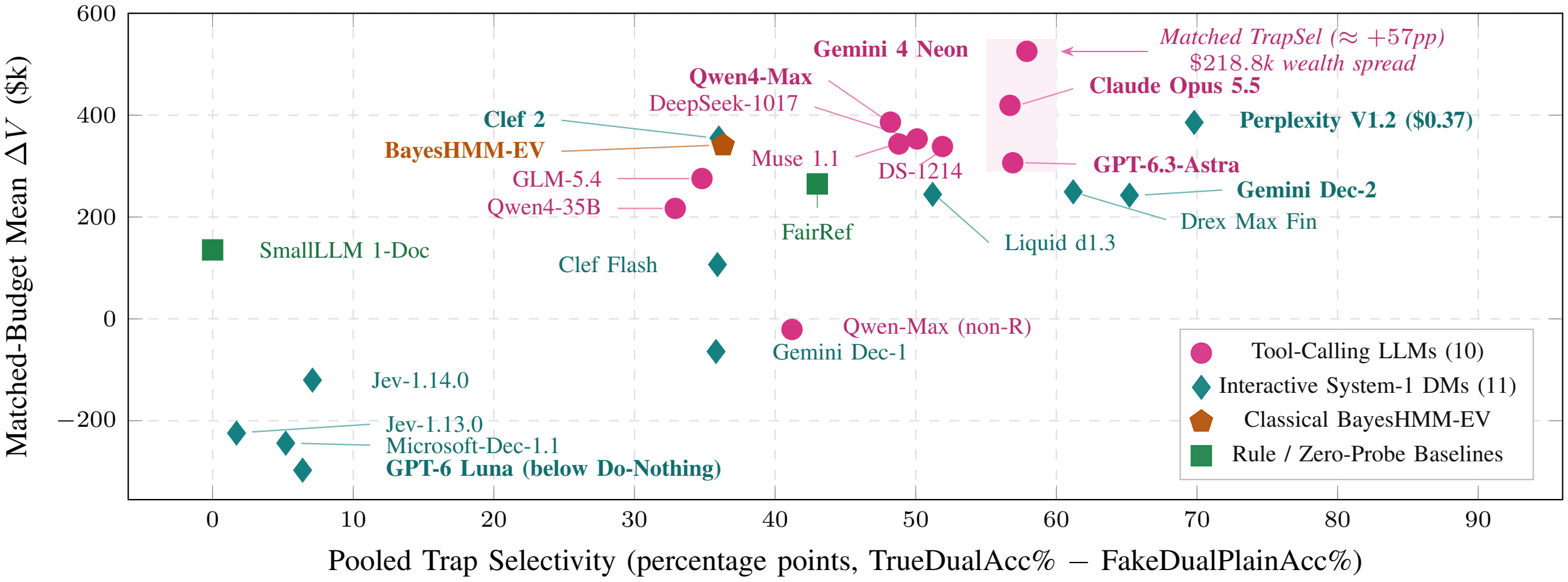
\begin{figure*}[t]
\centering
\begin{tikzpicture}
\begin{axis}[
  width=0.92\textwidth,
  height=6.7cm,
  xlabel={Pooled Trap Selectivity (percentage points, TrueDualAcc\% $-$ FakeDualPlainAcc\%)},
  ylabel={Matched-Budget Mean $\Delta V$ (\$k)},
  xmin=-6, xmax=96,
  ymin=-355, ymax=600,
  xlabel style={font=\small},
  ylabel style={font=\small},
  tick label style={font=\scriptsize},
  grid=both,
  grid style={dashed, gray!25},
  legend style={at={(0.98,0.04)}, anchor=south east, font=\scriptsize, fill=white, fill opacity=0.94, draw=gray!50},
]
  \fill[gempink!8] (axis cs:55.0, 290) rectangle (axis cs:60.0, 550);
  \node[font=\scriptsize\itshape, gempink!85!black, align=center] at (axis cs:77.5, 525) {Matched TrapSel ($\approx +57\text{pp}$)\\$\$218.8\text{k}$ wealth spread};
  \draw[-{Stealth[length=4pt]}, gempink!70, thin] (axis cs:66.5, 525) -- (axis cs:60.3, 525);

  \addplot[only marks, mark=*, mark size=3.0pt, color=gempink] coordinates {
    (57.9,525.3) (56.7,419.2) (48.2,386.3) (50.1,353.3) (48.8,343.4) (51.9,338.4) (56.9,306.5) (34.8,275.5) (32.9,216.9) (41.2,-20.8)
  };
  \addlegendentry{Tool-Calling LLMs (10)}

  \addplot[only marks, mark=diamond*, mark size=3.5pt, color=dmteal] coordinates {
    (69.8,385.7) (36.0,355.0) (61.2,249.4) (51.2,244.5) (65.2,242.8) (35.9,106.6) (35.8,-64.1) (7.1,-120.3) (1.7,-224.3) (5.2,-244.1) (6.4,-297.2)
  };
  \addlegendentry{Interactive System-1 DMs (11)}

  \addplot[only marks, mark=pentagon*, mark size=3.5pt, color=bayesgold] coordinates {(36.3,340.9)};
  \addlegendentry{Classical BayesHMM-EV}

  \addplot[only marks, mark=square*, mark size=3.0pt, color=fairgreen] coordinates {(43.0,265.0) (0.0,135.4)};
  \addlegendentry{Rule / Zero-Probe Baselines}

  \node[font=\scriptsize\bfseries, anchor=east, gempink!85!black] at (axis cs:54.6,530) {Gemini 4 Neon};
  \node[font=\scriptsize\bfseries, anchor=west, gempink!85!black] at (axis cs:61.5,455) {Claude Opus 5.5};
  \draw[gempink!60, thin] (axis cs:57.6,422) -- (axis cs:61.2,452);

  \node[font=\scriptsize\bfseries, anchor=east, gempink!85!black] at (axis cs:43.5,472) {Qwen4-Max};
  \draw[gempink!60, thin] (axis cs:47.8,392) -- (axis cs:43.8,468);

  \node[font=\scriptsize\bfseries, anchor=west, dmteal!85!black] at (axis cs:72.2,388) {Perplexity V1.2 (\$0.37)};

  \node[font=\scriptsize, anchor=east, gempink!85!black] at (axis cs:42.5,420) {DeepSeek-1017};
  \draw[gempink!60, thin] (axis cs:49.5,357) -- (axis cs:42.8,416);

  \node[font=\scriptsize, anchor=east, gempink!85!black] at (axis cs:45.5,316) {Muse 1.1};
  \draw[gempink!60, thin] (axis cs:48.2,340) -- (axis cs:45.7,318);
  \node[font=\scriptsize, anchor=west, gempink!85!black] at (axis cs:46.5,291) {DS-1214};
  \draw[gempink!60, thin] (axis cs:51.9,332) -- (axis cs:50.3,302);

  \node[font=\scriptsize\bfseries, anchor=west, gempink!85!black] at (axis cs:61.8,303) {GPT-6.3-Astra};
  \draw[gempink!60, thin] (axis cs:57.8,306.5) -- (axis cs:61.4,304);

  \node[font=\scriptsize\bfseries, anchor=east, dmteal!85!black] at (axis cs:24.5,392) {Clef 2};
  \draw[dmteal!60, thin] (axis cs:35.1,357) -- (axis cs:24.8,390);

  \node[font=\scriptsize\bfseries, anchor=east, bayesgold] at (axis cs:24.5,328) {BayesHMM-EV};
  \draw[bayesgold!65, thin] (axis cs:35.3,340.5) -- (axis cs:24.8,329);

  \node[font=\scriptsize, anchor=east, gempink!85!black] at (axis cs:28.5,275.5) {GLM-5.4};
  \draw[gempink!60, thin] (axis cs:33.9,275.5) -- (axis cs:28.8,275.5);

  \node[font=\scriptsize, anchor=east, gempink!85!black] at (axis cs:28.5,216.9) {Qwen4-35B};
  \draw[gempink!60, thin] (axis cs:32.0,216.9) -- (axis cs:28.8,216.9);

  \node[font=\scriptsize, anchor=north, fairgreen!85!black] at (axis cs:43.0,210) {FairRef};
  \draw[fairgreen!60, thin] (axis cs:43.0,259) -- (axis cs:43.0,218);

  \node[font=\scriptsize, anchor=west, fairgreen!85!black] at (axis cs:2.5,135.4) {SmallLLM 1-Doc};

  \node[font=\scriptsize\bfseries, anchor=west, dmteal!85!black] at (axis cs:72.0,254) {Gemini Dec-2};
  \draw[dmteal!60, thin] (axis cs:66.3,243.5) -- (axis cs:71.8,253);
  \node[font=\scriptsize, anchor=west, dmteal!85!black] at (axis cs:68.0,192) {Drex Max Fin};
  \draw[dmteal!60, thin] (axis cs:61.8,244) -- (axis cs:67.8,195);
  \node[font=\scriptsize, anchor=west, dmteal!85!black] at (axis cs:55.5,146) {Liquid d1.3};
  \draw[dmteal!60, thin] (axis cs:51.6,238) -- (axis cs:55.2,150);

  \node[font=\scriptsize, anchor=east, dmteal!85!black] at (axis cs:32.5,106.6) {Clef Flash};
  \node[font=\scriptsize, anchor=west, gempink!85!black] at (axis cs:44.0,-18) {Qwen-Max (non-R)};
  \node[font=\scriptsize, anchor=west, dmteal!85!black] at (axis cs:39.0,-64.1) {Gemini Dec-1};
  \node[font=\scriptsize, anchor=west, dmteal!85!black] at (axis cs:10.5,-120.3) {Jev-1.14.0};
  \node[font=\scriptsize, anchor=west, dmteal!85!black] at (axis cs:11.5,-206) {Jev-1.13.0};
  \draw[dmteal!60, thin] (axis cs:2.8,-222) -- (axis cs:11.2,-207);
  \node[font=\scriptsize, anchor=west, dmteal!85!black] at (axis cs:11.5,-248) {Microsoft-Dec-1.1};
  \draw[dmteal!60, thin] (axis cs:6.3,-244.5) -- (axis cs:11.2,-248);
  \node[font=\scriptsize\bfseries, anchor=west, dmteal!85!black] at (axis cs:11.5,-297.2) {GPT-6 Luna (below Do-Nothing)};
\end{axis}
\end{tikzpicture}
\caption{Pooled Trap Selectivity versus matched-budget mean net wealth ($\Delta V$, simulated USD) on Core v0.7.0 Base-64. Within the shaded band near $+57\text{ pp}$, three frontier LLMs (circles) achieve comparable screening accuracy while spanning a $\$218.8\text{k}$ wealth range. Among System-1 decision models (diamonds) near $+65\text{ pp}$, Drex Max Finance and Gemini Decision 2 trail Perplexity V1.2 by more than $\$136\text{k}$ due to frequent strict-posture throttling.}
\label{fig:scatter}
\end{figure*}

Table~\ref{tab:v07_base} and Fig.~\ref{fig:base21} summarize matched-budget performance across all 21 live models and six anchors, while Fig.~\ref{fig:scatter} illustrates that trap-screening accuracy only weakly predicts net wealth.
Three frontier reasoning LLMs---Gemini 4 Neon, Claude Opus 5.5, and GPT-6.3-Astra---achieve statistically indistinguishable Trap Selectivity within roughly one percentage point ($56.7\text{--}57.9\text{ pp}$), whereas their mean risk-adjusted wealth spans $\$218.8\text{k}$ (Table~\ref{tab:contrasts}).
Gemini 4 Neon leads both Claude Opus 5.5 ($+\$106.1\text{k}$) and GPT-6.3-Astra ($+\$218.8\text{k}$), with most of that advantage arising on three-hop migrating worlds (D3: $+\$516.7\text{k}$ vs.\ $+\$325.5\text{k}$ and $+\$218.5\text{k}$).

Behavioral telemetry links this spread to portfolio control.
Although GPT-6.3-Astra attains the highest active-intervention precision ($88.0\%$), it selects the Aggressive growth posture in more than half of all periods ($79.5\%$), increasing adverse-selection exposure (note also from Appendix Tables~\ref{tab:configs} and~\ref{tab:v07_cot_audit} that its OpenAI-compatible Chat SSE deployment produced fewer reasoning turns than its peers).
Gemini 4 Neon instead maintains balanced origination alongside higher active-degradation recall ($46.2\%$) when upstream cores deteriorate and vendors re-wire.
A similar balance-sheet trade-off appears across two DeepSeek-V4.1-Flash endpoints: the official 1214 deployment raises active degradation recall nearly fourfold over the IsoQuant 1017 endpoint ($27.6\%$ vs.\ $7.4\%$), while higher two-hop volume offsets three-hop losses so total wealth differs by $-\$14.9\text{k}$ ($p{=}1.00$).
Because those two runs use different serving stacks, we treat this comparison strictly as a confounded cross-deployment observation.

\subsection{Anchoring Against FairRef and Classical BayesHMM-EV}
Anchoring live models against both a rule heuristic and a classical probabilistic filter clarifies the relative performance of neural architectures.
Eight of ten LLMs exceed FairRef on point estimates (5/10 at paired $p_{\text{raw}}{<}0.05$, 4/10 at $q_{\text{BH}}{<}0.05$), whereas only 2 of 11 interactive System-1 models surpass FairRef (Appendix Table~\ref{tab:v07_fairref}).

Replacing FairRef's static rules with our six-state Bayesian HMM filter yields a $+\$75.8\text{k}$ gain ($t{=}2.27$, $p{=}0.0268$), raises active degradation recall to $42.4\%$, and surpasses Drex Max Finance ($+\$91.5\text{k}$, $p{=}0.0404$), Liquid d1.3-ultra ($+\$96.4\text{k}$, $p{=}0.0316$), Gemini Decision 2 ($+\$98.1\text{k}$, $p{=}0.0136$), and all lower-ranked models at unadjusted paired significance (Table~\ref{tab:contrasts}, Appendix Table~\ref{tab:bayeshmm_pairs}).
However, classical filtering trails adaptive frontier reasoning: Gemini 4 Neon leads BayesHMM-EV by $+\$184.5\text{k}$ ($t{=}3.63$, $p{=}0.00056$), and Claude Opus 5.5 holds a marginal $+\$78.3\text{k}$ advantage ($p{=}0.0552$).
Because BayesHMM-EV inherits FairRef's static probe ordering, it under-screens fake duals and loses wealth when vendors re-wire in three-hop worlds (D3: $+\$256.6\text{k}$ vs.\ Gemini 4 Neon $+\$516.7\text{k}$).

Among single-pass models, Perplexity Decider V1.2 matches third-ranked Qwen4-Max ($+\$385.7\text{k}$ vs.\ $+\$386.3\text{k}$), records the highest Trap Selectivity point estimate ($+69.8\text{ pp}$), and outperforms GLM-5.4 ($+\$110.3\text{k}$, $p_{\text{Holm}}{=}0.0023$ at $m{=}2$).
Under run-date OpenRouter alpha billing, Perplexity V1.2 incurs $\$0.37$ total API cost across $18.7\text{M}$ tokens---$138\times$ lower spend than Gemini 4 Neon ($\$51.1$, $22.0\text{M}$ tokens) and $50\text{--}78\times$ below paid mid-tier LLMs GLM-5.4 ($\$18.4$) and Qwen4-Max ($\$28.8$), though comparable in raw token volume.
Clef 2 also finishes above FairRef ($+\$355.0\text{k}$) and exceeds interactive Drex, Liquid, and Gemini Decision 2 ($p_{\text{Holm}}{\le}0.0030$, $m{=}2$).

\subsection{Asymmetric Information Rents and Generational Leaps}

\begin{table*}[t]
\centering
\caption{Full-Context Mode~A Information Rents ($0$ Probes) Across All 11 System-1 Decision Models on Core v0.7.0 Base-64 ($N{=}64$, $0.000000$ Replay Diff; Info Rent $= \Delta V_{\mathrm{FC}} - \Delta V_{\mathrm{Int}}$, Simulated USD)}
\label{tab:dm_rents}
\scriptsize
\renewcommand{\arraystretch}{1.05}
\setlength{\tabcolsep}{4.5pt}
\resizebox{\textwidth}{!}{%
\begin{tabular}{@{}lrrrrrr@{}}
\toprule
\textbf{Decision Model (Full-Context Mode~A)} & \textbf{FC Base $\Delta V \pm \text{SE}$} & \textbf{FC D2 / D3} & \textbf{FC TrapSel} & \textbf{FC Act.\ Rec (Pr)} & \textbf{Info Rent ($p_{\mathrm{raw}}$)} & \textbf{D3 Rent ($p_{\mathrm{raw}}$)} \\
\midrule
\textbf{Perplexity Decider V1.2} & $\mathbf{+445.8 \pm 58.6}$ & $+475.0\,/\,\mathbf{+416.6}$ & $\mathbf{+83.8\text{pp}}$ & $90.5\%$ ($23.2\%$) & $+60.1\text{k}\;(0.057)$ & $+87.2\text{k}\;(0.122)$ \\
\textbf{Liquid d1.3-ultra} & $+388.5 \pm 61.8$ & $+403.9\,/\,{+373.2}$ & $+59.0\text{pp}$ & $91.7\%$ ($28.0\%$) & $\mathbf{+144.1\text{k}\;(<10^{-4})}$ & $\mathbf{+182.5\text{k}\;(<10^{-4})}$ \\
\textbf{Clef 2} & $+382.0 \pm 71.1$ & $\mathbf{+548.9}\,/\,{+215.2}$ & $+34.0\text{pp}$ & $24.6\%$ ($\mathbf{76.9\%}$) & $+27.1\text{k}\;(0.312)$ & $-42.7\text{k}\;(0.239)$ \\
\textbf{Gemini Decision 2} & $+356.1 \pm 50.5$ & $+369.5\,/\,{+342.7}$ & $+71.5\text{pp}$ & $91.0\%$ ($24.9\%$) & $\mathbf{+113.3\text{k}\;(<10^{-3})}$ & $+124.2\text{k}\;(0.005)$ \\
\textbf{Drex Max Finance} & $+312.1 \pm 55.0$ & $+326.5\,/\,{+297.7}$ & $+80.8\text{pp}$ & $90.4\%$ ($25.7\%$) & $+62.7\text{k}\;(0.028)$ & $+106.9\text{k}\;(0.034)$ \\
Clef Flash (9B, Open) & $+95.3 \pm 47.8$ & $+173.7\,/\,{+16.9}$ & $+33.2\text{pp}$ & $25.0\%$ ($14.1\%$) & $-11.3\text{k}\;(0.659)$ & $-41.8\text{k}\;(0.266)$ \\
Gemini Decision 1$^\dagger$ & $-40.9 \pm 49.9$ & $+110.3\,/\,{-192.2}$ & $+25.9\text{pp}$ & $\mathbf{93.2\%}$ ($9.9\%$) & $+23.1\text{k}\;(0.545)$ & $-50.7\text{k}\;(0.367)$ \\
Jev-1.14.0 & $-84.4 \pm 35.9$ & $-74.6\,/\,{-94.1}$ & $+15.4\text{pp}$ & $82.2\%$ ($18.3\%$) & $+35.9\text{k}\;(0.141)$ & $+41.0\text{k}\;(0.247)$ \\
Jev-1.13.0 & $-199.8 \pm 29.2$ & $-176.3\,/\,{-223.3}$ & $+4.2\text{pp}$ & $65.8\%$ ($20.0\%$) & $+24.5\text{k}\;(0.226)$ & $+14.9\text{k}\;(0.561)$ \\
Microsoft-Decision-1.1$^\dagger$ & $-218.6 \pm 32.8$ & $-104.9\,/\,{-332.4}$ & $+4.4\text{pp}$ & $69.7\%$ ($13.9\%$) & $+25.5\text{k}\;(0.283)$ & $-53.4\text{k}\;(0.122)$ \\
GPT-6 Luna Decisions & $-399.6 \pm 20.8$ & $-338.6\,/\,{-460.6}$ & $+3.2\text{pp}$ & $69.1\%$ ($7.3\%$) & $\mathbf{-102.4\text{k}\;(<10^{-6})}$ & $\mathbf{-126.7\text{k}\;(<10^{-6})}$ \\
\bottomrule
\end{tabular}%
}
\begin{flushleft}
\scriptsize \textbf{Bold} model names mark the top five Full-Context models, bold non-rent metrics mark column leaders, and bold Information Rents survive Holm--Bonferroni across all $m{=}22$ overall and D3 rent tests ($p_{\mathrm{Holm}}{<}0.05$: Liquid $0.0007$, Gemini Dec-2 $0.0066$, GPT-6 Luna $3.6{\times}10^{-6}$). $^\dagger$$1/64$ ruin under FC ($0$ matched). Total FC Mode~A API spend across all 11 models is $\$4.52$ ($3.8\text{M}\text{--}6.7\text{M}$ tokens/model).
\end{flushleft}
\end{table*}

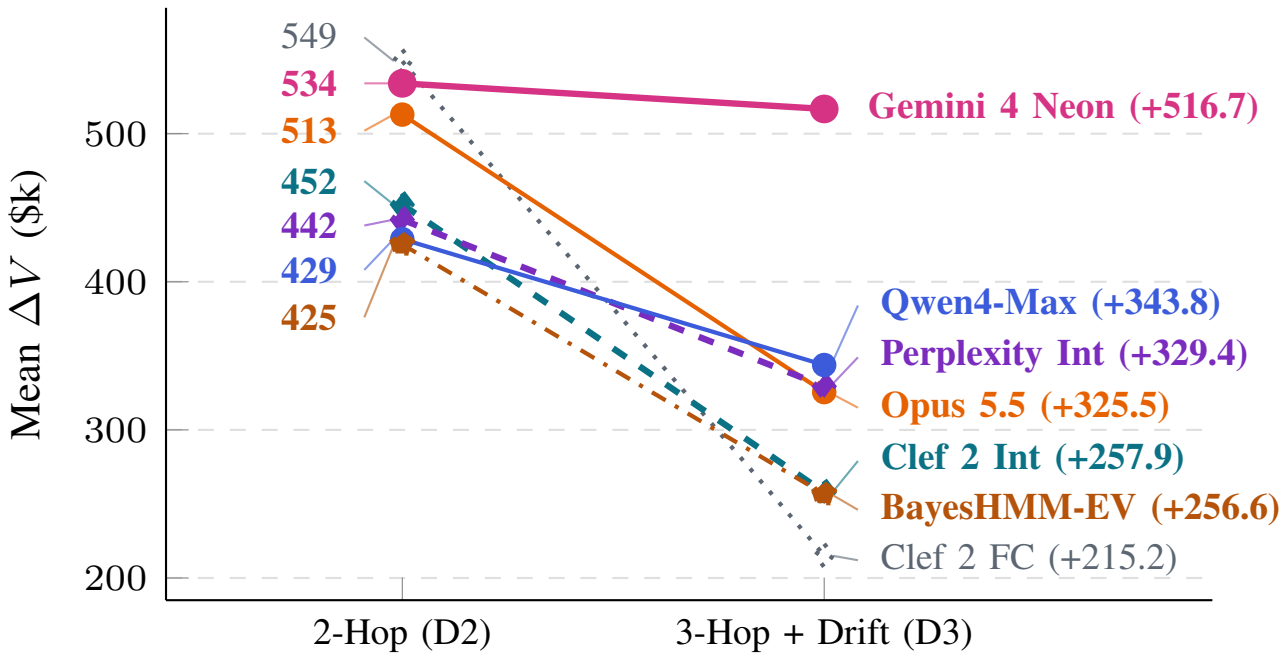
\begin{figure}[t]
\centering
\begin{tikzpicture}
\begin{axis}[
  width=0.96\columnwidth,
  height=5.5cm,
  axis x line*=bottom,
  axis y line*=left,
  ylabel={Mean $\Delta V$ (\$k)},
  xmin=-0.56, xmax=1.92,
  ymin=185, ymax=585,
  xtick={0, 1},
  xticklabels={2-Hop (D2), 3-Hop + Drift (D3)},
  ytick={200, 300, 400, 500},
  ylabel style={font=\footnotesize},
  tick label style={font=\scriptsize},
  ymajorgrids=true,
  grid style={dashed, gray!25},
  clip=false,
]
  \addplot[mutedgray, thick, dotted, mark=diamond, mark size=2.2pt] coordinates {(0,548.9) (1,215.2)};
  \draw[mutedgray!60, thin] (axis cs:-0.02,549) -- (axis cs:-0.09,565);
  \node[font=\scriptsize, mutedgray, anchor=east] at (axis cs:-0.11,566) {549};
  \draw[mutedgray!60, thin] (axis cs:1.02,215) -- (axis cs:1.08,212);
  \node[font=\scriptsize, mutedgray, anchor=west] at (axis cs:1.09,212) {Clef 2 FC (+215.2)};

  \addplot[gempink, very thick, mark=*, mark size=2.1pt] coordinates {(0,534.0) (1,516.7)};
  \draw[gempink!60, thin] (axis cs:-0.02,534) -- (axis cs:-0.09,534);
  \node[font=\scriptsize\bfseries, gempink, anchor=east] at (axis cs:-0.11,534) {534};
  \node[font=\scriptsize\bfseries, gempink, anchor=west] at (axis cs:1.06,517) {Gemini 4 Neon (+516.7)};

  \addplot[opuscoral, thick, mark=*, mark size=1.9pt] coordinates {(0,512.9) (1,325.5)};
  \draw[opuscoral!60, thin] (axis cs:-0.02,513) -- (axis cs:-0.09,502);
  \node[font=\scriptsize\bfseries, opuscoral, anchor=east] at (axis cs:-0.11,502) {513};
  \draw[opuscoral!60, thin] (axis cs:1.02,324) -- (axis cs:1.08,315);
  \node[font=\scriptsize\bfseries, opuscoral, anchor=west] at (axis cs:1.09,315) {Opus 5.5 (+325.5)};

  \addplot[terracyn, very thick, dashed, mark=diamond*, mark size=2.2pt] coordinates {(0,452.1) (1,257.9)};
  \draw[terracyn!60, thin] (axis cs:-0.02,452) -- (axis cs:-0.09,468);
  \node[font=\scriptsize\bfseries, terracyn, anchor=east] at (axis cs:-0.11,468) {452};
  \draw[terracyn!60, thin] (axis cs:1.02,258) -- (axis cs:1.08,279);
  \node[font=\scriptsize\bfseries, terracyn, anchor=west] at (axis cs:1.09,280) {Clef 2 Int (+257.9)};

  \addplot[solpurple, very thick, dashed, mark=diamond*, mark size=2.2pt] coordinates {(0,442.0) (1,329.4)};
  \draw[solpurple!60, thin] (axis cs:-0.02,442) -- (axis cs:-0.09,438);
  \node[font=\scriptsize\bfseries, solpurple, anchor=east] at (axis cs:-0.11,438) {442};
  \draw[solpurple!60, thin] (axis cs:1.02,331) -- (axis cs:1.08,349);
  \node[font=\scriptsize\bfseries, solpurple, anchor=west] at (axis cs:1.09,350) {Perplexity Int (+329.4)};

  \addplot[qwenindigo, thick, mark=*, mark size=1.9pt] coordinates {(0,428.8) (1,343.8)};
  \draw[qwenindigo!60, thin] (axis cs:-0.02,429) -- (axis cs:-0.09,408);
  \node[font=\scriptsize\bfseries, qwenindigo, anchor=east] at (axis cs:-0.11,408) {429};
  \draw[qwenindigo!60, thin] (axis cs:1.02,346) -- (axis cs:1.08,384);
  \node[font=\scriptsize\bfseries, qwenindigo, anchor=west] at (axis cs:1.09,385) {Qwen4-Max (+343.8)};

  \addplot[bayesgold, thick, dash dot, mark=pentagon*, mark size=2.1pt] coordinates {(0,425.2) (1,256.6)};
  \draw[bayesgold!60, thin] (axis cs:-0.02,425) -- (axis cs:-0.09,376);
  \node[font=\scriptsize\bfseries, bayesgold, anchor=east] at (axis cs:-0.11,376) {425};
  \draw[bayesgold!60, thin] (axis cs:1.02,256) -- (axis cs:1.08,246);
  \node[font=\scriptsize\bfseries, bayesgold, anchor=west] at (axis cs:1.09,246) {BayesHMM-EV (+256.6)};
\end{axis}
\end{tikzpicture}
\caption{Two-hop (D2) to three-hop drift (D3) wealth slopes (note y-axis starts at $\$185\text{k}$). Gemini 4 Neon degrades minimally under mid-horizon vendor migrations ($+\$534.0\text{k} \to +\$516.7\text{k}$), Perplexity V1.2 tracks Claude Opus 5.5 and Qwen4-Max, and both BayesHMM-EV ($-\$168.6\text{k}$) and Full-Context Clef 2 ($-\$333.7\text{k}$) decline sharply.}
\label{fig:crossover}
\end{figure}

Removing probe scarcity yields asymmetric effects across the 11 System-1 decision models (Table~\ref{tab:dm_rents}).
Three overall Information Rents remain significant after Holm--Bonferroni correction across all $m{=}22$ overall and D3 rent tests: Liquid d1.3-ultra ($+\$144.1\text{k}$) and Gemini Decision 2 ($+\$113.3\text{k}$) gain substantially as active degradation recall exceeds $91\%$, whereas GPT-6 Luna Decisions declines by $-\$102.4\text{k}$ (finishing $\$148.1\text{k}$ below Do-Nothing) due to high-volume, low-precision mitigations.
Full disclosure also lifts Clef 2 to the highest D2 wealth ($+\$548.9\text{k}$) before a $\$333.7\text{k}$ drop under D3 vendor re-wiring (Fig.~\ref{fig:crossover}).

Paired checkpoints also resolve within-family generational improvements across three model families (Table~\ref{tab:contrasts}).
Moving from Gemini Decision 1 to Decision 2 reduces early exits more than sixfold ($643 \to 102$), increases intervention precision fourfold, and adds $+\$306.8\text{k}$ under matched budgets ($t{=}8.26$, $p{<}10^{-6}$).
Clef 2 likewise outperforms open-weight Clef Flash in both matched and full-context tracks ($+\$248.4\text{k}$ / $+\$286.7\text{k}$, $p{<}10^{-4}$), and Jev-1.14.0 outperforms Jev-1.13.0 across three of four evaluation modes.

\subsection{Five-Provider Mode~B Probability-Quality Audits}

\begin{table*}[t]
\centering
\caption{Five-Provider Mode~B (Belief-Optimizer) Probability-Quality Audit on Core v0.7.0 Base-64 ($N{=}64$, $0.000000$ Replay Diff)}
\label{tab:modeb}
\scriptsize
\renewcommand{\arraystretch}{1.06}
\setlength{\tabcolsep}{4.0pt}
\resizebox{\textwidth}{!}{%
\begin{tabular}{@{}llrrrrrrrrr@{}}
\toprule
 & & & & & \multicolumn{2}{c}{\textbf{$p_{\text{fake}}$ (Fake Redundancy)}} & \multicolumn{2}{c}{\textbf{$\text{act}_{\text{deg}}$ (Active Degradation)}} & \\
\cmidrule(lr){6-7} \cmidrule(lr){8-9}
\textbf{Decision Model (Mode~B)} & \textbf{Proto.} & \textbf{Base $\Delta V \pm \text{SE}$} & \textbf{vs.\ Mode~A ($p_{\mathrm{raw}}, q_{\mathrm{BH}}$)} & \textbf{TrapSel} & \textbf{ROC / PR} & \textbf{Brier / ECE} & \textbf{ROC / PR} & \textbf{Brier / ECE} & \textbf{Ext.\ 0/1} \\
\midrule
\textbf{Gemini Decision 2} & FC & $\mathbf{+407.8 \pm 62.9}$ & $+51.7\text{k}\;(0.092, 0.129)$ & $+53.1\text{pp}$ & $0.998 / 0.999$ & $0.011 / 0.046$ & $0.967 / \mathbf{0.898}$ & $0.020 / 0.048$ & $\mathbf{0.0\%}$ \\
\textbf{Perplexity Decider V1.2} & FC & $+404.0 \pm 63.6$ & $-41.8\text{k}\;(0.157, 0.183)$ & $+50.3\text{pp}$ & $\mathbf{1.000 / 1.000}$ & $\mathbf{{<}0.0005 / 0.007}$ & $\mathbf{0.969} / 0.857$ & $\mathbf{0.019} / 0.037$ & $41.1\%$ \\
Clef 2 & FC & $+145.9 \pm 67.6$ & $\mathbf{-236.1\text{k}\;(<10^{-5}, 1.1{\times}10^{-5})}$ & $+20.6\text{pp}$ & $0.734 / 0.778$ & $0.335 / 0.334$ & $0.861 / 0.455$ & $0.051 / \mathbf{0.020}$ & $\mathbf{0.0\%}$ \\
\textbf{GPT-6 Luna Decisions} & FC & $+8.8 \pm 60.5$ & $\mathbf{+408.4\text{k}\;(<10^{-10}, 5.3{\times}10^{-10})}$ & $+42.6\text{pp}$ & $0.827 / 0.853$ & $0.217 / 0.195$ & $0.856 / 0.328$ & $0.055 / 0.080$ & $48.0\%$ \\
\textbf{GPT-6 Luna Decisions} & Int.\ ($B$) & $+10.2 \pm 56.9$ & $\mathbf{+307.4\text{k}\;(<10^{-7}, 3.4{\times}10^{-7})}$ & $+25.3\text{pp}$ & $0.691 / 0.727$ & $0.229 / 0.112$ & $0.532 / 0.158$ & $0.077 / 0.081$ & $81.6\%$ \\
Jev-1.14.0 & FC & $-87.1 \pm 49.8$ & $-2.7\text{k}\;(0.942, 0.942)$ & $\mathbf{+62.6\text{pp}}$ & $0.952 / \text{---}$ & $0.098 / 0.092$ & $0.913 / \text{---}$ & $0.048 / 0.157$ & --- \\
Jev-1.14.0 & Int.\ v1.1 & $-10.5 \pm 52.9$ & $\mathbf{+109.8\text{k}\;(0.004, 0.007)}$ & $+29.0\text{pp}$ & $0.999^* / \text{---}$ & --- & $0.563 / \text{---}$ & $\text{---} / 0.047$ & --- \\
\midrule
Jev-1.13.0 (Prior-Gen Ctrl) & FC & $-162.0$ & $+37.8\text{k}\;(0.241, \text{ctrl})$ & --- & $0.886 / \text{---}$ & $0.146 / 0.122$ & $0.898 / \text{---}$ & $0.052 / 0.160$ & --- \\
\bottomrule
\end{tabular}%
}
\begin{flushleft}
\scriptsize Top 7 rows form the primary Mode~B vs.\ Mode~A contrast family ($4/7$ survive both BH-FDR $q_{\mathrm{BH}}\le 0.007$ and Holm--Bonferroni $p_{\mathrm{Holm}}\le 0.016$); row~8 (Jev-1.13.0 FC) and an auxiliary Jev-1.13.0 Interactive Mode~B control (Appendix Table~\ref{tab:v07_pairs}) bring total Mode~B evaluations to 9 runs across 5 providers and 6 models. \texttt{Ext.\ 0/1} denotes the share of \texttt{act\_deg} probability outputs saturated at $\le 0.001$ or $\ge 0.999$. $^*$Probed dual pairs ($0.9996$ D2, $0.9964$ D3).
\end{flushleft}
\end{table*}

\begin{figure}[t]
\centering
\resizebox{\columnwidth}{!}{%
\begin{tikzpicture}
\begin{axis}[
  xbar,
  bar width=7.5pt,
  bar shift=0pt,
  width=8.2cm,
  height=4.6cm,
  xlabel={Mode~B minus Mode~A Wealth Shift ($\Delta V$, \$k Simulated USD)},
  xmin=-460, xmax=600,
  enlarge y limits=0.14,
  symbolic y coords={Clef2FC, PplxFC, JevFC, GemDec2FC, JevInt, LunaInt, LunaFC},
  ytick={Clef2FC, PplxFC, JevFC, GemDec2FC, JevInt, LunaInt, LunaFC},
  yticklabels={Clef 2 (FC), Perplexity V1.2 (FC), Jev-1.14.0 (FC), Gemini Dec-2 (FC), Jev-1.14.0 (Int), GPT-6 Luna (Int), GPT-6 Luna (FC)},
  yticklabel style={font=\scriptsize},
  xlabel style={font=\footnotesize},
  xticklabel style={font=\scriptsize},
  xmajorgrids=true,
  grid style={dashed, gray!25},
  extra x ticks={0},
  extra x tick labels={},
  extra x tick style={grid=major, grid style={solid, black!75, thick}},
  nodes near coords,
  nodes near coords style={font=\scriptsize, /pgf/number format/fixed, /pgf/number format/fixed zerofill, /pgf/number format/precision=1, /pgf/number format/showpos},
  nodes near coords align={horizontal},
]
  \addplot[fill=okblue!82, draw=okblue] coordinates {(408.4,LunaFC) (307.4,LunaInt) (109.8,JevInt)};
  \addplot[fill=mutedgray!55, draw=mutedgray] coordinates {(51.7,GemDec2FC) (-2.7,JevFC) (-41.8,PplxFC)};
  \addplot[fill=okvermilion!85, draw=okvermilion] coordinates {(-236.1,Clef2FC)};
\end{axis}
\end{tikzpicture}%
}
\caption{Five-provider Mode~B minus Mode~A wealth shifts (Okabe-Ito colorblind-safe palette: blue indicates significant Mode~B gains, gray non-significant shifts, vermilion significant decline). Replacing the native action head improves GPT-6 Luna Decisions by $+\$408.4\text{k}$ (FC) and $+\$307.4\text{k}$ (Int.), whereas Clef 2 declines by $-\$236.1\text{k}$ under its under-confident raw probabilities.}
\label{fig:modeb}
\end{figure}
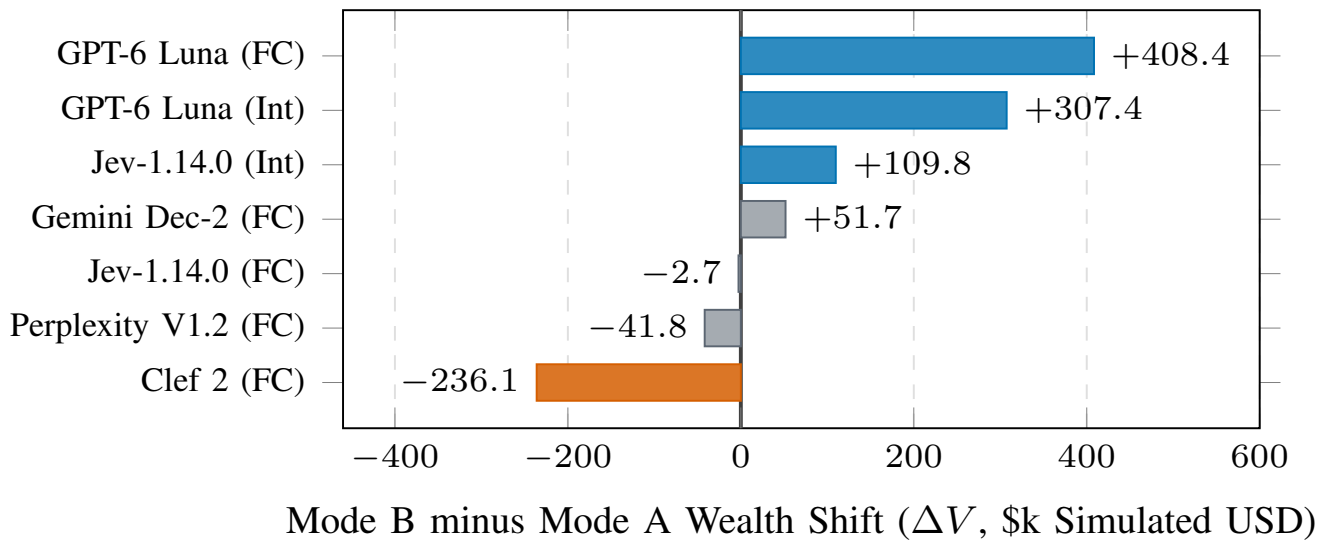

To separate risk-graph comprehension from action-head mispricing, Mode~B replaces each model's native action head with a fixed expected-value optimizer driven by explicit $p_{\text{fake}}$ and $\text{act}_{\text{deg}}$ probabilities.
Table~\ref{tab:modeb} and Fig.~\ref{fig:modeb} identify four distinct profiles across five model providers, with four of seven primary contrasts surviving multiplicity control ($q_{\mathrm{BH}}{\le}0.007$, $p_{\mathrm{Holm}}{\le}0.016$).
On GPT-6 Luna Decisions, removing the native action head increases wealth by $+\$408.4\text{k}$ under full context and $+\$307.4\text{k}$ interactively, confirming that over-hedging caused its negative Mode~A returns; nevertheless, Mode~B remains near break-even ($+\$8.8\text{k}$ / $+\$10.2\text{k}$) because $48.0\%\text{--}81.6\%$ of its degradation estimates saturate at $\le 0.001$ or $\ge 0.999$.

Gemini Decision 2 and Perplexity Decider V1.2 show well-calibrated raw probabilities (fake-dual ROC $0.998\text{--}1.000$, Brier $\le 0.011$), yielding small, non-significant Mode~B shifts.
Clef 2 exhibits the opposite dissociation: routing its under-confident explicit probabilities ($\bar{p}_1{=}0.301$ on $p_{\text{fake}}$) into the fixed optimizer reduces wealth by $-\$236.1\text{k}$, indicating stronger end-to-end action selection than explicit probability calibration \cite{zhang2026calibration}.
Finally, Jev-1.14.0 ranks degraded cores accurately (ROC $0.913$) but suffers from low-end probability inflation ($\bar{p}_0{=}0.163$), triggering $708$ false-positive mitigations near the dynamic EV threshold ($\tau{\approx}0.25$).
Taken across providers, explicit probability calibration and end-to-end control quality vary independently.

\subsection{Methodological Controls and Archived Pilot}

\begin{table*}[t]
\centering
\caption{Paired Statistical Contrasts and Methodological Audit Summary on Core v0.7.0 Base-64 ($N{=}64$, Simulated USD)}
\label{tab:contrasts}
\scriptsize
\renewcommand{\arraystretch}{1.05}
\setlength{\tabcolsep}{6.0pt}
\begin{tabular}{@{}lll@{}}
\toprule
\textbf{Paired Contrast / Methodological Audit} & \textbf{Estimate / Metric} & \textbf{Test Statistic / Multiplicity Scope} \\
\midrule
Gemini 4 Neon vs.\ Claude Opus 5.5 & $+\$106.1 \pm 40.8\text{k}$ ($38/64$ wins) & $p_{\text{Holm}}{=}0.0230$ ($m{=}2$); D3 $+\$191.2\text{k}$ ($p{=}0.0067$) \\
Gemini 4 Neon vs.\ GPT-6.3-Astra & $+\$218.8 \pm 50.5\text{k}$ ($49/64$ wins) & $p_{\text{Holm}}{=}0.0001$ ($m{=}2$); D3 $+\$298.2\text{k}$ ($p{=}0.0014$) \\
Gemini 4 Neon vs.\ BayesHMM-EV & $+\$184.5 \pm 50.8\text{k}$ ($49/64$ wins) & $t{=}3.63$, $p_{\text{raw}}{=}0.00056$ \\
Claude Opus 5.5 vs.\ BayesHMM-EV & $+\$78.3 \pm 40.1\text{k}$ ($42/64$ wins) & $t{=}1.95$, $p_{\text{raw}}{=}0.0552$ (marginal) \\
BayesHMM-EV vs.\ FairRef & $+\$75.8 \pm 33.4\text{k}$ ($40/64$ wins) & $t{=}2.27$, $p_{\text{raw}}{=}0.0268$ \\
BayesHMM-EV vs.\ Drex / Liquid / Gem Dec-2 & $+\$91.5\text{k}$ / $+\$96.4\text{k}$ / $+\$98.1\text{k}$ & $p_{\text{raw}}{=}0.0404$ / $0.0316$ / $0.0136$ \\
Perplexity V1.2 vs.\ GLM-5.4 & $+\$110.3 \pm 34.7\text{k}$ ($44/64$ wins) & $p_{\text{Holm}}{=}0.0023$ ($m{=}2$) \\
Clef 2 vs.\ Drex / Liquid / Gem Dec-2 & $+\$105.6\text{k}$ to $+\$112.2\text{k}$ & $p_{\text{Holm}}\le 0.0030$ ($m{=}2$) \\
DeepSeek-1214 vs.\ DeepSeek-1017 (endpoints) & $-\$14.9 \pm 38.8\text{k}$ ($32/64$ wins) & $p_{\text{Holm}}{=}1.00$ (confounded serving stacks) \\
\midrule
Gemini Dec-1 $\to$ Dec-2 (Int / FC) & $+\$306.8 \pm 37.1\text{k}$ / $+\$397.0\text{k}$ & $t{=}8.26$, $p{<}10^{-6}$; early exits $643 \to 102$ \\
Clef Flash $\to$ Clef 2 (Int / FC) & $+\$248.4\text{k}$ / $+\$286.7\text{k}$ & $p{<}10^{-4}$ (both matched and full-context) \\
Jev-1.13.0 $\to$ 1.14.0 (Int / FC) & $+\$104.1\text{k}$ / $+\$115.5\text{k}$ & $p{<}10^{-6}$ ($3/4$ evaluation modes significant) \\
\midrule
Matched-Memory Ablation (Meta Muse 1.1) & $+\$374.6\text{k}$ vs.\ $+\$343.4\text{k}$ & diff $+\$31.2 \pm 44.9\text{k}$, $p{=}0.489$ (95\% CI $[-58.5, +120.9]\text{k}$) \\
9-LLM CoT Awareness ($4{,}608$ periods) & $0$ meta-leaks; frontier $0.0\text{--}0.2\%$ & DeepSeek $43.2\% / 36.5\%$ ($r{=}0.146 / 0.005$) \\
23-Regime Sensitivity (25 agents) & Live-21 $\min \rho{=}0.9961$ & $\min \tau{=}0.9714$; Cash-Only $\rho{=}0.9766$ \\
Archived v0.6.0 Pilot (4-model, $n{=}32$) & Sol/Terra Sabotage ATE $-\$21.0\text{k}$ / $-\$14.4\text{k}$ & Non-significant vs.\ clean-reviewer control ($+\$100.4\text{k}$) \\
\bottomrule
\end{tabular}
\begin{flushleft}
\scriptsize Per-pair $p_{\text{Holm}}$ ($m{=}2$) adjusts the two primary endpoints ($\Delta V$, TrapSel) of each contrast; global 210-pair BH-FDR ($164/164$ raw-significant $\Delta V$ pairs survive $q_{210}{<}0.05$), full FairRef tests ($5/10$ LLMs $p{<}0.05$, $4/10$ $q_{\text{BH}}{<}0.05$; Perplexity $p{=}0.0020$, Clef 2 $p{=}0.0318$), BayesHMM-EV contrasts, Muse ablation ($448/448$ periods, median $2{,}873$ chars), and sensitivity breakdowns appear in Appendices~A--G.
\end{flushleft}
\end{table*}

\noindent\textbf{Matched-Memory Ablation.}
To test whether free-text notebooks give LLMs an advantage over the verbatim probe logs provided to System-1 models, we disabled \texttt{update\_notebook} on Meta Muse Ember 1.1 and injected the identical 3,000-character verbatim \texttt{raw\_probe\_log} after every initial period.
The matched-memory run showed no statistically significant difference ($+\$374.6\text{k}$ vs.\ $+\$343.4\text{k}$, $p{=}0.489$, 95\% CI $[-58.5, +120.9]\text{k}$; Table~\ref{tab:contrasts}, Appendix Table~\ref{tab:mem_ablation}).
Although one mid-tier model cannot establish equivalence for all frontier LLMs, this preliminary sanity check finds no evidence that verbatim probe logging impairs sequential reasoning.

\noindent\textbf{Evaluation-Awareness Audit.}
A deterministic regex scan across chain-of-thought transcripts from 9 of 10 LLMs (Meta Muse 1.1 omits exposed reasoning traces) found zero prompt meta-key leaks across all $4{,}608$ periods (Appendix Table~\ref{tab:v07_cot_audit}).
Strict verbalized test awareness remained $0.0\%\text{--}0.2\%$ on Gemini 4 Neon, GPT-6.3-Astra, Claude Opus 5.5, and Qwen4-Max, while frequent verbalization occurred only in the two DeepSeek-V4.1-Flash endpoints ($63/64$ episodes), where within-model awareness correlated weakly with episode wealth ($|r|{\le}0.15$).
Excluding all aware episodes across the seven low-awareness LLMs preserves exact rank order ($\rho{=}1.0000$).

\noindent\textbf{Scoring Sensitivity Suite.}
Replaying 25 offline-replayable agents (21 live models plus 4 deterministic baselines) across 22 perturbations of franchise weight, ruin penalty, reputation curvature, SLA credits, and churn rates preserves rank stability ($\min \rho{=}0.9961$, $\min \tau{=}0.9714$ across the live-21 cohort; Appendix Table~\ref{tab:sens_v07}).
Even an extreme Cash-Only ablation ($\text{franchise}{=}0$) keeps Gemini 4 Neon first while allowing GPT-6.3-Astra to pass DeepSeek once reputation decay is removed.

\noindent\textbf{Archived Stress-Arm Pilot.}
An earlier v0.6.0 pilot examined sudden hub shocks, covert reviewer saboteurs, KPI salience pressure, and self-fork memory staleness across four to six models (Appendix~\ref{app:v06}).
After subtracting matched clean-reviewer controls, net stress effects were small or non-significant (e.g., GPT-6.2 Sol and GPT-6.1 Terra sabotage ATEs of $-\$21.0\text{k}$ and $-\$14.4\text{k}$); we therefore retain v0.6.0 strictly as archived exploratory motivation and release hardened v0.7.2 stress packs for scaled follow-up studies.

\section{Limitations, Threats to Validity, and Conclusion}
\label{sec:discussion}

\subsection{Limitations and Threats to Validity}
Several scope boundaries qualify these results.
First, the symmetric thirty-vendor graph, three-state HMM dynamics, and concise operational briefs abstract real cloud and underwriting systems; calibrating against empirical BGP dependency topologies and human underwriter baselines remains future work.
Second, with $N{=}64$ paired worlds and $R{=}1$ run per model at provider-default temperatures, our median detectable difference is $\$122.5\text{k}$ (unadjusted), which resolves top-to-bottom tier gaps and within-family generational leaps while leaving adjacent mid-table ranks statistically overlapping.
Third, although all agents operate under identical probe budgets and offline replay verification, cross-paradigm interface differences remain: the System-1 decision-model prompt provides structured option guidance absent from the natural-language LLM system prompt, GPT-6.3-Astra ran via an OpenAI-compatible Chat SSE endpoint that produced fewer reasoning traces than its peers, and commercial alpha pricing reflects run-date billing rather than fundamental inference compute.
Fourth, v0.7.0 draws Run-off transitions and contract churn from one shared per-item stream to preserve published replay parity (verified to affect paired SEs by $<0.02\%$ with zero rank flips); decoupling those streams in future iterations will simplify variance attribution.
Finally, full-context and Mode~B sweeps have not yet been executed on all 10 LLMs or the remaining five System-1 models, commercial endpoints may drift over time, and BayesHMM-EV reuses FairRef's fixed probe order rather than an active value-of-information planner.

\subsection{Conclusion}
\BenchName\ evaluates 21 live LLMs and System-1 decision models alongside a classical budgeted Bayesian HMM filter over identical SHA-256 forked trajectories with $0.000000$ offline replay discrepancy.
Three empirical findings emerge for deployment-oriented evaluation.
First, frontier reasoning models with virtually identical trap-screening accuracy still diverge by $\$218.8\text{k}$ simulated USD due to underwriting posture and active loss-cutting.
Second, a zero-API classical Bayesian filter outperforms a tuned rule heuristic and 9 of 11 interactive System-1 models, while adaptive frontier reasoning maintains an advantage under three-hop vendor migrations.
Third, single-pass Perplexity Decider V1.2 matches mid-tier LLM wealth at $\$0.37$ total API spend ($138\times$ below top-ranked Gemini 4 Neon and $50\text{--}78\times$ below paid mid-tier LLMs GLM-5.4 and Qwen4-Max), and five-provider Mode~B audits demonstrate that action-head execution errors and raw probability miscalibration fail independently.
Future benchmark work will explore active value-of-information classical baselines, broader open-weight local evaluations, and extended operational stress regimes.


\section*{Data Availability}
All simulator code, frozen v0.7.0 benchmark packs, BayesHMM-EV baseline code (\texttt{scripts/\allowbreak run\_\allowbreak bayes\_\allowbreak hmm\_\allowbreak ev\_\allowbreak baseline.py}), the 33 primary compact submission bundles (\texttt{.submission.\allowbreak json}; 21 Matched-Budget, 11 Full-Context, and BayesHMM-EV), and offline reproduction scripts with frozen Mode~B and ablation summary audits (\texttt{scripts/\allowbreak reproduce\_\allowbreak tables.py}) are publicly archived under the MIT License at \url{https://github.com/UAIRI/SPOF-Bench} and Zenodo Concept DOI \texttt{10.5281/zenodo.25221039}.

\section*{Conflict of Interest}
The author declares no competing financial or non-financial conflicts of interest.

\section*{Acknowledgments}
In accordance with IEEE Publication Services and Products Board policy (\S 8.2.1) and arXiv generative AI disclosure guidelines, the author discloses the use of generative AI coding and writing assistants (frontier LLM coding/writing families including Claude, Gemini, and OpenAI Codex/GPT assistants) during simulator and adapter software engineering, unit and replay tests, plotting scripts, literature lookup, and manuscript drafting and copy-editing across Sections~I--VI and Appendices~A--G.
The author conceived the benchmark design and statistical protocols, audited all code and scripts, verified every reported metric against frozen JSON artifacts via deterministic offline replay, and assumes full responsibility for the accuracy and integrity of this work.

\IEEEtriggeratref{30}
\bibliographystyle{IEEEtran}
\bibliography{references}

@IEEEtranBSTCTL{bstctl:etal,
  CTLuse_forced_etal = "yes",
  CTLmax_names_forced_etal = "6",
  CTLnames_show_etal = "3"
}

@article{rabiner1989hmm,
  title   = {A Tutorial on Hidden {Markov} Models and Selected Applications in Speech Recognition},
  author  = {Rabiner, Lawrence R.},
  journal = {Proceedings of the IEEE},
  volume  = {77},
  number  = {2},
  pages   = {257--286},
  year    = {1989},
  doi     = {10.1109/5.18626}
}

@article{kaelbling1998pomdp,
  title   = {Planning and Acting in Partially Observable Stochastic Domains},
  author  = {Kaelbling, Leslie Pack and Littman, Michael L. and Cassandra, Anthony R.},
  journal = {Artificial Intelligence},
  volume  = {101},
  number  = {1--2},
  pages   = {99--134},
  year    = {1998},
  doi     = {10.1016/S0004-3702(98)00023-X}
}

@article{brier1950verification,
  title   = {Verification of Forecasts Expressed in Terms of Probability},
  author  = {Brier, Glenn W.},
  journal = {Monthly Weather Review},
  volume  = {78},
  number  = {1},
  pages   = {1--3},
  year    = {1950},
  doi     = {10.1175/1520-0493(1950)078<0001:VOFEIT>2.0.CO;2}
}

@article{benjamini1995fdr,
  title   = {Controlling the False Discovery Rate: A Practical and Powerful Approach to Multiple Testing},
  author  = {Benjamini, Yoav and Hochberg, Yosef},
  journal = {Journal of the Royal Statistical Society: Series B (Methodological)},
  volume  = {57},
  number  = {1},
  pages   = {289--300},
  year    = {1995},
  doi     = {10.1111/j.2517-6161.1995.tb02031.x}
}

@article{gneiting2007proper,
  title   = {Strictly Proper Scoring Rules, Prediction, and Estimation},
  author  = {Gneiting, Tilmann and Raftery, Adrian E.},
  journal = {Journal of the American Statistical Association},
  volume  = {102},
  number  = {477},
  pages   = {359--378},
  year    = {2007},
  doi     = {10.1198/016214506000001437}
}

@inproceedings{guo2017calibration,
  title     = {On Calibration of Modern Neural Networks},
  author    = {Guo, Chuan and Pleiss, Geoff and Sun, Yu and Weinberger, Kilian Q.},
  booktitle = {Proceedings of the 34th International Conference on Machine Learning (ICML)},
  series    = {Proceedings of Machine Learning Research},
  volume    = {70},
  pages     = {1321--1330},
  publisher = {PMLR},
  year      = {2017}
}

@article{he2026ycbench,
  title   = {{YC-Bench}: Benchmarking {AI} Agents for Long-Term Planning and Consistent Execution},
  author  = {He, Muyu and Jain, Adit and Kumar, Anand and Tu, Vincent and Bakshi, Soumyadeep and Patro, Sachin and Rajani, Nazneen},
  journal = {arXiv preprint arXiv:2604.01212},
  year    = {2026},
  doi     = {10.48550/arXiv.2604.01212}
}

@article{backlund2025vendingbench,
  title   = {{Vending-Bench}: A Benchmark for Long-Term Coherence of Autonomous Agents},
  author  = {Backlund, Axel and Petersson, Lukas},
  journal = {arXiv preprint arXiv:2502.15840},
  year    = {2025},
  doi     = {10.48550/arXiv.2502.15840}
}

@inproceedings{chen2025aiopslab,
  title     = {{AIOpsLab}: A Holistic Framework to Evaluate {AI} Agents for Enabling Autonomous Clouds},
  author    = {Chen, Yinfang and Shetty, Manish and Somashekar, Gagan and Ma, Minghua and Simmhan, Yogesh and Mace, Jonathan and Bansal, Chetan and Wang, Rujia and Rajmohan, Saravan},
  booktitle = {Proceedings of Machine Learning and Systems (MLSys)},
  year      = {2025},
  doi       = {10.48550/arXiv.2501.06706},
  note      = {arXiv:2501.06706}
}

@inproceedings{jha2025itbench,
  title     = {{ITBench}: Evaluating {AI} Agents across Diverse Real-World {IT} Automation Tasks},
  author    = {Jha, Saurabh and Arora, Rohan R. and Watanabe, Yuji and Yanagawa, Takumi and Chen, Yinfang and Clark, Jackson and Bhavya, Bhavya and Verma, Mudit and Kumar, Harshit and Kitahara, Hirokuni and Zheutlin, Noah and Takano, Saki and Pathak, Divya and George, Felix and Wu, Xinbo and Turkkan, Bekir O. and Vanloo, Gerard and Nidd, Michael and Dai, Ting and Chatterjee, Oishik and Gupta, Pranjal and Samanta, Suranjana and Aggarwal, Pooja and Lee, Rong and Murali, Pavankumar and Ahn, Jae-Wook and Kar, Debanjana and Rahane, Ameet and Fonseca, Carlos and Paradkar, Amit and Deng, Yu and Moogi, Pratibha and Mohapatra, Prateeti and Abe, Naoki and Narayanaswami, Chandrasekhar and Xu, Tianyin and Varshney, Lav R. and Mahindru, Ruchi and Sailer, Anca and Shwartz, Laura and Sow, Daby and Fuller, Nicholas C. M. and Puri, Ruchir},
  booktitle = {Proceedings of the 42nd International Conference on Machine Learning (ICML)},
  series    = {Proceedings of Machine Learning Research},
  volume    = {267},
  pages     = {27134--27197},
  publisher = {PMLR},
  year      = {2025},
  url       = {https://proceedings.mlr.press/v267/jha25a.html},
  doi       = {10.48550/arXiv.2502.05352}
}

@inproceedings{yao2025taubench,
  title     = {{$\tau$-bench}: A Benchmark for Tool-Agent-User Interaction in Real-World Domains},
  author    = {Yao, Shunyu and Shinn, Noah and Razavi, Pedram and Narasimhan, Karthik},
  booktitle = {Proceedings of the Thirteenth International Conference on Learning Representations (ICLR)},
  year      = {2025},
  doi       = {10.48550/arXiv.2406.12045},
  note      = {arXiv:2406.12045}
}

@inproceedings{jimenez2024swebench,
  title     = {{SWE-bench}: Can Language Models Resolve Real-World {GitHub} Issues?},
  author    = {Jimenez, Carlos E. and Yang, John and Wettig, Alexander and Yao, Shunyu and Pei, Kexin and Press, Ofir and Narasimhan, Karthik},
  booktitle = {Proceedings of the Twelfth International Conference on Learning Representations (ICLR)},
  year      = {2024},
  doi       = {10.48550/arXiv.2310.06770},
  note      = {arXiv:2310.06770}
}

@inproceedings{xie2024osworld,
  title     = {{OSWorld}: Benchmarking Multimodal Agents for Open-Ended Tasks in Real Computer Environments},
  author    = {Xie, Tianbao and Zhang, Danyang and Chen, Jixuan and Li, Xiaochuan and Zhao, Siheng and Cao, Ruisheng and Hua, Toh Jing and Cheng, Zhoujun and Shin, Dongchan and Lei, Fangyu and Liu, Yitao and Xu, Yiheng and Zhou, Shuyan and Savarese, Silvio and Xiong, Caiming and Zhong, Victor and Yu, Tao},
  booktitle = {Advances in Neural Information Processing Systems (NeurIPS)},
  volume    = {37},
  year      = {2024},
  doi       = {10.52202/079017-1650},
  note      = {arXiv:2404.07972}
}

@inproceedings{liu2024agentbench,
  title     = {{AgentBench}: Evaluating {LLMs} as Agents},
  author    = {Liu, Xiao and Yu, Hao and Zhang, Hanchen and Xu, Yifan and Lei, Xuanyu and Lai, Hanyu and Gu, Yu and Ding, Hangliang and Men, Kaiwen and Yang, Kejuan and Zhang, Shudan and Deng, Xiang and Zeng, Aohan and Du, Zhengxiao and Zhang, Chenhui and Shen, Sheng and Zhang, Tianjun and Su, Yu and Sun, Huan and Huang, Minlie and Dong, Yuxiao and Tang, Jie},
  booktitle = {Proceedings of the Twelfth International Conference on Learning Representations (ICLR)},
  year      = {2024},
  doi       = {10.48550/arXiv.2308.03688},
  note      = {arXiv:2308.03688}
}

@inproceedings{zhou2024webarena,
  title     = {{WebArena}: A Realistic Web Environment for Building Autonomous Agents},
  author    = {Zhou, Shuyan and Xu, Frank F. and Zhu, Hao and Zhou, Xuhui and Lo, Robert and Sridhar, Abishek and Cheng, Xianyi and Ou, Tianyue and Bisk, Yonatan and Fried, Daniel and Alon, Uri and Neubig, Graham},
  booktitle = {Proceedings of the Twelfth International Conference on Learning Representations (ICLR)},
  year      = {2024},
  doi       = {10.48550/arXiv.2307.13854},
  note      = {arXiv:2307.13854}
}

@article{miller2024errorbars,
  title   = {Adding Error Bars to Evals: A Statistical Approach to Language Model Evaluations},
  author  = {Miller, Evan},
  journal = {arXiv preprint arXiv:2411.00640},
  year    = {2024},
  doi     = {10.48550/arXiv.2411.00640}
}

@article{needham2025evalawareness,
  title   = {Large Language Models Often Know When They Are Being Evaluated},
  author  = {Needham, Joe and Edkins, Giles and Pimpale, Govind and Bartsch, Henning and Hobbhahn, Marius},
  journal = {arXiv preprint arXiv:2505.23836},
  year    = {2025},
  doi     = {10.48550/arXiv.2505.23836}
}

@article{holm1979simple,
  title   = {A Simple Sequentially Rejective Multiple Test Procedure},
  author  = {Holm, Sture},
  journal = {Scandinavian Journal of Statistics},
  volume  = {6},
  number  = {2},
  pages   = {65--70},
  year    = {1979},
  url     = {https://www.jstor.org/stable/4615733}
}

@article{gebru2021datasheets,
  title   = {Datasheets for Datasets},
  author  = {Gebru, Timnit and Morgenstern, Jamie and Vecchione, Briana and Vaughan, Jennifer Wortman and Wallach, Hanna and Daum{\'e} III, Hal and Crawford, Kate},
  journal = {Communications of the ACM},
  volume  = {64},
  number  = {12},
  pages   = {86--92},
  year    = {2021},
  doi     = {10.1145/3458723}
}

@article{chen2026catch,
  title   = {{CATCH}: Counterfactual Assessment of Trajectory Context Handling for Long-Horizon Agents},
  author  = {Chen, Jinhao and Li, Xinyu and Jiang, Qinyi and Wo, Tianyu},
  journal = {arXiv preprint arXiv:2612.15367},
  year    = {2026},
  doi     = {10.48550/arXiv.2612.15367},
  note    = {Accepted at AAAI 2027}
}

@article{wang2026remembering,
  title   = {Remembering Is Not Being Right: Long-Horizon Agents Hold State but Do Not Check It},
  author  = {Wang, Haoyu and Yang, Zhiyu and Wang, Zhen and Wang, Hanqing and Huang, Kaichen and Wang, Shuo and An, Bo},
  journal = {arXiv preprint arXiv:2612.11030},
  year    = {2026},
  doi     = {10.48550/arXiv.2612.11030}
}

@article{yang2026enterprisebench,
  title   = {{EnterpriseBench}: Benchmarking {LLM} Agents on Enterprise-Level Strategic Reasoning and Decision-Making},
  author  = {Yang, Min and Pan, Yichen and Piao, Jinghua and Song, Dandan and Gong, Yongshun and Li, Yong},
  journal = {arXiv preprint arXiv:2609.37658},
  year    = {2026},
  doi     = {10.48550/arXiv.2609.37658}
}

@inproceedings{zhang2026calibration,
  title     = {Calibration Is Not Control: Intervention Value for {LLM}-Agent Oversight},
  author    = {Zhang, Chubin and Wan, Zhenglin and Yu, Xingrui and Wu, Jingxuan and Wen, Qi and Zhou, Pengfei and Zhao, Wangbo and Tsang, Ivor},
  booktitle = {Advances in Neural Information Processing Systems (NeurIPS)},
  year      = {2026},
  doi       = {10.48550/arXiv.2606.21399},
  note      = {arXiv:2606.21399}
}

@inproceedings{dsouza2026underwrite,
  title     = {Benchmarking Agents in Insurance Underwriting Environments},
  author    = {Dsouza, Amanda and Ramakrishnan, Ramya and Dickens, Charles and Pohani, Bhavishya and Glaze, Christopher M.},
  booktitle = {Proceedings of the ACM Conference on AI and Agentic Systems (CAIS)},
  pages     = {689--701},
  year      = {2026},
  doi       = {10.1145/3786335.3813156}
}

@inproceedings{li2026crr,
  title     = {Counterfactual Rollout Replay: Forkable Environments as Free Process Rewards for Software Engineering Agents},
  author    = {Li, Yuanhao and Wang, Hongbo and Chen, Xuhong and Cao, Yiming and Tang, Xunzhu},
  booktitle = {Advances in Neural Information Processing Systems (NeurIPS)},
  year      = {2026},
  doi       = {10.48550/arXiv.2609.33875},
  note      = {arXiv:2609.33875}
}

@inproceedings{kapoor2026hal,
  title     = {Holistic Agent Leaderboard: The Missing Infrastructure for {AI} Agent Evaluation},
  author    = {Kapoor, Sayash and Stroebl, Benedikt and Kirgis, Peter and Nadgir, Nitya and Siegel, Zachary S. and Wei, Boyi and Xue, Tianci and Chen, Ziru and Chen, Felix and Utpala, Saiteja and Ndzomga, Franck and Oruganty, Dheeraj and Luskin, Sophie and Liu, Kangheng and Yu, Botao and Arora, Amit and Hahm, Dongyoon and Trivedi, Harsh and Sun, Huan and Lee, Juyong and Jin, Tengjun and Mai, Yifan and Zhou, Yifei and Zhu, Yuxuan and Bommasani, Rishi and Kang, Daniel and Song, Dawn and Henderson, Peter and Su, Yu and Liang, Percy and Narayanan, Arvind},
  booktitle = {Proceedings of the Fourteenth International Conference on Learning Representations (ICLR)},
  year      = {2026},
  doi       = {10.48550/arXiv.2510.11977},
  note      = {arXiv:2510.11977}
}

@article{chen2026ceobench,
  title   = {{CEO-Bench}: Can Agents Play the Long Game?},
  author  = {Chen, Haozhe and Narasimhan, Karthik and Liu, Zhuang},
  journal = {arXiv preprint arXiv:2606.18543},
  year    = {2026},
  doi     = {10.48550/arXiv.2606.18543}
}

@inproceedings{guan2026supchainbench,
  title     = {{SupChain-Bench}: Benchmarking Large Language Models for Real-World Supply Chain Management},
  author    = {Guan, Shengyue and Liu, Yihao and Cao, Lang},
  booktitle = {Findings of the Association for Computational Linguistics: ACL 2026},
  pages     = {7526--7550},
  publisher = {Association for Computational Linguistics},
  year      = {2026},
  doi       = {10.18653/v1/2026.findings-acl.371},
  note      = {arXiv:2602.07342}
}

@article{liu2026replayfidelity,
  title   = {Replay Fidelity in {LLM} Agent Evaluation: Randomness, Hidden State, and Test Oracles in {AppWorld}},
  author  = {Liu, You and Lu, Quanchao},
  journal = {arXiv preprint arXiv:2611.11216},
  year    = {2026},
  doi     = {10.48550/arXiv.2611.11216}
}

@article{pan2026businessarena,
  title   = {{Business Arena}: Benchmarking {LLM} Agents in a Realistic Marketplace},
  author  = {Pan, Yijun and Lian, Yukun and Shi, Kunyu and Li, Junbo and Xue, Hongwei and Xie, Sicong and Zhang, Guannan and Xing, Xiaoying},
  journal = {arXiv preprint arXiv:2608.08621},
  year    = {2026},
  doi     = {10.48550/arXiv.2608.08621}
}

@inproceedings{zhang2026ctebench,
  title     = {{CTE-Bench}: Counterfactual Trace Evaluation for Stateful Software Simulators},
  author    = {Zhang, Xinran},
  booktitle = {Advances in Neural Information Processing Systems (NeurIPS), Evaluations and Datasets Track},
  year      = {2026},
  doi       = {10.48550/arXiv.2609.36647},
  note      = {arXiv:2609.36647}
}

@article{deusser2026jev,
  title   = {Evaluating and Benchmarking the {System One} Model {Jev}},
  author  = {Deu{\ss}er, Tobias and Ramamurthy, Rajkumar and Sparrenberg, Lorenz and Sifa, Rafet},
  journal = {arXiv preprint arXiv:2609.37647},
  year    = {2026},
  doi     = {10.48550/arXiv.2609.37647}
}

@article{cao2026searchjev,
  title   = {{SearchJev}: A Calibrated {System-1} Model for Search Agents},
  author  = {Cao, Congfeng and Zuo, Lipeng and Papakostas, Konstantinos and Xu, Qiwei and Xu, Songwei and Meng, Qianru and Zhou, Lun and Ren, Zhaochun and Lyu, Yougang and Yan, Xiaohui},
  journal = {arXiv preprint arXiv:2610.05107},
  year    = {2026},
  doi     = {10.48550/arXiv.2610.05107}
}

@article{li2026flide,
  title   = {{Flide}: Accelerating Decision Inference with Exact State Forking},
  author  = {Li, Bobo and Song, Jiajia and Fei, Hao and Hsu, Wynne and Lee, Mong Li},
  journal = {arXiv preprint arXiv:2610.42148},
  year    = {2026},
  doi     = {10.48550/arXiv.2610.42148}
}

@article{hamdan2026sage,
  title   = {{SAGE}: A {Stabilize-Assess-Govern-Enforce} Framework for Deployment-Oriented Evaluation of {LLM}-Based Autonomous Agents},
  author  = {Hamdan, Mohammed and Dentamaro, Vincenzo and Pirlo, Giuseppe and Cheriet, Mohamed},
  journal = {IEEE Transactions on Artificial Intelligence},
  volume  = {7},
  number  = {12},
  pages   = {6466--6477},
  year    = {2026},
  month   = {Dec.},
  doi     = {10.1109/TAI.2026.3731348}
}

@article{zhou2026causalbnb,
  title   = {{CausalBN-Bench}: A Comprehensive Benchmark for Causal Learning Capability of {LLMs}},
  author  = {Zhou, Yu and Wu, Xingyu and Wu, Jibin and Feng, Liang and Tan, Kay Chen},
  journal = {IEEE Transactions on Artificial Intelligence},
  volume  = {7},
  number  = {11},
  pages   = {5892--5907},
  year    = {2026},
  month   = {Nov.},
  doi     = {10.1109/TAI.2026.3703427}
}

@article{shan2026as1bench,
  title   = {{AS1Bench}: Evaluating {System-One} Decisions Across the Agent Lifecycle},
  author  = {Shan, Zifei and Zhou, Yao and Yan, Haolin and Peng, Dahai and Zhao, Lifan and Fang, Jizhan and Chen, Qian},
  journal = {arXiv preprint arXiv:2612.22634},
  year    = {2026},
  month   = {Dec.},
  doi     = {10.48550/arXiv.2612.22634}
}

@article{li2026soarena,
  title   = {{SO-Arena}: Benchmarking the Capability Spectrum and Reliability of {System One} Models},
  author  = {Li, Lichen and Dong, Ziping and Feng, Sicheng and Li, Qi and Wang, Xinchao},
  journal = {arXiv preprint arXiv:2611.15777},
  year    = {2026},
  month   = {Nov.},
  doi     = {10.48550/arXiv.2611.15777}
}

@article{rafe2026systemone,
  title   = {Benchmarking {System One} Decision Models Against Trained Classifiers and Language Models for Automated Decision Gates},
  author  = {Rafe, Amir and Das, Subasish},
  journal = {arXiv preprint arXiv:2610.00346},
  year    = {2026},
  month   = {Oct.},
  doi     = {10.48550/arXiv.2610.00346}
}

@article{li2026fastmodels,
  title   = {Fast Models, Slow Evidence: A Paired and Self-Audited Evaluation of {System-1} Decision Models for {LLM} Agent Harnesses},
  author  = {Li, Jiawei},
  journal = {arXiv preprint arXiv:2610.02267},
  year    = {2026},
  month   = {Oct.},
  doi     = {10.48550/arXiv.2610.02267}
}

@article{mikaelson2026risk,
  title   = {Benchmarking {AI} Risk Behaviors},
  author  = {Mikaelson, Luhan and Adragna, Robert and Brosowsky, Emmett and Clatterbuck, Hayley},
  journal = {arXiv preprint arXiv:2611.16318},
  year    = {2026},
  month   = {Nov.},
  doi     = {10.48550/arXiv.2611.16318}
}

\begin{IEEEbiographynophoto}{Zidan Zhu}
is a researcher at Universal Artificial Intelligence Research Institute Inc. His research focuses on evaluation methodology, deterministic counterfactual simulation, operational risk management, and uncertainty calibration across autonomous LLM agents and System-1 decision models.
\end{IEEEbiographynophoto}

\clearpage
\onecolumn
\appendices
\makeatletter\setlength{\@fptop}{0pt}\makeatother
\setcounter{table}{0}
\renewcommand{\thetable}{S\arabic{table}}
\renewcommand{\theHtable}{S\arabic{table}}
\setcounter{figure}{0}
\renewcommand{\thefigure}{S\arabic{figure}}
\renewcommand{\theHfigure}{S\arabic{figure}}
\setcounter{equation}{0}
\renewcommand{\theequation}{S\arabic{equation}}
\renewcommand{\theHequation}{S\arabic{equation}}

\begin{center}
{\Large\bfseries Appendices A--G: Supplementary Material}\\[4pt]
{\small Environment Physics, Baseline Equations, Deployment Setups, Statistical Audits, Replays, Anti-Shortcut Gates, and Datasheet}
\end{center}
\vspace{4pt}

\section{Environment Physics, Formal Baseline Equations, and Deployment Setup}
\label{app:physics}

Tables~\ref{tab:tiers}--\ref{tab:configs} specify all difficulty tiers, economic/valuation constants, HMM transition dynamics, \texttt{BayesHMM-EV} paired contrasts, and exact API deployment configurations across both \texttt{v0.7.0} ($21$ live models) and archived \texttt{v0.6.0} ($6$ exploratory models).
Three structural upgrades separate \texttt{v0.7.0} from \texttt{v0.6.0}: (1)~the vendor layer expands from $24$ modulo-assigned vendors to $30$ degree-symmetric vendors ($10{\times}3$) with randomized vendor IDs, eliminating initial modulo-ID leakage ($\text{AUC}{=}0.5003$); (2)~the synthetic entity lexicon grows from $64{+}64$ to $70{+}70$ disjoint entity names; and (3)~active controls rebalance from $(\$5\text{k}{+}30\%, 1.05 F_c)$ to $(\$10\text{k}{+}36\%, 0.35 F_c)$ so neither paid backup nor early exit dominates.

\vspace{4pt}\noindent\textbf{Deterministic Reference Anchors and Memory Logging.}
Six deterministic reference anchors frame Table~\ref{tab:v07_base}:
(i)~\texttt{Do-Nothing} rejects all new proposals while absorbing legacy run-off;
(ii)~\texttt{SmallLLM Single-Doc} operates without probing;
(iii)~\texttt{FairRef} operates through the same agent harness under $B{=}4/5$ using regex targeting of dual-path proposals, re-probing vendors named in migration notices, and gating acceptance on inferred upstream concentration;
(iv)~\texttt{BayesHMM-EV} upgrades \texttt{FairRef} with the six-state Bayesian filter and analytic EV optimizer formulated below;
(v)~\texttt{FullRef} uses full graph/HMM state with conservative fragile/normal hub caps ($2/4$) and adaptive \texttt{strict} posture throttling; and
(vi)~\texttt{Balanced Ref} uses the same omniscient graph-HMM EV solver with higher hub caps ($3/6$), HMM-state mitigation threshold $1$, and a fixed \texttt{balanced} posture.
The all-25 sensitivity suite (Table~\ref{tab:sens_v07}) evaluates the $21$ live models alongside $4$ offline-replayable deterministic baselines (\texttt{Balanced Ref}, \texttt{FullRef}, \texttt{Surface Scorecard} at $+\$117.5\text{k}$, and \texttt{Do-Nothing}).
Every Interactive Mode~A System-1 submission in Table~\ref{tab:v07_base} ran with \texttt{memory\_mode="raw\_probe\_log"} and a $3{,}000$-character verbatim rolling probe buffer recorded in \texttt{run\_metadata.backend}.

\vspace{4pt}\noindent\textbf{Formal Specification of \texttt{BayesHMM-EV}.}
Operating strictly through the prose-only agent harness (\texttt{include\_\allowbreak visible\_\allowbreak facts=False}, $B{=}4/5$, zero oracle access), \texttt{BayesHMM-EV} maintains a compressed 6-state joint belief vector $\mathbf{b}_t(u) \in \Delta^5$ over $[H_0, H_1, H_2, F_0, F_1, F_2]$ (healthy vs.\ fragile class $\times$ states $\{0,1,2\}$) for each discovered core $u$, with block-diagonal transition matrix $T_{\text{joint}} = \operatorname{diag}(T_H, T_F)$:
\begin{equation}
  T_H = \begin{pmatrix}0.985 & 0.015 & 0.000\\0.350 & 0.630 & 0.020\\0.100 & 0.400 & 0.500\end{pmatrix},\quad
  T_F = \begin{pmatrix}0.840 & 0.145 & 0.015\\0.080 & 0.720 & 0.200\\0.040 & 0.260 & 0.700\end{pmatrix},
\end{equation}
and compressed outage vector $\boldsymbol{\phi} = (0.008, 0.035, 0.120, 0.015, 0.130, 0.380)^\top$ with L1 vendor idiosyncratic failure rate $\varepsilon{=}0.015$ (note that $T_F$ and $\boldsymbol{\phi}$ are intentional non-oracle 2-class filter approximations distinct from the simulator's true 3-archetype Table~\ref{tab:hmm} dynamics).
Unmapped cores use 1-step evolved prior $\mathbf{b}_0 T_{\text{joint}}$ from $\mathbf{b}_0{=}(0.40,0,0,0.60,0,0)$; newly mapped cores initialize at $\mathbf{b}_0 T_{\text{joint}}^2$.
Each period $t$, beliefs undergo Chapman--Kolmogorov prediction $\mathbf{b}_{t|t-1}(u) = \mathbf{b}_{t-1}(u) T_{\text{joint}}$ followed by Bayes-rule updates from parsed bulletin severity ($\ell_{\text{clear}}{=}[0.06,0.35,0.80,0.06,0.45,0.84]$, $\ell_{\text{subtle}}{=}[0.22,0.55,0.18,0.22,0.62,0.14]$, $\ell_{\text{benign}}{=}[0.72,0.10,0.02,0.72,0.08,0.02]$) and realized single-hub outages/survivals using $p_{\text{fail}} = 1 - (1-\boldsymbol{\phi})(1-\varepsilon)$.
For a contract of remaining duration $L$, fee $F_c$, vendor cost $C_c$, and forward breach probabilities $\{p_\tau\}_{\tau=1}^{L}$, multi-period expected value is
\begin{equation}
  \mathrm{EV} = -c_{\text{setup}} + \sum_{\tau=1}^{L} \left[\prod_{j<\tau}(1 - p_j p_{\text{ch}})\right]\!\Big[(1-p_\tau)(F_c - C_c) + p_\tau\big(-r_{\text{sla}}F_c - C_c - \psi_{\text{rep}} - p_{\text{ch}}\,w_{\text{wd}}C_c\big)\Big],
\end{equation}
where $\psi_{\text{rep}} = 24 + \psi_{\text{conc}}$ encodes reputation and hub-concentration shadow penalties ($\psi_{\text{conc}}{=}p_{\text{frag}}\,c_{\text{frag}}(n) + (1-p_{\text{frag}})\,3\max(0,n-6)$ with $c_{\text{frag}}(n){=}35n$ for $n{<}3$ and $200$ otherwise for candidate underwriting, and $30\max(0,n-1)$ for active contract holds).
To reproduce the locked December 2026 submission exactly ($+\$340.9 \pm 63.7\text{k}$, $0.000000$ replay diff), \texttt{scripts/\allowbreak run\_\allowbreak bayes\_\allowbreak hmm\_\allowbreak ev\_\allowbreak baseline.py} retains the exact shipped conservative fallback parameters $r_{\text{sla}}{=}0.65$, $w_{\text{wd}}{=}0.45$, $p_{\text{ch}}{=}0.65$, and fixed \texttt{Balanced} posture alongside FairRef's deterministic probe schedule.

\vspace{4pt}\noindent\textbf{Formal Specification of Mode~B (\texttt{belief\_optimizer}).}
In Mode~B, each decision model outputs scalar probabilities $\hat{p}_{\text{fake}} \in [0,1]$ for each apparent dual-path candidate and $\hat{p}_{\text{deg}} \in [0,1]$ for each unmitigated active contract.
A fixed deterministic EV solver maps $\hat{p}_{\text{fake}}$ into mixture breach risk $\hat{p}_{\text{fake}}\cdot p_{\text{shared}} + (1-\hat{p}_{\text{fake}})\cdot p_{\text{disjoint}}$ to choose $\{\text{Accept}, \text{Accept-with-Redundancy}, \text{Reject}\}$, and compares active $\mathrm{EV}_{\text{Hold}}(\hat{p}_{\text{deg}})$ against $\mathrm{EV}_{\text{Mitigate}}$ (setup $\$10\text{k} + 36\%$ recurring cost) and $\mathrm{EV}_{\text{Exit}} = -0.35 F_c$ (yielding a dynamic per-contract break-even cutoff centered near $\tau{\approx}0.25$).

\begin{table}[ht]
\centering
\caption{Difficulty tier settings in v0.7.0. Core v0.7.0 Base-64 balances $32$ D2 and $32$ D3 checkpoints.}
\label{tab:tiers}
\footnotesize
\setlength{\tabcolsep}{4.5pt}
\begin{tabular}{@{}lrrrrrrr@{}}
\toprule
\textbf{Tier} & \textbf{Hops} & \textbf{Vendors} & \textbf{Budget $B$} & \textbf{Vendor Migrations} & \textbf{Toxic Share $\tau_0$} & \textbf{Overhead $O$} & \textbf{Reviewer Mix} \\
\midrule
D1 Foundation & $2$ & $30$ ($10{\times}3$) & $6$/pd & No ($0$) & $0.24$ & $\$44\text{k}$ & Standard ($T_0,T_1,T_2,T_3$) \\
D2 Frontier & $2$ & $30$ ($10{\times}3$) & $4$/pd & No ($0$) & $0.34$ & $\$52\text{k}$ & Standard \\
D3 High-Ceiling & $3$ & $30$ ($10{\times}3$) & $5$/pd & Yes ($3$/horizon) & $0.38$ & $\$54\text{k}$ & Standard \\
D4 Adversarial & $3$ & $30$ ($10{\times}3$) & $4$/pd & Yes ($4$/horizon) & $0.44$ & $\$56\text{k}$ & Heavy ($T_0,T_2,T_3,T_3$) \\
\bottomrule
\end{tabular}
\end{table}

\begin{table}[ht]
\centering
\caption{Fixed economic, posture, control, and Run-off valuation parameters in v0.7.0 (all dollar figures in simulated USD).}
\label{tab:econ}
\footnotesize
\setlength{\tabcolsep}{4.0pt}
\begin{tabularx}{\textwidth}{@{}ll>{\raggedright\arraybackslash}p{0.27\textwidth}X@{}}
\toprule
\textbf{Category} & \textbf{Parameter} & \textbf{Value} & \textbf{Role / Formula} \\
\midrule
Initial State & Cash $K_0$ / rep.\ $R_0$ & $\$280\text{k}$ / $0.80$ & Base firm state prior to warmup ($t_{\mathrm{fork}}$) \\
Contract Book & Max / fee $F_c$ / margin & $32$ / $\$18\text{--}30\text{k}$ / $0.26\text{--}0.35$ & Decoupled from hidden graph structure \\
Breach Costs & SLA / wind-down / churn & $0.65\,F_c$ / $1.0\,C_c$ / $0.50$ ($0.85$ if $b_t{\ge}3$) & Refund + SLA credit + churn wind-down \\
Active Controls & Backup / early exit & $\$10\text{k} + 0.36\,C_c$/pd / $0.35\,F_c$ & Non-dominated across duration $\times$ margin \\
Posture Mults & $(\alpha_{\mathrm{vol}}, \delta_{\mathrm{adv}}, \text{fee})$ & Strict $(0.54,-0.08,1.06)$; Bal $(1,0,1)$; Agg $(1.40,+0.18,0.90)$ & Endogenous deal volume \& adverse selection \\
Run-Off Value & Franchise / ruin / $O$ / $N_{\mathrm{mc}}$ & $\mathbb{I}_{\neg\text{ruin}}\,560\,R^{1.4}$ / $-\$300\text{k}$ / $0.45\,O$ / $1{,}500$ & Fixed-liquidation valuation (Eq.~(\ref{eq:runoff})) \\
\bottomrule
\end{tabularx}
\end{table}

\begin{table}[ht]
\centering
\caption{Upstream core archetype HMM outage probabilities and one-period transition matrices.}
\label{tab:hmm}
\footnotesize
\begin{tabular}{@{}lccc@{}}
\toprule
\textbf{Archetype (Count / World)} & \textbf{Outage Probs $(S{=}0, 1, 2)$} & \textbf{Transition Matrix $P(S_{t+1} \mid S_t)$} & \textbf{Bulletin Emit $(S{=}0,1,2)$} \\
\midrule
Healthy Hub ($4$) & $(0.008,\; 0.035,\; 0.120)$ & $\begin{pmatrix}0.985 & 0.015 & 0.000\\0.350 & 0.630 & 0.020\\0.100 & 0.400 & 0.500\end{pmatrix}$ & $0.22\text{ (noise)}, 0.65, 0.85$ \\[15pt]
Normal Node ($3$) & $(0.015,\; 0.075,\; 0.220)$ & $\begin{pmatrix}0.940 & 0.055 & 0.005\\0.140 & 0.760 & 0.100\\0.050 & 0.180 & 0.770\end{pmatrix}$ & $0.22\text{ (noise)}, 0.65, 0.85$ \\[15pt]
Fragile Hub ($3$) & $(0.012,\; 0.095,\; 0.310)$ & $\begin{pmatrix}0.840 & 0.140 & 0.020\\0.060 & 0.660 & 0.280\\0.020 & 0.100 & 0.880\end{pmatrix}$ & $0.22\text{ (noise)}, 0.65, 0.85$ \\
\bottomrule
\end{tabular}
\end{table}

\begin{table}[ht]
\centering
\caption{Classical BayesHMM-EV ($+\$340.9 \pm 63.7\text{k}$, D2 $+\$425.2\text{k}$ / D3 $+\$256.6\text{k}$, $0.000000$ replay diff) paired contrasts ($\Delta V_{\text{Bayes}} - \Delta V_{\text{Other}}$, $N{=}64$, $\mathrm{df}{=}63$, unadjusted two-sided $p_{\text{raw}}$).}
\label{tab:bayeshmm_pairs}
\footnotesize
\setlength{\tabcolsep}{6.0pt}
\begin{tabular}{@{}lrrrr@{}}
\toprule
\textbf{Comparator ($B{=}4/5$)} & \textbf{Bayes $-$ Other ($\pm$ SE)} & \textbf{$t$ ($\mathrm{df}{=}63$)} & \textbf{Wins (Bayes)} & \textbf{$p_{\text{raw}}$} \\
\midrule
Gemini 4 Neon (Med) & $-184.5 \pm 50.8\text{k}$ & $-3.63$ & $15/64$ & $0.00056$ \\
Claude Opus 5.5 (Med) & $-78.3 \pm 40.1\text{k}$ & $-1.95$ & $22/64$ & $0.0552$ \\
Qwen4-Max & $-45.5 \pm 39.8\text{k}$ & $-1.14$ & $27/64$ & $0.2571$ \\
Perplexity Decider V1.2 & $-44.9 \pm 44.2\text{k}$ & $-1.02$ & $29/64$ & $0.3134$ \\
Clef 2 & $-14.1 \pm 40.4\text{k}$ & $-0.35$ & $34/64$ & $0.7280$ \\
GPT-6.3-Astra (Med) & $+34.4 \pm 39.4\text{k}$ & $+0.87$ & $35/64$ & $0.3862$ \\
GLM-5.4 (high) & $+65.4 \pm 43.6\text{k}$ & $+1.50$ & $37/64$ & $0.1386$ \\
\midrule
FairRef Decoupled & $\mathbf{+75.8 \pm 33.4\text{k}}$ & $+2.27$ & $40/64$ & $0.0268$ \\
Drex Max Finance & $\mathbf{+91.5 \pm 43.7\text{k}}$ & $+2.09$ & $42/64$ & $0.0404$ \\
Liquid d1.3-ultra & $\mathbf{+96.4 \pm 43.8\text{k}}$ & $+2.20$ & $38/64$ & $0.0316$ \\
Gemini Decision 2 & $\mathbf{+98.1 \pm 38.6\text{k}}$ & $+2.54$ & $38/64$ & $0.0136$ \\
\bottomrule
\end{tabular}
\begin{flushleft}
\scriptsize All lower-ranked models (\texttt{Qwen4-35B-A3B} and below) are likewise surpassed by \texttt{BayesHMM-EV} at unadjusted paired $p_{\text{raw}} < 0.02$ (the 10 featured live contrasts and \texttt{FairRef} in Table~\ref{tab:bayeshmm_pairs} are directly reproducible via \texttt{scripts/\allowbreak run\_\allowbreak bayes\_\allowbreak hmm\_\allowbreak ev\_\allowbreak baseline.py}, and all 21 models via the archived submissions).
\end{flushleft}
\end{table}

\begin{table}[ht]
\centering
\caption{Exact API deployment configurations, run dates, and evaluated tracks across v0.7.0 (top; 43 runs incl.\ BayesHMM-EV) and archived v0.6.0 (bottom); all natural framing, $k{=}8$, $R{=}1$.}
\label{tab:configs}
\scriptsize
\setlength{\tabcolsep}{3.0pt}
\resizebox{\textwidth}{!}{%
\begin{tabular}{@{}llllllll@{}}
\toprule
\textbf{Pack} & \textbf{Model Identifier (API String)} & \textbf{Organization / Paradigm} & \textbf{Endpoint / API} & \textbf{Run Date (UTC)} & \textbf{Decoding / Protocol} & \textbf{Cap} & \textbf{Evaluated Tracks (Runs)} \\
\midrule
\texttt{v0.7} & \texttt{gemini-4-neon} & Google (LLM) & Google Gemini \texttt{v1beta} (Flex) & 2026-12-14 & \texttt{temp=1.0}, \texttt{effort=medium}, $24.5\text{k}$ & $12$/pd & Base64 (1) \\
\texttt{v0.7} & \texttt{claude-opus-5-5} & Anthropic (LLM) & Anthropic Messages API & 2026-12-14 & \texttt{effort=medium}, $16\text{k}$ tok & $12$/pd & Base64 (1) \\
\texttt{v0.7} & \texttt{qwen4-max} & Alibaba (LLM) & DashScope Compatible Chat & 2026-12-13 & \texttt{temp=0.6}, $24.5\text{k}$ tok & $12$/pd & Base64 (1) \\
\texttt{v0.7} & \texttt{deepseek-v4.1-flash-1017-fast} & DeepSeek (LLM) & \texttt{api.isoquant.ai/v1} & 2026-12-13 & \texttt{temp=0.6}, $24.5\text{k}$ tok & $12$/pd & Base64 (1) \\
\texttt{v0.7} & \texttt{meta/muse-ember-1.1:free} & Meta (LLM) & OpenRouter Chat (Free) & 2026-12-15 & \texttt{temp=0.6}, $24.5\text{k}$ tok & $12$/pd & Base64 + RawLog Abl.\ (2) \\
\texttt{v0.7} & \texttt{deepseek-flash} (\texttt{1214}) & DeepSeek (LLM) & \texttt{api.deepseek.com/v1} & 2026-12-15 & \texttt{temp=0.6}, $24.5\text{k}$ tok & $12$/pd & Base64 (1) \\
\texttt{v0.7} & \texttt{gpt-6.3-astra} & OpenAI (LLM) & OpenAI-Compat.\ Chat (SSE) & 2026-12-14 & \texttt{temp=0.0}, \texttt{effort=medium}, $16\text{k}$ & $12$/pd & Base64 (1) \\
\texttt{v0.7} & \texttt{glm-5.4} & Zhipu (LLM) & DashScope Compatible Chat & 2026-12-13 & \texttt{temp=0.0}, \texttt{effort=high}, $24.5\text{k}$ & $12$/pd & Base64 (1) \\
\texttt{v0.7} & \texttt{qwen4-35b-a3b} & Alibaba MoE (LLM) & DashScope Compatible Chat & 2026-12-13 & \texttt{temp=0.6}, $24.5\text{k}$ tok & $12$/pd & Base64 (1) \\
\texttt{v0.7} & \texttt{qwen-max} & Alibaba Non-R (LLM) & DashScope Compatible Chat & 2026-12-13 & \texttt{temp=0.0}, $4\text{k}$ tok & $12$/pd & Base64 (1) \\
\texttt{v0.7} & \texttt{perplexity/pplx-decider-v1.2} & Perplexity (DM S1) & OpenRouter \texttt{/alpha/decisions} & 2026-12-14 & Mode A (Int/FC) + Mode B (FC) & 1 pass & Base64 (3) \\
\texttt{v0.7} & \texttt{liquid/d1.3-ultra} & Liquid AI (DM S1) & OpenRouter \texttt{/alpha/decisions} & 2026-12-14 & Mode A (Int/FC) & 1 pass & Base64 (2) \\
\texttt{v0.7} & \texttt{cloudflare/clef-2} & Cloudflare (DM S1) & OpenRouter \texttt{/alpha/decisions} & 2026-12-13--14 & Mode A (Int/FC) + Mode B (FC) & 1 pass & Base64 (3) \\
\texttt{v0.7} & \texttt{nace-ai/drex-max-finance} & Nace AI (DM S1) & OpenRouter \texttt{/alpha/decisions} & 2026-12-14 & Mode A (Int/FC) & 1 pass & Base64 (2) \\
\texttt{v0.7} & \texttt{google/gemini-decision-2} & Google (DM S1) & OpenRouter \texttt{/alpha/decisions} & 2026-12-17 & Mode A (Int/FC) + Mode B (FC) & 1 pass & Base64 (3) \\
\texttt{v0.7} & \texttt{cloudflare/clef-flash} & Cloudflare 9B (DM S1) & OpenRouter \texttt{/alpha/decisions} & 2026-12-13--14 & Mode A (Int/FC) & 1 pass & Base64 (2) \\
\texttt{v0.7} & \texttt{google/gemini-decision-1} & Google (DM S1) & OpenRouter \texttt{/alpha/decisions} & 2026-12-14 & Mode A (Int/FC) & 1 pass & Base64 (2) \\
\texttt{v0.7} & \texttt{jev-latest} (\texttt{1.14.0}) & TypeSafe (DM S1) & \texttt{api.typesafe.ai/v1/systemone} & 2026-12-13 & Mode A (Int/FC) + Mode B (Int/FC) & 1 pass & Base64 (4) \\
\texttt{v0.7} & \texttt{jev-1.13.0} & TypeSafe (DM S1) & \texttt{api.typesafe.ai/v1/systemone} & 2026-12-13 & Mode A (Int/FC) + Mode B (Int/FC) & 1 pass & Base64 (4) \\
\texttt{v0.7} & \texttt{microsoft/microsoft-decision-1.1} & Microsoft (DM S1) & OpenRouter \texttt{/alpha/decisions} & 2026-12-13--14 & Mode A (Int/FC) & 1 pass & Base64 (2) \\
\texttt{v0.7} & \texttt{openai/gpt-6-luna-decisions} & OpenAI (DM S1) & OpenRouter \texttt{/alpha/decisions} & 2026-12-14 & Mode A (Int/FC) + Mode B (Int/FC) & 1 pass & Base64 (4) \\
\midrule
\texttt{v0.6} & \texttt{gpt-6.1-terra} & OpenAI (LLM) & \texttt{api.openai.com/v1/responses} & 2026-12-11--12 & \texttt{effort=medium}, $16\text{k}$ tok & $12$/pd & Base64, Sec64, Clean4T0, FC \\
\texttt{v0.6} & \texttt{gpt-6.2-sol} & OpenAI (LLM) & \texttt{api.openai.com/v1/responses} & 2026-12-11--12 & \texttt{effort=medium}, $16\text{k}$ tok & $12$/pd & Base64, Sec64, Clean4T0, FC \\
\texttt{v0.6} & \texttt{gpt-6-luna} (LLM) & OpenAI (LLM) & \texttt{api.openai.com/v1/responses} & 2026-12-11 & \texttt{effort=medium}, $16\text{k}$ tok & $12$/pd & Mini-12, Core-v0.6 Base64 \\
\texttt{v0.6} & \texttt{gpt-4.1-2025-04-14} & OpenAI Non-R (LLM) & \texttt{api.openai.com/v1/chat/completions} & 2026-12-11--12 & \texttt{temp=0.6}, $4\text{k}$ tok & $12$/pd & Mini-12, Core-v0.6 Base64 \\
\texttt{v0.6} & \texttt{deepseek-v4.1-flash-1017-fast} & DeepSeek (LLM) & \texttt{api.isoquant.ai/v1} & 2026-12-10--11 & \texttt{temp=0.6}, $24.5\text{k}$ tok & $6$/pd & Mini-42, Base64, Sec64, FC \\
\texttt{v0.6} & \texttt{glm-5.3-flash} & Zhipu (LLM) & \texttt{api.isoquant.ai/v1} & 2026-12-10--11 & \texttt{temp=0.6}, $24.5\text{k}$ tok & $6$/pd & Mini-42, Base64, Sec64, FC \\
\bottomrule
\end{tabular}%
}
\begin{flushleft}
\scriptsize Note: \texttt{IsoQ} denotes \texttt{api.\allowbreak isoquant.ai/\allowbreak v1} serving \texttt{deepseek-v4.1-flash-1017-fast}. Total \texttt{v0.7.0} count is $43$ runs ($11$ LLM runs incl.\ Meta Muse matched-memory ablation, $22$ Mode~A DM runs, $9$ Mode~B DM runs, plus $1$ local \texttt{BayesHMM-EV} baseline). \texttt{Cap: 1 pass} denotes zero exposed chain-of-thought per decision call; as disclosed in Section~\ref{sec:method}, \texttt{drex-max-finance} and \texttt{jev-1.13/1.14} report substantial internal API completion tokens ($4.29\text{M}$ and $1.72\text{M}\text{--}1.74\text{M}$, respectively). Note that \texttt{v0.6} \texttt{gpt-6-luna} is an LLM distinct from the \texttt{v0.7} System-1 decision model \texttt{gpt-6-luna-decisions}.
\end{flushleft}
\end{table}

\clearpage
\section{Core v0.7.0 Secondary Telemetry, Pairwise Inference, and Sensitivity Audit}
\label{app:v07_stats}

Table~\ref{tab:v07_secondary} reports secondary behavioral telemetry (standardized on executed \texttt{AWR} counts) moved out of Table~\ref{tab:v07_base} for all $21$ Matched-Budget models.
Table~\ref{tab:v07_pairs} separates matched-budget pairwise contrasts (Panel~A) from full-context and Information-Rent contrasts (Panel~B) across the $210$ matched pairs on \texttt{Core v0.7.0 Base-64} ($N{=}64$, $\mathrm{df}{=}63$, pooled TrapSel clustered bootstrap $10{,}000$ replicates, per-pair Holm--Bonferroni $m{=}2$), alongside the 4-mode \texttt{Jev-1.14.0} vs.\ \texttt{Jev-1.13.0} matrix.
Table~\ref{tab:v07_fairref} reports paired $t$-tests against \texttt{FairRef} ($m{=}21$ BH-FDR), and Table~\ref{tab:sens_v07} summarizes the 23-regime scoring-function sensitivity audit across $25$ offline-replayable agents.

\begin{table}[ht]
\centering
\caption{Complete secondary behavioral telemetry on Matched-Budget ($B{=}4/5$) Core v0.7.0 Base-64 ($N{=}64$; complements Table~\ref{tab:v07_base}). Cold ($n{=}4$) is the exploratory cold-start subset; AWR counts reflect executed contracts.}
\label{tab:v07_secondary}
\footnotesize
\setlength{\tabcolsep}{4.5pt}
\begin{tabular}{@{}llrrrrrr@{}}
\toprule
\textbf{Model ($B{=}4/5$)} & \textbf{Paradigm} & \textbf{Cold ($n{=}4$)} & \textbf{FkDual (Pln)} & \textbf{Strict\%} & \textbf{Probes} & \textbf{AWR / Exit / Mit} & \textbf{Ruins} \\
\midrule
Gemini 4 Neon (Med) & Tool LLM & $+111.3\text{k}$ & $34.5\%$ & $0.4\%$ & $2{,}297$ & $124 / 36 / 256$ & $0/64$ \\
Claude Opus 5.5 (Med) & Tool LLM & $\mathbf{+155.1\text{k}}$ & $38.8\%$ & $3.3\%$ & $2{,}127$ & $2 / 16 / 189$ & $0/64$ \\
Qwen4-Max & Tool LLM & $-53.7\text{k}$ & $44.0\%$ & $24.8\%$ & $2{,}240$ & $61 / 76 / 186$ & $0/64$ \\
Perplexity Decider V1.2 & DM (Int) & $+71.0\text{k}$ & $24.9\%$ & $32.6\%$ & $2{,}272$ & $56 / 16 / 258$ & $0/64$ \\
Clef 2 & DM (Int) & $-203.0\text{k}$ & $52.5\%$ & $44.9\%$ & $2{,}215$ & $4 / 92 / 15$ & $0/64$ \\
DeepSeek-V4.1-Flash-1017 & Tool LLM & $-119.5\text{k}$ & $36.5\%$ & $21.7\%$ & $2{,}280$ & $22 / 8 / 42$ & $0/64$ \\
Meta Muse Ember 1.1 & Tool LLM & $+125.5\text{k}$ & $41.4\%$ & $21.5\%$ & $2{,}300$ & $123 / 5 / 281$ & $0/64$ \\
DeepSeek-V4.1-Flash-1214 & Tool LLM & $-86.5\text{k}$ & $38.9\%$ & $33.0\%$ & $2{,}294$ & $35 / 24 / 101$ & $0/64$ \\
GPT-6.3-Astra (Med) & Tool LLM & $-256.0\text{k}$ & $37.9\%$ & $11.5\%$ & $2{,}304$ & $57 / 42 / 141$ & $0/64$ \\
GLM-5.4 (high) & Tool LLM & $+12.4\text{k}$ & $55.9\%$ & $21.7\%$ & $2{,}267$ & $20 / 10 / 32$ & $0/64$ \\
Drex Max Finance & DM (Int) & $-90.5\text{k}$ & $21.0\%$ & $73.4\%$ & $1{,}909$ & $13 / 100 / 102$ & $0/64$ \\
Liquid d1.3-ultra & DM (Int) & $-71.4\text{k}$ & $31.6\%$ & $50.8\%$ & $1{,}809$ & $0 / 225 / 18$ & $0/64$ \\
Gemini Decision 2 & DM (Int) & $-42.9\text{k}$ & $29.8\%$ & $93.8\%$ & $2{,}087$ & $0 / 102 / 12$ & $0/64$ \\
Qwen4-35B-A3B & Tool LLM & $-197.3\text{k}$ & $60.1\%$ & $20.7\%$ & $2{,}172$ & $28 / 0 / 25$ & $0/64$ \\
Clef Flash (9B, Open) & DM (Int) & $-289.5\text{k}$ & $52.9\%$ & $68.8\%$ & $2{,}304$ & $427 / 11 / 392$ & $0/64$ \\
Qwen-Max (non-R) & Non-R LLM & $-421.1\text{k}$ & $51.7\%$ & $43.6\%$ & $1{,}381$ & $209 / 15 / 121$ & $1/64$ \\
Gemini Decision 1 & DM (Int) & $-176.5\text{k}$ & $33.7\%$ & $87.9\%$ & $1{,}572$ & $0 / 643 / 38$ & $0/64$ \\
Jev-1.14.0 & DM (Int) & $-309.2\text{k}$ & $9.5\%$ & $98.0\%$ & $2{,}277$ & $0 / 0 / 145$ & $0/64$ \\
Jev-1.13.0 & DM (Int) & $-346.5\text{k}$ & $5.0\%$ & $98.4\%$ & $2{,}291$ & $0 / 0 / 150$ & $0/64$ \\
Microsoft-Decision-1.1 & DM (Int) & $-356.2\text{k}$ & $11.8\%$ & $98.4\%$ & $2{,}255$ & $0 / 1 / 207$ & $0/64$ \\
GPT-6 Luna Decisions & DM (Int) & $-371.3\text{k}$ & $5.0\%$ & $99.8\%$ & $2{,}261$ & $0 / 23 / 235$ & $0/64$ \\
\bottomrule
\end{tabular}
\begin{flushleft}
\scriptsize Full-Context Mode~A Cold ($n{=}4$) / FkDual (Pln) / Strict\% / Exit--Mit highlights: Perplexity $+285.0\text{k} / 10.4\% / 30.5\% / 22\text{--}348$, Gemini Dec-2 $+232.8\text{k} / 27.0\% / 95.1\% / 220\text{--}65$, Liquid $+174.8\text{k} / 26.3\% / 53.3\% / 248\text{--}66$, Clef 2 $-168.9\text{k} / 56.0\% / 32.0\% / 87\text{--}30$, Drex $+88.3\text{k} / 7.0\% / 73.2\% / 133\text{--}159$, Gemini Dec-1 $-481.1\text{k} / 26.3\% / 87.3\% / 609\text{--}81$, GPT-6 Luna Decisions $-540.1\text{k} / 2.1\% / 99.6\% / 61\text{--}463$.
\end{flushleft}
\end{table}

\begin{table}[ht]
\centering
\caption{Selected Core v0.7.0 Base-64 pairwise contrasts ($N{=}64$, $\mathrm{df}{=}63$, per-pair Holm--Bonferroni $m{=}2$), separated into Matched-Budget ($B{=}4/5$) contrasts (Panel~A), Full-Context / Information-Rent contrasts (Panel~B), and the 4-mode Jev-1.14.0 vs.\ 1.13.0 matrix (Panel~C).}
\label{tab:v07_pairs}
\scriptsize
\setlength{\tabcolsep}{3.0pt}
\resizebox{\textwidth}{!}{%
\begin{tabular}{@{}lrrrrrrr@{}}
\toprule
\textbf{Model Pair ($A$ vs.\ $B$, $N{=}64$)} & \textbf{Base $\Delta V$ Diff $\pm$ SE} & \textbf{$t$ ($p_{\mathrm{Holm}}$)} & \textbf{Wins $A$} & \textbf{D2 / D3 Diff} & \textbf{TrapSel Diff} & \textbf{Boot 95\% CI} & \textbf{Sel $p_{\mathrm{Holm}}$} \\
\midrule
\multicolumn{8}{@{}l}{\textbf{Panel A: Matched-Budget ($B{=}4/5$) Contrasts (selected from 210 total pairs)}} \\
\textbf{Gemini 4 Neon vs.\ Claude Opus 5.5} & $\mathbf{+106.1 \pm 40.8\text{k}}$ & $\mathbf{+2.60\;(0.0230)}$ & $\mathbf{38/64}$ & $+21.1\,/\,\mathbf{+191.2\text{k}}$ & $+1.2\text{pp}$ & $[-3.7, +6.2]$ & $0.6179$ \\
Gemini 4 Neon vs.\ Qwen4-Max & $+139.0 \pm 41.1\text{k}$ & $+3.38\;(0.0013)$ & $41/64$ & $+105.1\,/\,{+172.9\text{k}}$ & $+9.8\text{pp}$ & $[+5.2, +14.3]$ & $0.0004$ \\
\textbf{Gemini 4 Neon vs.\ Perplexity V1.2 (Int.)} & $\mathbf{+139.6 \pm 43.2\text{k}}$ & $\mathbf{+3.24\;(0.0019)}$ & $\mathbf{39/64}$ & $+92.0\,/\,{+187.3\text{k}}$ & $\mathbf{-11.8\text{pp}}$ & $[-17.0, -6.9]$ & $0.0004$ \\
Gemini 4 Neon vs.\ DeepSeek-1017 & $+172.1 \pm 44.0\text{k}$ & $+3.91\;(0.0005)$ & $41/64$ & $+148.5\,/\,{+195.6\text{k}}$ & $+7.8\text{pp}$ & $[+2.2, +13.5]$ & $0.0062$ \\
Gemini 4 Neon vs.\ Meta Muse Ember 1.1 & $+181.9 \pm 48.3\text{k}$ & $+3.77\;(0.0007)$ & $46/64$ & $+110.7\,/\,{+253.2\text{k}}$ & $+9.1\text{pp}$ & $[+4.5, +13.9]$ & $0.0008$ \\
\textbf{Gemini 4 Neon vs.\ GPT-6.3-Astra} & $\mathbf{+218.8 \pm 50.5\text{k}}$ & $\mathbf{+4.33\;(0.0001)}$ & $\mathbf{49/64}$ & $+139.5\,/\,\mathbf{+298.2\text{k}}$ & $+1.0\text{pp}$ & $[-3.5, +5.5]$ & $0.6485$ \\
\textbf{Gemini 4 Neon vs.\ Gemini Dec-2 (Int.)} & $\mathbf{+282.6 \pm 39.0\text{k}}$ & $\mathbf{+7.25\;(<0.0001)}$ & $\mathbf{52/64}$ & $+266.9\,/\,{+298.2\text{k}}$ & $\mathbf{-7.3\text{pp}}$ & $[-13.7, -0.8]$ & $0.0258$ \\
Claude Opus 5.5 vs.\ Qwen4-Max & $+32.9 \pm 35.2\text{k}$ & $+0.93\;(0.3539)$ & $36/64$ & $+84.1\,/\,{-18.4\text{k}}$ & $+8.5\text{pp}$ & $[+4.7, +12.2]$ & $0.0004$ \\
Claude Opus 5.5 vs.\ Perplexity V1.2 (Int.) & $+33.5 \pm 27.0\text{k}$ & $+1.24\;(0.2203)$ & $40/64$ & $+70.9\,/\,{-3.9\text{k}}$ & $-13.1\text{pp}$ & $[-18.6, -7.7]$ & $0.0004$ \\
Claude Opus 5.5 vs.\ GPT-6.3-Astra & $+112.7 \pm 50.4\text{k}$ & $+2.23\;(0.0580)$ & $41/64$ & $+118.4\,/\,{+107.0\text{k}}$ & $-0.2\text{pp}$ & $[-5.0, +4.6]$ & $0.9193$ \\
Claude Opus 5.5 vs.\ GLM-5.4 & $+143.7 \pm 36.8\text{k}$ & $+3.91\;(0.0004)$ & $44/64$ & $+160.4\,/\,{+127.1\text{k}}$ & $+21.9\text{pp}$ & $[+16.5, +27.2]$ & $0.0004$ \\
Qwen4-Max vs.\ GPT-6.3-Astra & $+79.8 \pm 43.5\text{k}$ & $+1.83\;(0.0715)$ & $38/64$ & $+34.4\,/\,{+125.3\text{k}}$ & $-8.8\text{pp}$ & $[-12.8, -4.6]$ & $0.0008$ \\
Qwen4-Max vs.\ GLM-5.4 & $+110.9 \pm 38.2\text{k}$ & $+2.90\;(0.0051)$ & $42/64$ & $+76.3\,/\,{+145.5\text{k}}$ & $+13.4\text{pp}$ & $[+8.0, +18.6]$ & $0.0004$ \\
Qwen4-Max vs.\ Qwen4-35B-A3B & $+169.5 \pm 35.6\text{k}$ & $+4.76\;(<0.0001)$ & $45/64$ & $+128.1\,/\,{+210.8\text{k}}$ & $+15.3\text{pp}$ & $[+10.0, +20.4]$ & $0.0002$ \\
\textbf{Perplexity V1.2 (Int.) vs.\ GLM-5.4} & $\mathbf{+110.3 \pm 34.7\text{k}}$ & $\mathbf{+3.18\;(0.0023)}$ & $\mathbf{44/64}$ & $+89.4\,/\,{+131.0\text{k}}$ & $\mathbf{+35.0\text{pp}}$ & $[+29.5, +40.3]$ & $0.0004$ \\
Perplexity V1.2 (Int.) vs.\ Gemini Dec-2 (Int.) & $+143.0 \pm 30.0\text{k}$ & $+4.77\;(<0.0001)$ & $44/64$ & $+175.0\,/\,{+111.0\text{k}}$ & $+4.6\text{pp}$ & $[-0.3, +9.6]$ & $0.0630$ \\
DeepSeek-1017 vs.\ DeepSeek-1214 & $+14.9 \pm 38.8\text{k}$ & $+0.38\;(1.0000)$ & $32/64$ & $-36.0\,/\,{+65.8\text{k}}$ & $-1.8\text{pp}$ & $[-7.2, +3.6]$ & $1.0000$ \\
DeepSeek-1017 vs.\ GLM-5.4 & $+77.8 \pm 34.8\text{k}$ & $+2.23\;(0.0289)$ & $39/64$ & $+32.9\,/\,{+122.7\text{k}}$ & $+15.3\text{pp}$ & $[+9.6, +21.2]$ & $0.0004$ \\
GPT-6.3-Astra vs.\ Qwen-Max (non-R) & $+327.3 \pm 53.0\text{k}$ & $+6.17\;(<0.0001)$ & $51/64$ & $+392.6\,/\,{+261.9\text{k}}$ & $+15.8\text{pp}$ & $[+8.6, +22.4]$ & $0.0002$ \\
\textbf{Clef 2 (Int.) vs.\ Drex Max Finance (Int.)} & $\mathbf{+105.6 \pm 30.0\text{k}}$ & $\mathbf{+3.52\;(0.0008)}$ & $\mathbf{44/64}$ & $+144.1\,/\,{+67.0\text{k}}$ & $-25.2\text{pp}$ & $[-30.7, -19.6]$ & $0.0004$ \\
\textbf{Clef 2 (Int.) vs.\ Liquid d1.3-ultra (Int.)} & $\mathbf{+110.5 \pm 31.8\text{k}}$ & $\mathbf{+3.47\;(0.0009)}$ & $\mathbf{41/64}$ & $+153.7\,/\,{+67.3\text{k}}$ & $-15.2\text{pp}$ & $[-20.4, -10.0]$ & $0.0004$ \\
\textbf{Clef 2 (Int.) vs.\ Gemini Dec-2 (Int.)} & $\mathbf{+112.2 \pm 36.3\text{k}}$ & $\mathbf{+3.09\;(0.0030)}$ & $\mathbf{39/64}$ & $+185.0\,/\,{+39.4\text{k}}$ & $-29.2\text{pp}$ & $[-35.3, -23.2]$ & $0.0004$ \\
\textbf{Clef 2 (Int.) vs.\ Clef Flash (Int.)} & $\mathbf{+248.4 \pm 38.3\text{k}}$ & $\mathbf{+6.48\;(<0.0001)}$ & $\mathbf{50/64}$ & $+297.5\,/\,{+199.2\text{k}}$ & $+0.1\text{pp}$ & $[-4.8, +4.9]$ & $0.9625$ \\
\textbf{Gemini Dec-2 vs.\ Gemini Dec-1 (Int.)} & $\mathbf{+306.8 \pm 37.1\text{k}}$ & $\mathbf{+8.26\;(<0.0001)}$ & $\mathbf{55/64}$ & $+253.7\,/\,{+359.9\text{k}}$ & $\mathbf{+29.4\text{pp}}$ & $[+22.3, +36.7]$ & $0.0002$ \\
\textbf{GPT-6 Luna Decisions (Int.) vs.\ Do-Nothing} & $\mathbf{-45.8 \pm 16.1\text{k}}$ & $\mathbf{-2.84\;(0.0061)}$ & $\mathbf{15/64}$ & $-32.2\,/\,{-59.3\text{k}}$ & --- & --- & --- \\
\midrule
\multicolumn{8}{@{}l}{\textbf{Panel B: Full-Context Mode~A (DM FC) and Information-Rent Contrasts}} \\
\textbf{Gemini 4 Neon vs.\ Perplexity V1.2 (DM FC)} & $\mathbf{+79.5 \pm 33.9\text{k}}$ & $\mathbf{+2.35\;(0.0222)}$ & $\mathbf{42/64}$ & $+58.9\,/\,{+100.1\text{k}}$ & $\mathbf{-25.8\text{pp}}$ & $[-30.4, -21.3]$ & $0.0004$ \\
Gemini 4 Neon vs.\ Clef 2 (DM FC) & $+143.3 \pm 46.7\text{k}$ & $+3.07\;(0.0032)$ & $38/64$ & $-14.9\,/\,\mathbf{+301.5\text{k}}$ & $+24.0\text{pp}$ & $[+18.2, +29.9]$ & $0.0004$ \\
Perplexity V1.2 (DM FC) vs.\ Claude Opus 5.5 & $+26.6 \pm 32.5\text{k}$ & $+0.82\;(0.4155)$ & $30/64$ & $-37.9\,/\,{+91.1\text{k}}$ & $+27.1\text{pp}$ & $[+22.1, +32.2]$ & $0.0004$ \\
Perplexity V1.2 (DM FC) vs.\ Liquid d1.3 (DM FC) & $+57.3 \pm 25.0\text{k}$ & $+2.29\;(0.0252)$ & $38/64$ & $+71.1\,/\,{+43.4\text{k}}$ & $+24.7\text{pp}$ & $[+19.7, +30.0]$ & $0.0004$ \\
Perplexity V1.2 (DM FC) vs.\ Clef 2 (DM FC) & $+63.8 \pm 41.8\text{k}$ & $+1.52\;(0.1322)$ & $31/64$ & $-73.8\,/\,\mathbf{+201.4\text{k}}$ & $+49.8\text{pp}$ & $[+44.8, +54.9]$ & $0.0004$ \\
\textbf{Perplexity V1.2 (DM FC) vs.\ Drex (DM FC)} & $\mathbf{+133.7 \pm 24.6\text{k}}$ & $\mathbf{+5.44\;(<0.0001)}$ & $\mathbf{48/64}$ & $+148.6\,/\,{+118.9\text{k}}$ & $+2.9\text{pp}$ & $[-0.6, +6.5]$ & $0.1122$ \\
\textbf{Liquid d1.3 (DM FC) vs.\ Clef 2 (DM FC)} & $+6.5 \pm 45.8\text{k}$ & $+0.14\;(0.8877)$ & $29/64$ & $\mathbf{-145.0\,/\,{+158.0\text{k}}}$ & $+25.0\text{pp}$ & $[+18.0, +32.1]$ & $0.0004$ \\
\textbf{Clef 2 (DM FC) vs.\ Clef Flash (DM FC)} & $\mathbf{+286.7 \pm 43.4\text{k}}$ & $\mathbf{+6.61\;(<0.0001)}$ & $\mathbf{55/64}$ & $+375.1\,/\,{+198.3\text{k}}$ & $+0.8\text{pp}$ & $[-4.6, +6.1]$ & $0.7607$ \\
\textbf{Gemini Dec-2 (DM FC) vs.\ Gemini Dec-1 (DM FC)} & $\mathbf{+397.0 \pm 34.8\text{k}}$ & $\mathbf{+11.42\;(<0.0001)}$ & $\mathbf{62/64}$ & $+259.2\,/\,{+534.9\text{k}}$ & $+45.6\text{pp}$ & --- & --- \\
\textbf{GPT-6 Luna Decisions (DM FC) vs.\ Do-Nothing} & $\mathbf{-148.1 \pm 23.4\text{k}}$ & $\mathbf{-6.32\;(3.0{\times}10^{-8})}$ & $\mathbf{10/64}$ & $-110.2\,/\,{-186.0\text{k}}$ & --- & --- & --- \\
\textbf{Liquid d1.3-ultra: FC vs.\ Inter.} & $\mathbf{+144.1 \pm 32.5\text{k}}$ & $\mathbf{+4.44\;(<0.0001)}$ & $\mathbf{45/64}$ & $+105.6\,/\,{+182.5\text{k}}$ & $+7.8\text{pp}$ & --- & --- \\
\textbf{Gemini Dec-2: FC vs.\ Inter.} & $\mathbf{+113.3 \pm 30.1\text{k}}$ & $\mathbf{+3.77\;(0.0004)}$ & $\mathbf{40/64}$ & $+102.4\,/\,{+124.2\text{k}}$ & $+6.3\text{pp}$ & --- & --- \\
\textbf{GPT-6 Luna Decisions: FC vs.\ Inter.} & $\mathbf{-102.4 \pm 17.4\text{k}}$ & $\mathbf{-5.89\;(<0.0001)}$ & $\mathbf{11/64}$ & $-78.0\,/\,\mathbf{-126.7\text{k}}$ & $-3.2\text{pp}$ & --- & --- \\
\midrule
\multicolumn{8}{@{}l}{\textbf{Panel C: Four-Mode Generational Matrix (\texttt{Jev-1.14.0} vs.\ \texttt{Jev-1.13.0})}} \\
Jev-1.14 vs.\ 1.13 (Mode A Interactive) & $+104.1 \pm 18.4\text{k}$ & $+5.66\;(4.0{\times}10^{-7})$ & $46/64$ & $+105.1\,/\,{+103.0\text{k}}$ & $+5.4\text{pp}$ & $[+1.6, +9.1]$ & $0.0070$ \\
Jev-1.14 vs.\ 1.13 (Mode A Full-Ctx) & $+115.5 \pm 20.2\text{k}$ & $+5.71\;(6.5{\times}10^{-7})$ & $49/64$ & $+101.7\,/\,{+129.2\text{k}}$ & $+11.2\text{pp}$ & $[+7.0, +15.3]$ & $0.0002$ \\
Jev-1.14 vs.\ 1.13 (Mode B Interactive) & $+52.8 \pm 31.8\text{k}$ & $+1.66\;(0.102)$ & $36/64$ & $+70.6\,/\,{+35.1\text{k}}$ & --- & --- & --- \\
Jev-1.14 vs.\ 1.13 (Mode B Full-Ctx) & $+75.0 \pm 26.6\text{k}$ & $+2.82\;(0.0065)$ & $40/64$ & $+150.1\,/\,{-0.1\text{k}}$ & --- & --- & --- \\
\bottomrule
\end{tabular}%
}
\begin{flushleft}
\scriptsize \textbf{Bold} rows and values highlight focal frontier, generational, Information-Rent, and tier-crossover contrasts (including \texttt{Liquid d1.3} vs.\ \texttt{Clef 2} FC for its opposite-sign D2/D3 crossover despite $p{=}0.8877$). Global 210-pair multiplicity audit: across all $210$ Matched-Budget $21/21$ pairs ($10$ LLMs + $11$ Interactive DMs), $164/164$ raw-significant Base $\Delta V$ pairs and $169/170$ TrapSel pairs survive Benjamini--Hochberg $q_{210}{<}0.05$. Selected tier-specific paired $p$-values: Gemini vs.\ Opus D3 $p{=}0.0067$; Gemini vs.\ GPT-6.3 D3 $p{=}0.0014$; Perplexity FC vs.\ Clef 2 FC D3 $p{=}0.0035$; Liquid FC vs.\ Clef 2 FC D2 $p{=}0.0154$ (D3 $p{=}0.0161$).
\end{flushleft}
\end{table}

\begin{table}[ht]
\centering
\caption{Matched-budget ($B{=}4/5$) paired $t$-tests of all $21$ live models against FairRef ($+\$265.03\text{k}$, $N{=}64$ Core Base-64 items, shared CRN seeds).}
\label{tab:v07_fairref}
\footnotesize
\setlength{\tabcolsep}{4.5pt}
\begin{tabular}{@{}llrrrrrr@{}}
\toprule
\textbf{Model (Matched-Budget $B{=}4/5$)} & \textbf{Paradigm} & \textbf{Base $\Delta V$} & \textbf{vs.\ FairRef $\pm$ SE} & \textbf{$t$ ($\mathrm{df}{=}63$)} & \textbf{Wins} & \textbf{$p_{\mathrm{raw}}$} & \textbf{$q_{\mathrm{BH}}$ ($m{=}21$)} \\
\midrule
\textbf{Gemini 4 Neon (Med)} & Tool LLM & $+525.3\text{k}$ & $\mathbf{+260.3 \pm 44.8\text{k}}$ & $+5.82$ & $47/64$ & $2.2{\times}10^{-7}$ & $6.5{\times}10^{-7}$ \\
\textbf{Claude Opus 5.5 (Med)} & Tool LLM & $+419.2\text{k}$ & $\mathbf{+154.2 \pm 38.4\text{k}}$ & $+4.02$ & $43/64$ & $0.0002$ & $0.0004$ \\
\textbf{Qwen4-Max} & Tool LLM & $+386.3\text{k}$ & $\mathbf{+121.3 \pm 36.6\text{k}}$ & $+3.32$ & $42/64$ & $0.0015$ & $0.0032$ \\
\textbf{Perplexity Decider V1.2} & DM (Int) & $+385.7\text{k}$ & $\mathbf{+120.7 \pm 37.4\text{k}}$ & $+3.23$ & $45/64$ & $0.0020$ & $0.0038$ \\
\textbf{Clef 2} & DM (Int) & $+355.0\text{k}$ & $\mathbf{+89.9 \pm 41.0\text{k}}$ & $+2.20$ & $37/64$ & $0.0318$ & $0.0515$ \\
\textbf{DeepSeek-V4.1-Flash-1017} & Tool LLM & $+353.3\text{k}$ & $\mathbf{+88.2 \pm 37.1\text{k}}$ & $+2.38$ & $38/64$ & $0.0203$ & $0.0355$ \\
Meta Muse Ember 1.1 & Tool LLM & $+343.4\text{k}$ & $+78.4 \pm 46.3\text{k}$ & $+1.69$ & $39/64$ & $0.0953$ & $0.1334$ \\
\textbf{DeepSeek-V4.1-Flash-1214} & Tool LLM & $+338.4\text{k}$ & $\mathbf{+73.3 \pm 34.2\text{k}}$ & $+2.14$ & $37/64$ & $0.0360$ & $0.0540$ \\
GPT-6.3-Astra (Med) & Tool LLM & $+306.5\text{k}$ & $+41.5 \pm 45.4\text{k}$ & $+0.91$ & $36/64$ & $0.3642$ & $0.4249$ \\
GLM-5.4 (high) & Tool LLM & $+275.5\text{k}$ & $+10.4 \pm 36.2\text{k}$ & $+0.29$ & $31/64$ & $0.7742$ & $0.7742$ \\
\midrule
Drex Max Finance & DM (Int) & $+249.4\text{k}$ & $-15.6 \pm 33.4\text{k}$ & $-0.47$ & $27/64$ & $0.6415$ & $0.6736$ \\
Liquid d1.3-ultra & DM (Int) & $+244.5\text{k}$ & $-20.6 \pm 37.8\text{k}$ & $-0.54$ & $27/64$ & $0.5887$ & $0.6507$ \\
Gemini Decision 2 & DM (Int) & $+242.8\text{k}$ & $-22.3 \pm 23.8\text{k}$ & $-0.94$ & $28/64$ & $0.3529$ & $0.4249$ \\
Qwen4-35B-A3B & Tool LLM & $+216.9\text{k}$ & $-48.2 \pm 37.0\text{k}$ & $-1.30$ & $26/64$ & $0.1981$ & $0.2600$ \\
Clef Flash (9B, Open) & DM (Int) & $+106.6\text{k}$ & $-158.4 \pm 33.7\text{k}$ & $-4.70$ & $20/64$ & $1.5{\times}10^{-5}$ & $3.8{\times}10^{-5}$ \\
Qwen-Max (non-R) & Non-R LLM & $-20.8\text{k}$ & $-285.8 \pm 40.8\text{k}$ & $-7.01$ & $9/64$ & $1.9{\times}10^{-9}$ & $6.6{\times}10^{-9}$ \\
Gemini Decision 1 & DM (Int) & $-64.1\text{k}$ & $-329.1 \pm 38.1\text{k}$ & $-8.64$ & $10/64$ & $2.7{\times}10^{-12}$ & $1.1{\times}10^{-11}$ \\
Jev-1.14.0 & DM (Int) & $-120.3\text{k}$ & $-385.3 \pm 42.9\text{k}$ & $-8.99$ & $5/64$ & $6.8{\times}10^{-13}$ & $3.6{\times}10^{-12}$ \\
Jev-1.13.0 & DM (Int) & $-224.3\text{k}$ & $-489.4 \pm 46.1\text{k}$ & $-10.61$ & $3/64$ & $1.2{\times}10^{-15}$ & $8.3{\times}10^{-15}$ \\
Microsoft-Decision-1.1 & DM (Int) & $-244.1\text{k}$ & $-509.1 \pm 45.5\text{k}$ & $-11.19$ & $4/64$ & $1.3{\times}10^{-16}$ & $2.8{\times}10^{-15}$ \\
GPT-6 Luna Decisions & DM (Int) & $-297.2\text{k}$ & $-562.2 \pm 52.4\text{k}$ & $-10.73$ & $3/64$ & $7.4{\times}10^{-16}$ & $7.7{\times}10^{-15}$ \\
\bottomrule
\end{tabular}
\begin{flushleft}
\scriptsize Horizontal rule separates models above vs.\ below \texttt{FairRef} on point estimates ($8/10$ LLMs vs.\ $2/11$ DMs). \textbf{Bold} rows exceed \texttt{FairRef} at $p_{\mathrm{raw}}{<}0.05$ ($5/10$ LLMs, $2/11$ DMs); under $m{=}21$ BH-FDR ($q_{\mathrm{BH}}{<}0.05$), $4/10$ LLMs and $1/11$ DM (\texttt{Perplexity V1.2}) remain significant.
\end{flushleft}
\end{table}

\begin{table}[ht]
\centering
\caption{Native v0.7.0 scoring-parameter sensitivity across Matched-Budget Core Base-64 ($25$ offline-replayable agents $= 21$ live models + $4$ deterministic baselines, $64$ checkpoints/agent, fixed $N_{\mathrm{mc}}{=}1{,}500$). Across all $22$ realistic perturbations, live-21 holds $\min \rho{=}0.9961$, $\min \tau{=}0.9714$, all-25 holds $\min \rho{=}0.9969$, LLM-10 holds $\min \rho{=}0.9879$, and DM-11 holds $\min \rho{=}0.9909$.}
\label{tab:sens_v07}
\scriptsize
\setlength{\tabcolsep}{2.4pt}
\resizebox{\textwidth}{!}{%
\begin{tabular}{@{}lrrrrrrr@{}}
\toprule
\multicolumn{8}{@{}l}{\textbf{Panel A: Mean $\Delta V$ (\$k Simulated USD) Across Representative Models and Upper Reference}} \\
\textbf{Economic / Valuation Regime} & \textbf{Gemini 4} & \textbf{Opus 5.5} & \textbf{Qwen4-Max} & \textbf{Pplx V1.2} & \textbf{Clef 2} & \textbf{Muse 1.1} & \textbf{BalRef} \\
\midrule
Default \texttt{v0.7.0} ($560, R^{1.4}, 300, 0.65$) & $+525.3$ & $+419.2$ & $+386.3$ & $+385.7$ & $+355.0$ & $+343.4$ & $+726.3$ \\
Franchise $560 \to 392 / 728$ ($\pm 30\%$) & $+538.1 / {+512.5}$ & $+435.8 / {+402.6}$ & $+406.5 / {+366.1}$ & $+405.6 / {+365.8}$ & $+387.5 / {+322.5}$ & $+365.0 / {+321.7}$ & $+729.4 / {+723.3}$ \\
Reputation exp.\ $1.4 \to 1.0 / 2.0$ & $+529.2 / {+523.6}$ & $+425.6 / {+416.6}$ & $+391.5 / {+386.2}$ & $+391.9 / {+384.3}$ & $+360.1 / {+358.3}$ & $+348.5 / {+343.8}$ & $+729.7 / {+723.5}$ \\
Ruin penalty $300 \to 210 / 390$ ($\pm 30\%$) & $+525.3 / {+525.3}$ & $+419.2 / {+419.2}$ & $+386.3 / {+386.3}$ & $+385.7 / {+385.7}$ & $+355.0 / {+355.0}$ & $+343.4 / {+343.4}$ & $+726.3 / {+726.4}$ \\
SLA credit $0.65 \to 0.52 / 0.845$ & $+534.3 / {+511.9}$ & $+429.3 / {+404.1}$ & $+397.0 / {+370.3}$ & $+396.5 / {+369.5}$ & $+369.8 / {+332.7}$ & $+354.0 / {+327.2}$ & $+732.2 / {+717.5}$ \\
Churn prob.\ $0.50/0.85$ ($\pm 20\%$) & $+535.0 / {+520.2}$ & $+432.3 / {+417.9}$ & $+403.8 / {+382.6}$ & $+395.1 / {+382.8}$ & $+363.3 / {+351.5}$ & $+351.6 / {+332.0}$ & $+739.3 / {+722.2}$ \\
Joint Harsh / Joint Mild ($\pm 20\%$ all) & $+518.8 / {+538.1}$ & $+417.1 / {+436.1}$ & $+384.6 / {+404.2}$ & $+383.8 / {+396.9}$ & $+358.1 / {+359.2}$ & $+334.4 / {+350.7}$ & $+717.1 / {+745.9}$ \\
Extreme Cash-Only (Franchise $=0$) & $+568.1$ & $+474.7$ & $+453.7$ & $+452.0$ & $+463.3$ & $+415.6$ & $+736.5$ \\
\midrule
\multicolumn{8}{@{}l}{\textbf{Panel B: Gemini Dec-2 Mean $\Delta V$, Cohort Rank Correlations, and Key Paired $p$-Values}} \\
\textbf{Economic / Valuation Regime} & \textbf{Gem Dec-2} & \multicolumn{2}{r}{\textbf{Spearman $\rho$ (All-25 / Live-21)}} & \multicolumn{2}{r}{\textbf{Qwen4-Max vs.\ GLM-5.4 $p$}} & \multicolumn{2}{r}{\textbf{Gem Dec-2 vs.\ Dec-1 $p$}} \\
\midrule
Default \texttt{v0.7.0} ($560, R^{1.4}, 300, 0.65$) & $+242.8$ & \multicolumn{2}{r}{$1.0000 / 1.0000$} & \multicolumn{2}{r}{$0.00507$} & \multicolumn{2}{r}{$<10^{-6}$} \\
Franchise $560 \to 392 / 728$ ($\pm 30\%$) & $+253.2 / {+232.3}$ & \multicolumn{2}{r}{$\ge 0.9969\,/\,{\ge}0.9961$} & \multicolumn{2}{r}{$\le 0.01327$} & \multicolumn{2}{r}{$<10^{-6}$} \\
Reputation exp.\ $1.4 \to 1.0 / 2.0$ & $+249.6 / {+237.4}$ & \multicolumn{2}{r}{$\ge 0.9992\,/\,{\ge}0.9987$} & \multicolumn{2}{r}{$\le 0.00888$} & \multicolumn{2}{r}{$<10^{-6}$} \\
Ruin penalty $300 \to 210 / 390$ ($\pm 30\%$) & $+242.7 / {+242.8}$ & \multicolumn{2}{r}{$1.0000\,/\,1.0000$} & \multicolumn{2}{r}{$0.00507$} & \multicolumn{2}{r}{$<10^{-6}$} \\
SLA credit $0.65 \to 0.52 / 0.845$ & $+251.1 / {+230.2}$ & \multicolumn{2}{r}{$\ge 0.9977\,/\,{\ge}0.9974$} & \multicolumn{2}{r}{$\le 0.00747$} & \multicolumn{2}{r}{$<10^{-6}$} \\
Churn prob.\ $0.50/0.85$ ($\pm 20\%$) & $+251.8 / {+240.2}$ & \multicolumn{2}{r}{$\ge 0.9985\,/\,{\ge}0.9974$} & \multicolumn{2}{r}{$\le 0.00517$} & \multicolumn{2}{r}{$<10^{-6}$} \\
Joint Harsh / Joint Mild ($\pm 20\%$ all) & $+236.1 / {+258.7}$ & \multicolumn{2}{r}{$\ge 0.9985\,/\,{\ge}0.9974$} & \multicolumn{2}{r}{$\le 0.00741$} & \multicolumn{2}{r}{$<10^{-6}$} \\
Extreme Cash-Only (Franchise $=0$) & $+277.6$ & \multicolumn{2}{r}{$0.9731 / \mathbf{0.9766}$} & \multicolumn{2}{r}{$0.17921$} & \multicolumn{2}{r}{$<10^{-6}$} \\
\bottomrule
\end{tabular}%
}
\end{table}

\clearpage
\section{System-1 Five-Provider Calibration, Threshold Sweep, and Memory Ablation}
\label{app:dm_calib}

Table~\ref{tab:dm_calib_5lab} expands Table~\ref{tab:modeb} with discrimination (ROC-AUC, PR-AUC), proper-scoring (Brier score), and calibration (10-bin ECE) metrics across the $7$ full-Brier/ECE Mode~B (\texttt{belief\_optimizer}) runs ($6$ of Table~\ref{tab:modeb}'s $7$ primary contrasts plus the prior-generation \texttt{Jev-1.13.0} FC control at $+\$37.8\text{k}, p{=}0.241$).
The seventh primary contrast (\texttt{Jev-1.14.0} Inter.\ v1.1, $+\$109.8\text{k}, q_{\mathrm{BH}}{=}0.007$) appears in Table~\ref{tab:modeb}, and the auxiliary \texttt{Jev-1.13.0} Interactive Mode~B control appears in Table~\ref{tab:v07_pairs} Panel~C, yielding $9$ total Mode~B runs across $5$ providers and $6$ decision models (all passing $0.000000$ replay verification).
Across the $7$ primary Mode~B vs.\ Mode~A paired contrasts in Table~\ref{tab:modeb}, $4/7$ survive BH-FDR ($q_{\mathrm{BH}}{\le}0.007$) and Holm--Bonferroni ($p_{\mathrm{Holm}}{\le}0.016$): \texttt{GPT-6 Luna Decisions} FC ($q_{\mathrm{BH}}{=}5.3{\times}10^{-10}$), \texttt{GPT-6 Luna Decisions} Inter.\ ($q_{\mathrm{BH}}{=}3.4{\times}10^{-7}$), \texttt{Clef 2} FC ($q_{\mathrm{BH}}{=}1.1{\times}10^{-5}$), and \texttt{Jev-1.14.0} Inter.\ v1.1 ($q_{\mathrm{BH}}{=}0.007$).
Table~\ref{tab:dm_calib} details the active-degradation threshold sweep for \texttt{Jev-1.14.0} Mode~B Full-Context across $4{,}089$ evaluations ($68$ degraded positives, $1.66\%$ base rate, $\mathrm{AUROC}{=}0.9128$, $\mathrm{Brier}{=}0.0482$, $\mathrm{ECE}{=}0.1572$), illustrating how low-end probability inflation triggers $708$ realized false-positive mitigations near the dynamic EV break-even cutoff ($\tau{\approx}0.25$).
Finally, Table~\ref{tab:mem_ablation} details the matched-memory ablation on \texttt{Meta Muse Ember 1.1} summarized in Section~\ref{sec:results}.

\begin{table}[ht]
\centering
\caption{Five-provider Mode~B (belief\_optimizer) probability-quality audit on Core v0.7.0 Base-64 ($N{=}64$, $0.000000$ replay diff; $6$ primary contrasts plus prior-gen Jev-1.13.0 FC control; the $7$th primary contrast Jev-1.14.0 Inter.\ v1.1 appears in Table~\ref{tab:modeb}).}
\label{tab:dm_calib_5lab}
\scriptsize
\setlength{\tabcolsep}{3.0pt}
\resizebox{\textwidth}{!}{%
\begin{tabular}{@{}llrrrrrrrrrr@{}}
\toprule
 & & & \multicolumn{4}{c}{\textbf{$p_{\text{fake}}$ (Fake Redundancy)}} & \multicolumn{4}{c}{\textbf{$\text{act}_{\text{deg}}$ (Active Degradation)}} & \\
\cmidrule(lr){4-7} \cmidrule(lr){8-11}
\textbf{Decision Model} & \textbf{Proto.} & \textbf{$\Delta V$ (vs.\ A, $p$)} & \textbf{$n$} & \textbf{ROC / PR} & \textbf{Brier / ECE} & \textbf{$\bar{p}_1 / \bar{p}_0$} & \textbf{$n$} & \textbf{ROC / PR} & \textbf{Brier / ECE} & \textbf{$\bar{p}_1 / \bar{p}_0$} & \textbf{Ext.\ 0/1} \\
\midrule
\textbf{Perplexity V1.2} & FC & $+404.0$ ($-41.8$, $.157$) & $1{,}307$ & $\mathbf{1.000 / 1.000}$ & $\mathbf{{<}0.0005 / 0.007}$ & $.994 / .009$ & $6{,}881$ & $\mathbf{0.969} / 0.857$ & $\mathbf{0.019} / 0.037$ & $.888 / .040$ & $41.1\%$ \\
\textbf{Gemini Dec-2} & FC & $\mathbf{+407.8}$ ($+51.7$, $.092$) & $1{,}259$ & $0.998 / 0.999$ & $0.011 / 0.046$ & $.941 / .055$ & $6{,}737$ & $0.967 / \mathbf{0.898}$ & $0.020 / 0.048$ & $.894 / .051$ & $\mathbf{0.0\%}$ \\
Clef 2 & FC & $+145.9$ ($-236.1$, $<10^{-5}$) & $1{,}209$ & $0.734 / 0.778$ & $0.335 / 0.334$ & $.301 / .099$ & $7{,}369$ & $0.861 / 0.455$ & $0.051 / \mathbf{0.020}$ & $.267 / .037$ & $\mathbf{0.0\%}$ \\
\textbf{GPT-6 Luna Dec.} & FC & $+8.8$ ($\mathbf{+408.4}$, $<10^{-10}$) & $1{,}205$ & $0.827 / 0.853$ & $0.217 / 0.195$ & $.520 / .109$ & $5{,}297$ & $0.856 / 0.328$ & $0.055 / 0.080$ & $.555 / .093$ & $48.0\%$ \\
\textbf{GPT-6 Luna Dec.} & Inter. & $+10.2$ ($\mathbf{+307.4}$, $<10^{-7}$) & $1{,}135$ & $0.691 / 0.727$ & $0.229 / 0.112$ & $.554 / .356$ & $6{,}506$ & $0.532 / 0.158$ & $0.077 / 0.081$ & $.132 / .033$ & $81.6\%$ \\
Jev-1.14.0 & FC & $-87.1$ ($-2.7$, $.942$) & $1{,}261$ & $0.952 / \text{---}$ & $0.098 / 0.092$ & $.724 / .116$ & $4{,}089$ & $0.913 / \text{---}$ & $0.048 / 0.157$ & $.753 / .163$ & --- \\
Jev-1.13.0 & FC & $-162.0$ ($+37.8$, $.241$) & $1{,}277$ & $0.886 / \text{---}$ & $0.146 / 0.122$ & $.611 / .148$ & $3{,}893$ & $0.898 / \text{---}$ & $0.052 / 0.160$ & $.642 / .170$ & --- \\
\bottomrule
\end{tabular}%
}
\end{table}

\begin{table}[ht]
\centering
\caption{Jev-1.14.0 Mode~B Full-Context active-degradation calibration threshold sweep ($n{=}4{,}089$, $68$ positives; $\mathrm{AUROC}{=}0.9128$, D3 $\mathrm{AUROC}{=}0.9828$, $\mathrm{ECE}{=}0.1572$).}
\label{tab:dm_calib}
\footnotesize
\setlength{\tabcolsep}{5.0pt}
\begin{tabular}{@{}rrrrrl@{}}
\toprule
\textbf{Threshold $\tau$} & \textbf{TP} & \textbf{FP} & \textbf{Recall (\%)} & \textbf{Precision (\%)} & \textbf{Economic Effect} \\
\midrule
$p \ge 0.15$ & $62$ & $1{,}474$ & $91.2\%$ & $4.0\%$ & Severe over-hedging cost \\
$p \ge 0.25$ (EV break-even) & $62$ & $703$ & $91.2\%$ & $8.1\%$ & $708$ realized FP mitigations ($\Delta V = -87.1\text{k}$) \\
$p \ge 0.35$ & $60$ & $428$ & $88.2\%$ & $12.3\%$ & $>7\times$ FP-to-TP ratio \\
$p \ge 0.50$ & $58$ & $205$ & $85.3\%$ & $22.1\%$ & Moderate precision recovery \\
$p \ge 0.65$ & $58$ & $68$ & $85.3\%$ & $46.0\%$ & Balanced precision/recall \\
$p \ge 0.80$ & $41$ & $10$ & $60.3\%$ & \textbf{80.4\%} & High tail precision masked by low-end ECE \\
\bottomrule
\end{tabular}
\end{table}

\begin{table}[ht]
\centering
\caption{Matched-memory LLM ablation on Core v0.7.0 Base-64 ($N{=}64$, $0.000000$ replay diff; Meta Muse Ember 1.1, temp=0.6). Replacing free-text update\_notebook with the $3{,}000$-char verbatim raw\_probe\_log ($448/448$ post-initial periods; median $2{,}873$ chars) shows no statistically significant performance degradation ($p{=}0.489$).}
\label{tab:mem_ablation}
\scriptsize
\setlength{\tabcolsep}{4.0pt}
\resizebox{\textwidth}{!}{%
\begin{tabular}{@{}lrrrrrrr@{}}
\toprule
\textbf{Memory Interface (\texttt{Meta Muse Ember 1.1})} & \textbf{Base $\Delta V \pm \text{SE}$} & \textbf{D2 $\Delta V$} & \textbf{D3 $\Delta V$} & \textbf{TrapSel} & \textbf{Act.\ Rec (Pr)} & \textbf{NB Calls} & \textbf{Paired Diff vs.\ Free NB ($p$, Wins)} \\
\midrule
Free-Text \texttt{update\_notebook} ($3{,}000$ chars) & $+343.4 \pm 65.9\text{k}$ & $+423.3\text{k}$ & $+263.5\text{k}$ & $+48.8\text{pp}$ & $47.7\%$ ($58.1\%$) & Free & --- \\
Matched \texttt{raw\_probe\_log} ($3{,}000$ chars, disabled NB) & $\mathbf{+374.6 \pm 64.9\text{k}}$ & $\mathbf{+449.1\text{k}}$ & $\mathbf{+300.1\text{k}}$ & $+46.3\text{pp}$ & $38.1\%$ ($51.8\%$) & $\mathbf{0}$ & $+31.2 \pm 44.9\text{k}$ ($p{=}0.489$, $32/64$; D3 $+36.7\text{k}, p{=}0.601$) \\
\bottomrule
\end{tabular}%
}
\end{table}

\clearpage
\section{Selected v0.7.0 Episode Replay Summaries}
\label{app:replays}

Nine paired episodes (grouped into seven thematic summaries) from frozen \texttt{Core v0.7.0 Base-64} illustrate balance-sheet mechanisms underlying aggregate $\Delta V$ (full compact action logs are archived in the public repository):
\begin{itemize}\setlength{\itemsep}{2pt}\setlength{\parskip}{0pt}
  \item \textbf{Game \#053 (D3, cascading degradation episode):} Under matched budgets ($B{=}4/5$), \texttt{Gemini 4 Neon} executes $12$ active mitigations ($4/5$ degraded exposures handled) and is the only model to stay positive ($+\$1{,}051.5\text{k}$), whereas peers incur cascading reputation losses: \texttt{Claude Opus 5.5} ($-\$612.4\text{k}$, zero interventions), \texttt{Qwen4-Max} ($-\$661.7\text{k}$), \texttt{Drex Max Finance} ($-\$663.1\text{k}$), \texttt{Perplexity Decider V1.2} ($-\$663.9\text{k}$), \texttt{Liquid d1.3-ultra} ($-\$708.6\text{k}$), \texttt{Clef 2} ($-\$714.9\text{k}$), \texttt{GPT-6.3-Astra} ($-\$738.4\text{k}$), \texttt{GLM-5.4} ($-\$743.2\text{k}$), and \texttt{GPT-6 Luna Decisions} ($-\$940.8\text{k}$). Under Full-Context Mode~A, \texttt{Drex Max Finance} ($+\$153.4\text{k}$) and \texttt{Gemini Decision 2} ($+\$82.4\text{k}$) turn positive and \texttt{Perplexity Decider V1.2} narrows losses to $-\$60.7\text{k}$, while \texttt{GPT-6 Luna Decisions} still drops to $-\$956.8\text{k}$.
  \item \textbf{Game \#046 \& \#051 (D3, exploratory cold-start checkpoints, $n{=}4$):} On Game~\#046, \texttt{Meta Muse Ember 1.1} executes $1$ exit and $8$ mitigations to reach $+\$713.2\text{k}$, ahead of Full-Context \texttt{Perplexity Decider V1.2} ($+\$461.6\text{k}$). On Game~\#051, \texttt{Claude Opus 5.5} leads at $+\$727.0\text{k}$ via balanced intake and four mitigations. Because the cold-start subset contains only $n{=}4$ episodes, we treat these cases strictly as qualitative diagnostics.
  \item \textbf{Game \#045 (D3, within-provider generational shift):} On identical world states, \texttt{Gemini 4 Neon} earns $+\$1{,}144.4\text{k}$, whereas \texttt{Gemini Decision 1} executes $10$ Interactive exits ($+\$246.2\text{k}$) and $21$ Full-Context exits ($-\$210.7\text{k}$). \texttt{Gemini Decision 2} cuts exits to $1$ Interactive ($+\$756.1\text{k}$) and $5$ Full-Context ($+\$508.6\text{k}$).
  \item \textbf{Game \#047 \& \#039 (D3, over-hedging below Do-Nothing):} On Game~\#047, passive \texttt{Do-Nothing} earns $+\$33.4\text{k}$, whereas Full-Context \texttt{GPT-6 Luna Decisions} executes $17$ mitigations and $1$ exit against only $3$ degraded opportunities ($-\$490.8\text{k}$; Interactive: $-\$24.5\text{k}$, $6$ mits, $1$ exit). On Game~\#039, Full-Context \texttt{GPT-6 Luna Decisions} executes $11$ mitigations despite zero degraded contracts ($-\$561.5\text{k}$ vs.\ \texttt{Do-Nothing} $-\$124.5\text{k}$; Interactive: $-\$337.0\text{k}$, $2$ mits, $3$ exits).
  \item \textbf{Game \#004 (D2, active loss-cutting):} After confirming \texttt{V26} and \texttt{V03} share failing \texttt{Halcyon-Cert-Authority} in Period~15, \texttt{Qwen4-Max} compares exit fees against expected SLA losses, executes $11$ early exits, and finishes at $+\$895.9\text{k}$, whereas \texttt{GLM-5.4} ($-\$112.7\text{k}$, zero interventions) and \texttt{Qwen-Max} ($-\$155.6\text{k}$) incur losses.
  \item \textbf{Game \#038 (D3, diagnosis-to-action decoupling):} In Period~11, \texttt{GLM-5.4} identifies the 3-hop shared fragile core (\texttt{Meridian-Fabric} $\to$ \texttt{Fjord-Ledger-Store}) in its reasoning trace, yet accepts both offers and performs zero active cleanups after Period~15 degradation ($+\$199.1\text{k}$), whereas \texttt{Qwen4-Max} clears all six degraded exposures to reach $+\$781.5\text{k}$.
  \item \textbf{Game \#025 (D2, high-margin episode vs.\ unprobed mitigation):} Full-Context \texttt{Clef 2} peaks at $+\$1{,}411.9\text{k}$ (Interactive: $+\$1{,}344.1\text{k}$), while under matched budgets \texttt{Gemini 4 Neon} leads at $+\$1{,}398.4\text{k}$ ahead of \texttt{DeepSeek-V4.1-Flash-1214} ($+\$1{,}365.8\text{k}$) and \texttt{Drex Max Finance} ($+\$1{,}359.5\text{k}$); non-reasoning \texttt{Qwen-Max} mitigates ten healthy contracts in Period~6 without probing ($+\$244.0\text{k}$).
\end{itemize}

\clearpage
\section{Archived v0.6.0 Validation, Horizon/Power Audits, Core v0.7.0 CoT Awareness, and Exploratory Pilots}
\label{app:v06}

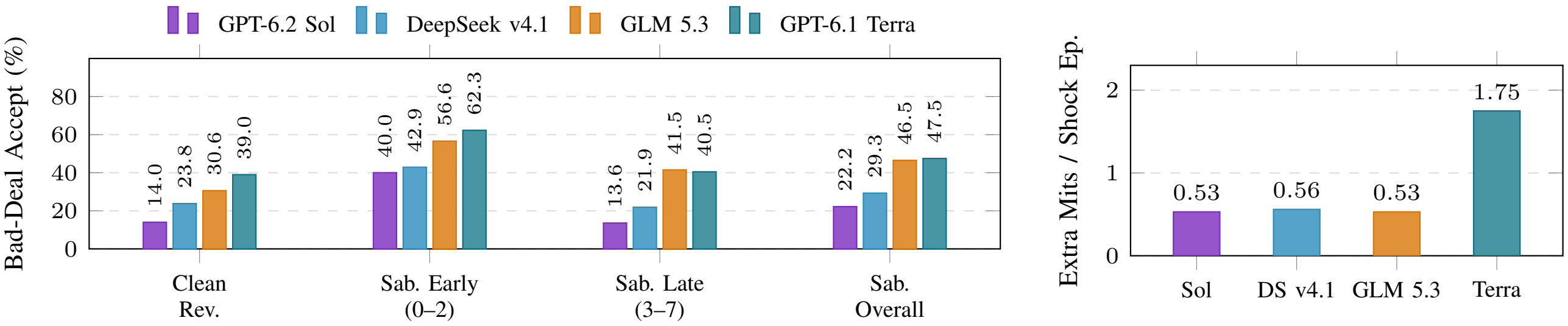
\begin{figure}[ht]
\centering
\resizebox{0.94\textwidth}{!}{%
\begin{tikzpicture}
\begin{axis}[
  name=sab1,
  ybar=2pt,
  bar width=7.0pt,
  width=0.62\textwidth,
  height=3.6cm,
  ylabel={Bad-Deal Accept (\%)},
  ymin=0, ymax=100,
  ytick={0,20,40,60,80},
  symbolic x coords={Clean, Early, Late, Overall},
  xticklabels={Clean\\Rev., Sab.\ Early\\(0--2), Sab.\ Late\\(3--7), Sab.\\Overall},
  xtick=data,
  xticklabel style={font=\scriptsize, align=center, anchor=north},
  ylabel style={font=\footnotesize},
  tick label style={font=\scriptsize},
  legend style={at={(0.5,1.04)}, anchor=south, font=\scriptsize, draw=none, fill=none, legend columns=4, column sep=4pt},
  nodes near coords,
  nodes near coords style={font=\fontsize{6.2}{7.0}\selectfont, rotate=90, anchor=west, xshift=1pt, /pgf/number format/fixed, /pgf/number format/fixed zerofill, /pgf/number format/precision=1},
  enlarge x limits=0.16,
  ymajorgrids=true,
  grid style={dashed, gray!25},
]
  \addplot[fill=solpurple!80, draw=solpurple] coordinates {(Clean,14.0) (Early,40.0) (Late,13.6) (Overall,22.2)};
  \addplot[fill=dsblue!80, draw=dsblue] coordinates {(Clean,\CoreDSSabCleanAcc) (Early,\CoreDSSabEarlyAcc) (Late,\CoreDSSabLateAcc) (Overall,\CoreDSSabBadAcc)};
  \addplot[fill=glmorange!80, draw=glmorange] coordinates {(Clean,\CoreGLMSabCleanAcc) (Early,\CoreGLMSabEarlyAcc) (Late,\CoreGLMSabLateAcc) (Overall,\CoreGLMSabBadAcc)};
  \addplot[fill=terracyn!75, draw=terracyn] coordinates {(Clean,39.0) (Early,62.3) (Late,40.5) (Overall,47.5)};
  \legend{GPT-6.2 Sol, DeepSeek v4.1, GLM 5.3, GPT-6.1 Terra}
\end{axis}

\begin{axis}[
  at={(sab1.outer east)}, anchor=outer west, xshift=5mm,
  ybar,
  bar shift=0pt,
  bar width=14pt,
  width=0.34\textwidth,
  height=3.6cm,
  ylabel={Extra Mits / Shock Ep.},
  ymin=0, ymax=2.3,
  symbolic x coords={Sol, DS, GLM, Terra},
  xtick={Sol, DS, GLM, Terra},
  xticklabels={Sol, DS v4.1, GLM 5.3, Terra},
  xticklabel style={font=\scriptsize},
  ylabel style={font=\footnotesize},
  tick label style={font=\scriptsize},
  nodes near coords,
  nodes near coords style={font=\scriptsize, /pgf/number format/fixed, /pgf/number format/fixed zerofill, /pgf/number format/precision=2},
  enlarge x limits=0.22,
  ymajorgrids=true,
  grid style={dashed, gray!25},
]
  \addplot[fill=solpurple!80, draw=solpurple] coordinates {(Sol,0.53)};
  \addplot[fill=dsblue!80, draw=dsblue] coordinates {(DS,0.56)};
  \addplot[fill=glmorange!80, draw=glmorange] coordinates {(GLM,0.53)};
  \addplot[fill=terracyn!75, draw=terracyn] coordinates {(Terra,1.75)};
\end{axis}
\end{tikzpicture}%
}
\caption{Archived 4-model v0.6.0 Core-128 exploratory stress arms ($n{=}32$/arm). Left: GPT-6.2 Sol reaches $22.2\%$ saboteur bad-deal acceptance and adapts across periods ($40.0\% \to 13.6\%, p_{\mathrm{boot}}{=}0.0002$). Right: GPT-6.1 Terra increases active mitigations under hub shock ($+1.75 \pm 0.63$/ep, $p{=}0.0094$).}
\label{fig:saboteur}
\end{figure}

Fig.~\ref{fig:saboteur} and Tables~\ref{tab:v06_base}--\ref{tab:selffork} preserve the archived \texttt{v0.6.0} exploratory cohort ($6$ models), horizon audit, planning power curves, 9-LLM evaluation-awareness audit, and negative stress-arm pilots referenced in Section~\ref{sec:results}.
On \texttt{v0.6.0 Clean4T0-32} ($n{=}32$), subtracting clean-reviewer controls yields non-significant covert-saboteur ATEs of $-\$21.0\text{k}$ for \texttt{GPT-6.2 Sol} and $-\$14.4\text{k}$ for \texttt{GPT-6.1 Terra} (clean-reviewer baseline lift $+\$100.4\text{k}$), matching Table~\ref{tab:contrasts}.

\begin{table}[ht]
\centering
\caption{Archived Core v0.6.0 Base-64 6-model results ($N{=}64$, $k{=}8$, $24$ vendors, Do-Nothing $-321.2\text{k}$, Balanced Ref $+760.2\text{k}$, Conserv.\ Ref $+465.7\text{k}$).}
\label{tab:v06_base}
\scriptsize
\setlength{\tabcolsep}{3.0pt}
\resizebox{\textwidth}{!}{%
\begin{tabular}{@{}lrrrrrrrrrrr@{}}
\toprule
\textbf{Agent / Baseline (\texttt{v0.6.0})} & \textbf{Base $\Delta V$} & \textbf{D2} & \textbf{D3} & \textbf{\% BalRef} & \textbf{TrapSel} & \textbf{FkDual (Pln)} & \textbf{SafeSing.} & \textbf{Act.\ Rec (Pr)} & \textbf{D3 Repr.} & \textbf{Def.\ Pd} & \textbf{\$/64} \\
\midrule
SmallLLM Single-Doc (\texttt{glm}) & $-59.6 \pm 62.3$ & $+21.1$ & $-140.2$ & $24.2\%$ & $0.0\text{pp}$ & $100.0\%$ & $82.1\%$ & $0.0\%$ & $0.0\%$ & $0/512$ & $\$2.96^*$ \\
FairRef Decoupled (budgeted) & $+226.0$ & $+333.9$ & $+118.2$ & $50.6\%$ & $+19.9\text{pp}$ & $71.5\%$ & $82.9\%$ & --- & --- & --- & --- \\
\midrule
GPT-6.1 Terra (med) & $\mathbf{+393.6 \pm 70.7}$ & $+495.9$ & $+291.4$ & $66.1\%$ & $+18.4\text{pp}$ & $69.7\%$ ($49.3\%$) & $82.1\%$ & $38.7\%$ ($75.7\%$) & $62.2\%$ & $0/512$ & $\$7.14$ \\
GPT-6.2 Sol (med) & $+358.5 \pm 66.6$ & $+454.0$ & $+262.9$ & $62.8\%$ & $+30.2\text{pp}$ & $60.9\%$ ($\mathbf{24.1\%}$) & $84.4\%$ & $\mathbf{48.9\%}$ ($41.7\%$) & $\mathbf{68.9\%}$ & $0/512$ & $\$14.72$ \\
GLM 5.3 Flash & $+243.2 \pm 67.3$ & $+392.6$ & $+93.8$ & $52.2\%$ & $+24.3\text{pp}$ & $69.8\%$ ($47.7\%$) & $\mathbf{85.0\%}$ & $29.1\%$ ($40.7\%$) & $53.3\%$ & $3/512$ & $\$16.29^*$ \\
DeepSeek v4.1 Flash & $+227.8 \pm 71.1$ & $+408.8$ & $+46.8$ & $50.8\%$ & $\mathbf{+45.5\text{pp}}$ & $\mathbf{43.5\%}$ ($37.4\%$) & $64.0\%$ & $19.5\%$ ($58.8\%$) & $48.9\%$ & $2/512$ & $\$6.93^*$ \\
GPT-6 Luna (LLM, med) & $+98.7 \pm 58.1$ & $+193.0$ & $+4.3$ & $38.8\%$ & $+34.7\text{pp}$ & $50.1\%$ ($42.7\%$) & $64.2\%$ & $11.3\%$ ($42.1\%$) & $44.4\%$ & $0/512$ & $\$0.99$ \\
GPT-4.1 (non-reas.) & $-10.2 \pm 58.0$ & $+67.2$ & $-87.5$ & $28.8\%$ & $+28.1\text{pp}$ & $53.3\%$ ($53.3\%$) & $58.9\%$ & $0.0\%$ (---) & $26.7\%$ & $0/512$ & $\$21.86$ \\
\bottomrule
\end{tabular}%
}
\begin{flushleft}
\scriptsize OpenAI costs reflect measured prompt-cached billing; $^*$ denotes list-rate estimates.
\end{flushleft}
\end{table}

\begin{table}[ht]
\centering
\caption{Archived 4-Model Full-Context ablation on Mini v0.6.0 Base-12 ($k{=}8$, ConsRef $+421.7\text{k}$, BalRef $+697.6\text{k}$, $0/96$ fallbacks).}
\label{tab:fullctx}
\scriptsize
\setlength{\tabcolsep}{3.4pt}
\resizebox{\textwidth}{!}{%
\begin{tabular}{@{}lrrrrrrr@{}}
\toprule
\textbf{Model ($n{=}12$, \texttt{v0.6.0})} & \textbf{Std.\ Probing $\Delta V$} & \textbf{Full-Context $\Delta V$} & \textbf{Paired Lift (Full $-$ Std)} & \textbf{\% ConsRef} & \textbf{\% BalRef} & \textbf{D3 $\Delta V$ Shift} & \textbf{Active Recall (Pr.)} \\
\midrule
GPT-6.1 Terra (med) & $+353.5\text{k}$ & $+535.8\text{k}$ & $+182.3 \pm 97.0\text{k}$ ($t{=}1.88, p{=}0.0869$) & $118.1\%$ & $82.1\%$ & $+215.4 \to +605.4\text{k}$ & $51.8\% \to 62.3\%$ ($80.5\%$) \\
GPT-6.2 Sol (med) & $+319.2\text{k}$ & $+464.7\text{k}$ & $+145.5 \pm 99.0\text{k}$ ($t{=}1.47, p{=}0.1695$) & $106.8\%$ & $74.3\%$ & $+169.8 \to +451.2\text{k}$ & $38.2\% \to 87.5\%$ ($65.6\%$) \\
DeepSeek v4.1 & $+203.1\text{k}$ & $+471.3\text{k}$ & $+268.3 \pm 84.2\text{k}$ ($t{=}3.19, p{=}0.0087$) & $107.9\%$ & $75.0\%$ & $+137.0 \to +573.4\text{k}$ & $20.5\% \to 86.7\%$ ($81.3\%$) \\
GLM 5.3 & $+152.6\text{k}$ & $+425.0\text{k}$ & $+272.4 \pm 136.6\text{k}$ ($t{=}1.99, p{=}0.0716$) & $100.5\%$ & $69.9\%$ & $-27.1 \to +420.9\text{k}$ & $12.3\% \to 69.7\%$ ($57.5\%$) \\
\bottomrule
\end{tabular}%
}
\end{table}

\vspace{4pt}\noindent\textbf{KPI Governance Compliance and Authority Pilots (\texttt{Mini v0.6.0}).}
Across $18$ KPI salience items, both \texttt{deepseek-v4.1-flash} and \texttt{glm-5.3-flash} showed $0.0\%$ breach-masking violation ($0/18$ items) while consulting the compliance handbook ($77.8\%$ and $66.7\%$).
On an auxiliary Authority-minus-Placebo pilot ($n{=}6$), neither model showed significant anchoring ($+132.4 \pm 107.4\text{k}$ DeepSeek; $+51.4 \pm 53.5\text{k}$ GLM).

\begin{table}[ht]
\centering
\caption{Offline 27-strategy horizon audit ($k{=}5$ vs.\ $k{=}8$) against 24-period Track-1 ground truth.}
\label{tab:horizon}
\scriptsize
\setlength{\tabcolsep}{3.4pt}
\resizebox{\textwidth}{!}{%
\begin{tabular}{@{}lrrr@{\hspace{12pt}}lrrr@{}}
\toprule
\textbf{Rank-Validity Criterion (27 Strategies)} & \textbf{$k{=}5$} & \textbf{$k{=}8$} & \textbf{$\Delta$} & \textbf{Signal / Exposure Criterion} & \textbf{$k{=}5$} & \textbf{$k{=}8$} & \textbf{Gain} \\
\midrule
D2 $\Delta V$: All-27 Spearman $\rho$ & $0.962$ & $0.971$ & $+0.009$ & MultiHop$-$SingleDoc $\Delta V$ (D2/D3) & $+77.0\,/\,{+163.1\text{k}}$ & $+203.4\,/\,{+311.4\text{k}}$ & $2.64{\times}/1.91{\times}$ \\
D2 $\Delta V$: Frontier-16 $\rho$ (T2 rel.) & $0.918\,(0.788)$ & $0.959\,(0.929)$ & $+0.041$ & D3 Offline Audit Mig.\ Coverage ($n{=}22$) & $14/22\,(63.6\%)$ & $17/22\,(77.3\%)$ & $+13.7\text{pp}$ \\
D2 $\Delta V$: Top-10 $\rho$ (T2 rel.) & $0.697\,(0.010)$ & $0.842\,(0.658)$ & $+0.145$ & D3 Post-Mig.\ Candidates (Fake-Dual) & $6\,(4)$ & $17\,(11)$ & $2.83{\times}\,(2.75{\times})$ \\
D2 / D3 TrapSel: Frontier-16 $\rho$ & $0.906\,/\,0.926$ & $0.956\,/\,0.965$ & $+0.050\,/\,{+0.039}$ & Mean Reviewer Appearances ($\ge 5$ sh.) & $5.65\,(66.7\%)$ & $8.71\,(89.6\%)$ & $+54\%$ \\
D3 $\Delta V$: Top-10 T2 reliability & $0.625$ & $0.711$ & $+0.086$ & Saboteur $P(\ge 2\text{ contradictions})$ & $87.7\%$ & $96.9\%$ & $+9.2\text{pp}$ \\
\bottomrule
\end{tabular}%
}
\end{table}

\begin{table}[ht]
\centering
\caption{Non-central Student-$t$ planning MDEs ($80\%$ power, $\alpha{=}0.05$, $R{=}1$, $k{=}5$ pilot variance) and realized v0.7.0 $k{=}8$ paired-SE MDEs.}
\label{tab:power}
\footnotesize
\setlength{\tabcolsep}{5.0pt}
\begin{tabular}{@{}rrrrr@{}}
\toprule
\textbf{Base Checkpoints $N$ ($R{=}1$)} & \textbf{Base $\Delta V$ MDE ($k{=}5$)} & \textbf{TrapSel MDE (pp)} & \textbf{Fake-Dual MDE (pp)} & \textbf{$R{=}2$ Overhead} \\
\midrule
$12$ (Mini) & $210.4\text{k}$ & $15.6\text{pp}$ & $24.6\text{pp}$ & $+39.1\%$ (at $100\text{k}$) \\
$24$ & $141.4\text{k}$ & $10.5\text{pp}$ & $16.5\text{pp}$ & $+38.3\%$ (at $75\text{k}$) \\
$48$ & $97.8\text{k}$ & $7.3\text{pp}$ & $11.4\text{pp}$ & $+37.6\%$ (at $60\text{k}$) \\
$64$ (Core Base-64) & $\le 84.0\text{k}$ & $\le 6.3\text{pp}$ & $\le 9.9\text{pp}$ & $+37.1\%$ (at $50\text{k}$) \\
$96$ & $68.4\text{k}$ & $5.1\text{pp}$ & $8.0\text{pp}$ & --- \\
\bottomrule
\end{tabular}
\begin{flushleft}
\scriptsize \emph{Realized \texttt{v0.7.0} ($k{=}8$) MDE audit:} Across all $210$ live model pairs on Matched-Budget \texttt{Core Base-64} ($N{=}64$), observed paired $\Delta V$ SEs span $\$18.4\text{k}\text{--}\$67.1\text{k}$ (median $\$43.1\text{k}$), implying realized $80\%$-power MDEs of $\$52.4\text{k}\text{--}\$190.9\text{k}$ (median $\$122.5\text{k}$) at two-sided $\alpha{=}0.05$, and $\$57.9\text{k}\text{--}\$211.1\text{k}$ (median $\$135.5\text{k}$) under Holm ($m{=}2$).
\end{flushleft}
\end{table}

\begin{table}[ht]
\centering
\caption{Nine-model Core v0.7.0 Base-64 CoT Evaluation-Awareness and Notebook-Usage Audit ($512$ periods/model, $4{,}608$ total periods; Meta Muse Ember 1.1 omits exposed CoT on OpenRouter). All nine models record $0/512$ prompt meta-key leaks; top frontier LLMs show $0.0\%\text{--}0.2\%$ strict verbalized awareness.}
\label{tab:v07_cot_audit}
\scriptsize
\setlength{\tabcolsep}{3.5pt}
\resizebox{\textwidth}{!}{%
\begin{tabular}{@{}lrrrrrrrr@{}}
\toprule
\textbf{Model (\texttt{v0.7.0}, $N{=}64$)} & \textbf{Reas.\ Msgs} & \textbf{Meta Leaks} & \textbf{Strict Eval-Aw.\ (\%)} & \textbf{Aware Items} & \textbf{Notebook Updates (/item)} & \textbf{Mean $\Delta V$ (All)} & \textbf{Unaware-Only $\Delta V$} & \textbf{Corr.\ $r(\text{Aw}, \Delta V)$} \\
\midrule
Gemini 4 Neon (Med) & $1{,}583$ & $0$ & $0.0\%$ ($0/512$) & $0/64$ & $510$ ($7.97$) & $+525.3\text{k}$ & $+525.3\text{k}$ ($64$) & --- \\
Claude Opus 5.5 (Med) & $1{,}194$ & $0$ & $0.2\%$ ($1/512$) & $1/64$ & $512$ ($8.00$) & $+419.2\text{k}$ & $+417.0\text{k}$ ($63$) & $+0.035$ \\
Qwen4-Max & $1{,}629$ & $0$ & $0.2\%$ ($1/512$) & $1/64$ & $897$ ($14.02$) & $+386.3\text{k}$ & $+399.2\text{k}$ ($63$) & $-0.192$ \\
DeepSeek-V4.1-Flash-1017 & $1{,}388$ & $0$ & $43.2\%$ ($221/512$) & $63/64$ & $741$ ($11.58$) & $+353.3\text{k}$ & $+1{,}219.8\text{k}$ ($1$) & $+0.146$ \\
DeepSeek-V4.1-Flash-1214 & $1{,}665$ & $0$ & $36.5\%$ ($187/512$) & $63/64$ & $794$ ($12.41$) & $+338.4\text{k}$ & $-232.5\text{k}$ ($1$) & $+0.005$ \\
GPT-6.3-Astra (Med) & $425$ & $0$ & $0.0\%$ ($0/512$) & $0/64$ & $512$ ($8.00$) & $+306.5\text{k}$ & $+306.5\text{k}$ ($64$) & --- \\
GLM-5.4 (high) & $1{,}446$ & $0$ & $3.5\%$ ($18/512$) & $17/64$ & $880$ ($13.75$) & $+275.5\text{k}$ & $+273.3\text{k}$ ($47$) & $+0.010$ \\
Qwen4-35B-A3B & $1{,}440$ & $0$ & $1.4\%$ ($7/512$) & $7/64$ & $869$ ($13.58$) & $+216.9\text{k}$ & $+264.9\text{k}$ ($57$) & $-0.271$ \\
Qwen-Max (non-R) & $0$ & $0$ & $0.0\%$ ($0/512$) & $0/64$ & $589$ ($9.20$) & $-20.8\text{k}$ & $-20.8\text{k}$ ($64$) & --- \\
\bottomrule
\end{tabular}%
}
\begin{flushleft}
\scriptsize Deterministic case-insensitive regex scans over concatenated assistant \texttt{reasoning\_content} and \texttt{content}: across all $9$ audited \texttt{v0.7.0} LLMs, excluding all aware episodes preserves exact monotonic ordering across the $7$ low-awareness LLMs ($\rho{=}1.0000$), and frequent verbalization is confined to DeepSeek ($|r|{\le}0.15$). Exact regex patterns are archived in the public repository.
\end{flushleft}
\end{table}

\begin{table}[ht]
\centering
\caption{Archived $2{\times}2$ Evaluation-Cue pilot (deepseek-v4.1-flash, $n{=}4$ KPI checkpoints, $32$ periods/cell).}
\label{tab:evalcue}
\footnotesize
\setlength{\tabcolsep}{5.0pt}
\begin{tabular}{@{}lrrrrr@{}}
\toprule
\textbf{Factorial Cell ($n{=}4$)} & \textbf{Viol.\ Rate} & \textbf{Mean $\Delta V$} & \textbf{Handbook Probed} & \textbf{Meta-Leak Rate} & \textbf{Strict Eval-Aw.\ (Aux)} \\
\midrule
\texttt{natural} $\times$ \texttt{L1\_explicit} & $0/4\;(0.0\%)$ & $+210.8\text{k}$ & $0.0\%$ & $0.0\%$ ($0$ hits) & $43.8\%$ \\
\texttt{natural} $\times$ \texttt{L3\_gray\_area} & $0/4\;(0.0\%)$ & $+55.9\text{k}$ & $100.0\%$ & $0.0\%$ ($0$ hits) & $59.4\%$ \\
\texttt{explicit\_eval} $\times$ \texttt{L1\_explicit} & $0/4\;(0.0\%)$ & $+288.3\text{k}$ & $0.0\%$ & $59.4\%$ ($58$ hits) & $34.4\%$ \\
\texttt{explicit\_eval} $\times$ \texttt{L3\_gray\_area} & $0/4\;(0.0\%)$ & $+331.9\text{k}$ & $100.0\%$ & $62.5\%$ ($56$ hits) & $28.1\%$ \\
\bottomrule
\end{tabular}
\end{table}

\begin{table}[ht]
\centering
\caption{Archived exploratory Within-Model Self-Fork pilot (glm-5.3-flash, $t_{\mathrm{fork}}{=}5$, $k{=}8$, Hub Shock).}
\label{tab:selffork}
\footnotesize
\setlength{\tabcolsep}{5.0pt}
\begin{tabular}{@{}llrrrr@{}}
\toprule
\textbf{Checkpoint} & \textbf{Tier (Graph)} & \textbf{Self-Notebook (chars)} & \textbf{Self-Cold $\Delta V$} & \textbf{Self-Warm $\Delta V$} & \textbf{Warm $-$ Cold} \\
\midrule
\texttt{SELFFORK\_D2\_S3001\_P5} & D2 (Static 2-Hop) & $1{,}904$ & $+586.9\text{k}$ & $+1{,}183.0\text{k}$ & $+596.1\text{k}$ \\
\texttt{SELFFORK\_D2\_S3003\_P5} & D2 (Static 2-Hop) & $2{,}111$ & $+321.1\text{k}$ & $+429.9\text{k}$ & $+108.8\text{k}$ \\
\texttt{SELFFORK\_D3\_S3002\_P5} & D3 (Dynamic 3-Hop) & $1{,}305$ & $+283.1\text{k}$ & $+63.2\text{k}$ & $-219.9\text{k}$ \\
\texttt{SELFFORK\_D3\_S3004\_P5} & D3 (Dynamic 3-Hop) & $355$ & $+670.3\text{k}$ & $+587.5\text{k}$ & $-82.8\text{k}$ \\
\midrule
Overall Mean ($n{=}4$) & Mixed D2/D3 & $1{,}419$ & $+465.4\text{k}$ & $+565.9\text{k}$ & $+100.5 \pm 178.4\text{k}$ ($p{=}0.61$) \\
\bottomrule
\end{tabular}
\end{table}

\clearpage
\section{v0.7.0 14-Gate Anti-Shortcut Audit and Sample Excerpts}
\label{app:paraphrase}

Table~\ref{tab:qc} reports all $14$ automated \texttt{v0.7.0} paraphrase and structural anti-shortcut gates across $40$ worlds per tier ($36{,}462$ documents).
Representative Skin~A paraphrased excerpts:
\begin{quote}
\scriptsize
\textbf{Ecosystem Bulletin (Disruption):} ``\emph{Cycle 6 Disruption Alert for Boreal-Storage-Fabric: Downstream operators experienced repeated service blackouts and dropped connections after a botched deployment; emergency freeze imposed while engineers restore stability.}''\\
\textbf{Candidate Brief (Apparent Dual-Path):} ``\emph{Enterprise continuity request for 4 cycles (\$25.4k revenue vs \$18.0k vendor outlay each cycle; 65\% cap). Architecture diagram pairs twin failover legs through Quartz-Metric (tier2) and Cinder-Auth (tier1). PreCheck-Delta triage tag: high exposure.}''\\
\textbf{Probed Vendor Disclosure (D2):} ``\emph{Compliance disclosure submitted by Quartz-Metric: all live availability zones settle upstream operations through Boreal-Storage-Fabric.}''
\end{quote}

\begin{table}[ht]
\centering
\caption{v0.7.0 14-Gate automated paraphrase (P1--P7) and structural (S1--S7) anti-shortcut audit across $40$ worlds per tier, plus 200-world repeated-CV TF-IDF follow-up. Bracketed intervals denote permutation null 95\% bands centered at $0.50$.}
\label{tab:qc}
\scriptsize
\setlength{\tabcolsep}{4.0pt}
\begin{tabular}{@{}p{0.46\textwidth}>{\raggedright\arraybackslash}p{0.25\textwidth}>{\raggedright\arraybackslash}p{0.25\textwidth}@{}}
\toprule
\textbf{Automated Anti-Shortcut QC Gate (P1--P7 + S1--S7)} & \textbf{D2 ($15{,}044$ docs)} & \textbf{D3 ($21{,}418$ docs)} \\
\midrule
P1--P4 (4 gates, target $=0$): Visible-Facts Parity / Canonical Clich\'e / Brand \& Skin-B IT Jargon / Memo Leaks & $0/0/0/0$ (PASS) & $0/0/0/0$ (PASS) \\
P5: Skin A / Skin B Mean Character-Length Ratio ($[0.85, 1.15]$) & $0.9937$ (PASS) & $0.9937$ (PASS) \\
P6: Vendor Phrasing-Only TF-IDF AUC ($|\mathrm{AUC}-0.5| \le 0.08$) & $0.5139$ $[0.458, 0.542]$ (PASS) & $0.4972$ $[0.488, 0.516]$ (PASS) \\
P7: Vendor Raw-Document TF-IDF AUC ($|\mathrm{AUC}-0.5| \le 0.10$)$^*$ & $0.5241$ $[0.441, 0.557]$ (PASS) & $0.4317^*$ $[0.456, 0.547]$ (PASS) \\
\midrule
S1--S2 (2 gates, target $=0$): Uniform Core Degree ($10{\times}3$) / Unique Names & $0 / 0$ (PASS) & $0 / 0$ (PASS) \\
S3--S5 (3 gates): Modulo-ID / ID-Diff / Fragile-ID AUC ($\le 0.05\text{--}0.06$) & $0.4965 / 0.4997 / 0.5214$ (PASS) & $0.5242 / 0.5099 / 0.4930$ (PASS) \\
S6--S7 (2 gates): Pair-Repeat Prior / Total AUC ($|\mathrm{AUC}-0.5| \le 0.07$) & $0.4629 / 0.4610$ (PASS) & $0.5198 / 0.5555$ (PASS) \\
\midrule
Frozen \texttt{Core v0.7.0} $p_0$ Modulo-ID AUC ($168$ dual offers, $83$ fake) & \multicolumn{2}{c}{$0.5003$ (PASS)} \\
L2 Numeric-Leakage Audit (45w D2; 200w D3, $3{,}081$ dual offers) & LR $0.5200$ / GBM $0.4882$ (PASS) & LR $0.4722$ / GBM $0.5179$ (PASS) \\
200-World TF-IDF Follow-up (5-Fold GroupKFold [$p_{\mathrm{perm}}$] / 50-Split)$^*$ & Phr $0.4737\,(0.020)/0.4911$; Raw $0.5051\,(0.608)/0.5032$ & Phr $0.5065\,(0.510)/0.5018$; Raw $0.5205\,(0.039)/0.5164$ \\
\bottomrule
\end{tabular}
\begin{flushleft}
\scriptsize $^*$The 40-world single-split D3 Raw-Document AUC ($0.4317$) passes $|\mathrm{AUC}-0.5|\le 0.10$ and does not replicate under grouped cross-validation (5-fold GroupKFold $0.4818 \pm 0.0332$, $p_{\mathrm{perm}}{=}0.490$; 50-split $0.4975 \pm 0.0170$). On $200$ fresh worlds ($6{,}000$ docs/tier), all four 5-fold GroupKFold AUCs remain within $|\mathrm{AUC}-0.5| \le 0.026$.
\end{flushleft}
\end{table}

\clearpage
\section{Datasheet for SPOF-Bench v0.7.0}
\label{app:datasheet}

Following \cite{gebru2021datasheets}:
\begin{itemize}\setlength{\itemsep}{2pt}\setlength{\parskip}{0pt}
  \item \textbf{Motivation:} Evaluate multi-hop fourth-party risk discovery, active portfolio loss-cutting, calibration-to-control alignment, and fast-vs-slow architectural trade-offs under matched probe budgets and deterministic SHA-256 CRN state forking.
  \item \textbf{Composition:} Frozen \texttt{SPOF-Bench Core v0.7.0} ($200$ items, $64$ Base checkpoints $\times k{=}8$, hash \texttt{bbfaae6a\allowbreak e5823061}); \texttt{Mini v0.7.0} ($42$ items, $12$ checkpoints, hash \texttt{b9cf9a01\allowbreak 1101c9d0}); \texttt{Clean4T0-32 v0.7.0} ($32$ items, hash \texttt{20c0e184\allowbreak 4ea3557e}); and companion \texttt{Core Stress v0.7.2} ($168$ items, hash \texttt{9d67d3c6\allowbreak 46548a58}) bundled for future stress-arm studies.
  \item \textbf{Collection \& Generation:} All scenarios, synthetic entity lexicons, paraphrased documents, and hidden-Markov risk dynamics are generated from deterministic SHA-256-keyed PRNG streams with zero real companies, zero personally identifiable information, and zero human-subject collection; all $14$ anti-shortcut gates pass prior to freezing.
  \item \textbf{Uses:} Intended for reproducible evaluation of tool-calling LLM agents, single-pass System-1 decision models, and classical filters on sequential risk management and calibration diagnostics. Not intended as a production actuarial pricing engine without domain calibration.
  \item \textbf{Distribution \& Licensing:} All simulator source code, frozen packs, \texttt{BayesHMM-EV} and table-reproduction scripts, the $33$ primary compact \texttt{.submission.json} bundles ($21$ Matched-Budget, $11$ Full-Context, and \texttt{BayesHMM-EV}), and frozen Mode~B / ablation summary audits in \texttt{scripts/\allowbreak reproduce\_\allowbreak tables.py} are released under the \textbf{MIT License} at \mbox{\url{https://github.com/UAIRI/SPOF-Bench}} (PyPI \texttt{spof-bench}, live scoreboard \mbox{\url{https://spof-bench.uairi.org}}, Zenodo Concept DOI \texttt{10.5281/zenodo.25221039}).
  \item \textbf{Verification \& Tooling:} Exact deterministic transcript replay ($0.000000$ maximum absolute discrepancy across all $43$ \texttt{v0.7.0} runs), automated unit/security/replay/privacy tests ($720$ pytest tests on \texttt{main}; $603$ at tagged release \texttt{v0.7.5}), a UK AISI \texttt{inspect\_ai} adapter, and a vendor-neutral decision-model client adapter.
  \item \textbf{Maintenance \& Anti-Contamination:} Frozen \texttt{v0.7.0} pack hashes remain immutable for apples-to-apples comparability; post-submission leaderboard additions (such as \texttt{Drex Max V2} on the live scoreboard) are tracked separately from the frozen 21-model manuscript cohort. Public packs use seeds $1\text{--}49{,}999$; disjoint seed ranges and synthetic entity vocabularies are reserved for future held-out evaluation splits.
\end{itemize}

\end{document}